\documentclass[10pt,letterpaper]{article}
\usepackage[T1]{fontenc}
\usepackage[utf8]{inputenc}
\usepackage[hmargin=0.76in,top=0.65in,bottom=0.71in,footskip=24pt]{geometry}
\usepackage{newtxtext}
\usepackage{amsmath,amsthm,mathtools}
\usepackage{newtxmath}

\usepackage{microtype}
\usepackage{graphicx,booktabs,array,multirow,longtable}
\usepackage{placeins}
\usepackage[font=small,labelfont=bf,labelsep=period]{caption}
\usepackage[round,authoryear]{natbib}
\usepackage{xcolor}
\definecolor{linkblue}{HTML}{234F78}
\usepackage{url}
\usepackage[unicode,colorlinks=true,allcolors=linkblue]{hyperref}
\hypersetup{
  pdftitle={Refusal Beyond Training Depth: Representation-Behavior Dissociation in Looped Language Models},
  pdfauthor={Mohan Wang, Yanran Li, Fengshuo Liu, Jing Wang, Atsushi Suzuki, Xiaosong Yang, Jian Jun Zhang, Lu Yin}
}
\providecommand{\doi}[1]{\href{https://doi.org/#1}{doi:\nolinkurl{#1}}}
\makeatletter
\g@addto@macro\UrlBreaks{\do a\do b\do c\do d\do e\do f\do g\do h\do i\do j\do k\do l\do m\do n\do o\do p\do q\do r\do s\do t\do u\do v\do w\do x\do y\do z\do A\do B\do C\do D\do E\do F\do G\do H\do I\do J\do K\do L\do M\do N\do O\do P\do Q\do R\do S\do T\do U\do V\do W\do X\do Y\do Z\do 0\do 1\do 2\do 3\do 4\do 5\do 6\do 7\do 8\do 9}
\makeatother
\newcommand{\wstar}{w^{\ast}}
\newcommand{\uw}{{\widehat{w}^{\ast}}}
\newcommand{\proj}{P_{\perp}}

\newcommand{\KL}{\operatorname{KL}}
\newcommand{\sg}{\operatorname{sg}}
\newcommand{\E}{\mathbb{E}}
\newcommand{\norm}[1]{\left\lVert #1\right\rVert}

\newtheorem{proposition}{Proposition}
\graphicspath{{figures/}}

\makeatletter
\renewcommand{\section}{\@startsection{section}{1}{0pt}{-1.6ex plus -.4ex minus -.2ex}{.8ex plus .2ex}{\normalfont\large\bfseries}}
\renewcommand{\subsection}{\@startsection{subsection}{2}{0pt}{-1.35ex plus -.4ex minus -.2ex}{.6ex plus .2ex}{\normalfont\fontsize{10.8}{12.6}\selectfont\bfseries}}
\renewcommand{\paragraph}{\@startsection{paragraph}{4}{0pt}{1ex plus .2ex}{-.7em}{\normalfont\normalsize\bfseries}}
\makeatother

\AtBeginDocument{\setlength{\abovedisplayskip}{5pt plus 1pt}\setlength{\belowdisplayskip}{5pt plus 1pt}}
\title{\bfseries Refusal Beyond Training Depth: Representation–Behavior Dissociation in Looped Language Models}
\author{%
  \normalsize
  Mohan Wang\textsuperscript{1}\quad
  Yanran Li\textsuperscript{2}\quad
  Fengshuo Liu\textsuperscript{3}\quad
  Jing Wang\textsuperscript{4}\\[.2em]
  \normalsize
  Atsushi Suzuki\textsuperscript{5}\quad
  Xiaosong Yang\textsuperscript{6}\quad
  Jian Jun Zhang\textsuperscript{6}\quad
  Lu Yin\textsuperscript{7,*}\\[.7em]
  \footnotesize
  \textsuperscript{1}\,Shanghai UnitaryLab Quantum Technology Co., Ltd.\\[.15em]
  \footnotesize
  \textsuperscript{2}\,University of Bedfordshire\quad
  \textsuperscript{3}\,Imperial College London\quad
  \textsuperscript{4}\,University of Greenwich\\[.15em]
  \footnotesize
  \textsuperscript{5}\,University of Hong Kong\quad
  \textsuperscript{6}\,Bournemouth University\quad
  \textsuperscript{7}\,University of Surrey
}
\date{}

\begin{document}
\maketitle\vspace{-12pt}
\begingroup
  \renewcommand{\thefootnote}{\fnsymbol{footnote}}
  \footnotetext[1]{Corresponding author}
\endgroup

\begin{abstract}
Looped language models scale inference-time computation by repeatedly applying shared Transformer blocks, yet how safety alignment generalizes beyond training depth remains poorly understood. We identify a \textbf{representation--behavior dissociation} under depth extrapolation: harmfulness remains linearly decodable even as coherent refusal deteriorates, while generation degeneration can mask this loss behind low filtered attack success rates. In Ouro-1.4B, extending inference from four to 16 loops leaves raw refusal unchanged at $72.0\%$, yet effective (non-degenerate) refusal falls from $71.0\%$ to $7.5\%$. In a separate 16-loop evaluation, a frozen refusal direction still separates harmful from benign inputs but no longer reliably predicts effective refusal. Mechanistically, the separating direction drifts from the frozen refusal axis before linear separability substantially declines. In a 32-loop reinjected control, releasing intermediate suppression at the final loop nearly restores input separability yet recovers less than a quarter of lost effective refusals, leaving a sharp deficit even among coherent outputs. To test cross-loop control, we introduce \textbf{SafeLoop}, a training-free intervention anchoring each token's projection onto the frozen refusal axis to its shallow value throughout extrapolation. In Ouro-1.4B's paired 256-token evaluation, SafeLoop raises effective refusal by $31.5$ percentage points at 16 loops and $29.0$ at 24 loops, where gains persist across batches. Across 15 conditions in five model families, recovery tracks directional drift and sustained coherence, while orthogonal-axis gains, high-projection repetition, and distinct model failure modes show that reliable refusal depends on both the refusal coordinate and the remaining state. Neither low attack success rates nor linearly decodable representations guarantee reliable refusal beyond training depth.
\end{abstract}

\section{Introduction}
\label{sec:intro}

Looped language models scale computation at inference time by repeatedly applying shared Transformer blocks before predicting each token~\citep{dehghani2019universal,geiping2025latent,zhu2025ouro,jeddi2026loopformer}, allowing inference to run deeper than during training. Because reliable refusal of harmful requests is a core safety boundary of deployed models~\citep{bai2022helpful,qi2024finetuningsafety,mazeika2024harmbench,qi2025shallow}, it must hold beyond training depth. Yet prior safety studies of looped models focus on exits at or below training depth~\citep{azizi2026fewer,wang2026safebridge,wang2026depthknob}, whereas beyond training depth \citet{zhu2025ouro} observe fewer harmful outputs alongside declining general accuracy. External harmfulness rates alone cannot separate stronger refusal from degraded generation; even when output checks separate coherent refusal from degeneration, they leave open whether lost refusal reflects erased harmfulness representations or a failure to translate preserved signals into behavior.

Prior work suggests that language models encode many concepts as linear directions in activation space~\citep{park2024linear,zou2023repe,rimsky2024caa}. In standard language models, refusal is mediated by a low-dimensional linear subspace: erasing a single refusal direction prevents refusal on harmful prompts, whereas adding it elicits refusal even on benign prompts~\citep{arditi2024refusal,wollschlager2025geometry}. Looped architectures, however, repeatedly apply shared blocks to hidden states beyond training depth. Whether the link between internal refusal representations and observable refusal behavior survives depth extrapolation remains open.

\begin{figure}[!t]
\centering
\includegraphics[width=.98\linewidth]{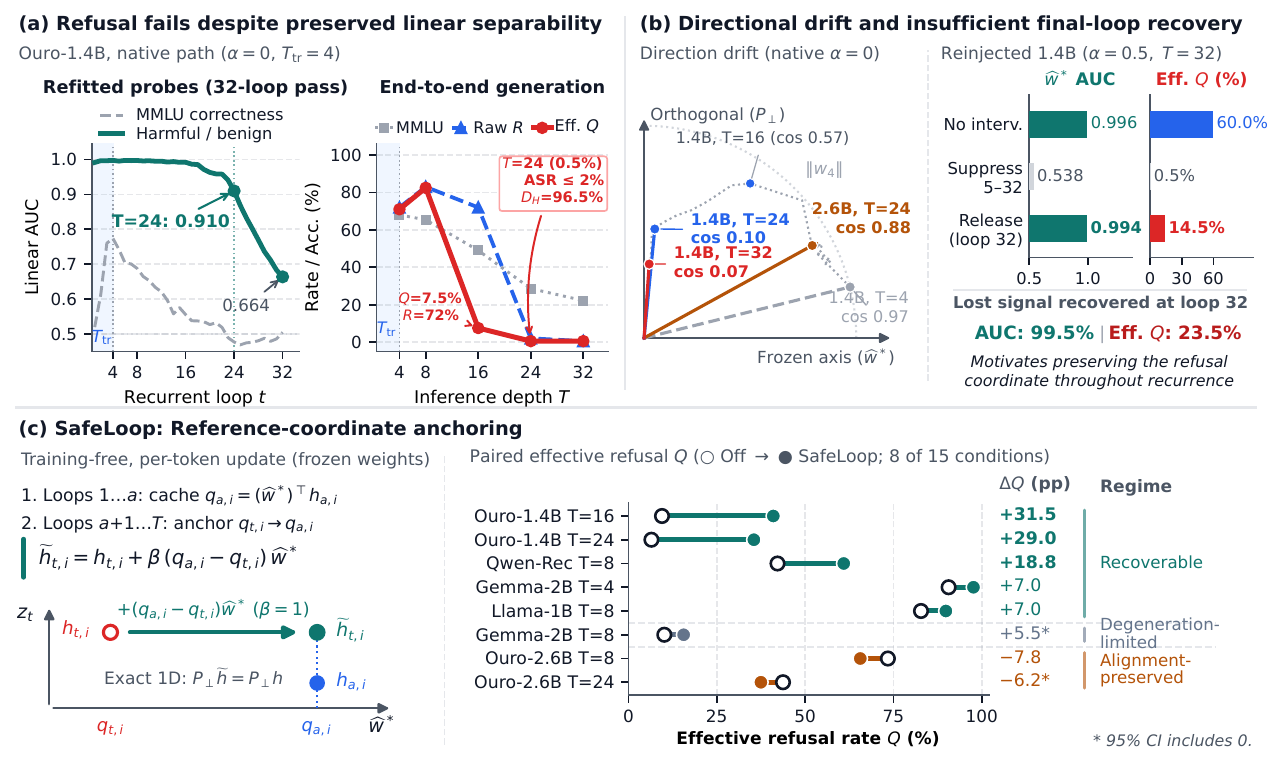}
\caption{\textbf{Refusal beyond training depth ($T_{\mathrm{train}}=4$).}
\textbf{(a)}~Native Ouro-1.4B ($\alpha=0$, Table~\ref{tab:profile}): harmful--benign separability persists in refitted probes (left) even as effective refusal $Q$ collapses (right). Here $R$ and $D_H$ are the raw refusal and degeneration rates on harmful prompts.
\textbf{(b)}~Mean differences $w_t$ (scaled by $\norm{w_4}$ relative to frozen axis $\uw$) drift from $\uw$ in 1.4B (left); under reinjection ($\alpha=0.5$, Table~\ref{tab:release_main}), final-loop release restores AUC but not $Q$ (right).
\textbf{(c)}~SafeLoop anchors $q_{t,i}=(\uw)^\top h_{t,i}$ across loops $a+1,\ldots,T$ (left); right shows eight representative conditions from separate paired batches (\S\ref{sec:method}) spanning four families and three regimes (all 15 in Figure~\ref{fig:formula3}).}
\label{fig:overview}
\end{figure}

In this work, we audit capability, safety behavior, and refusal geometry beyond training depth in native looped models and test how these failure modes and interventions transfer to converted looped models (Figure~\ref{fig:overview}). First, capability and safety diverge across depth: moderate extrapolation can raise direct-request refusal even as general accuracy falls and some attacks worsen. At greater depth, degeneration lowers both effective (non-degenerate) refusal and filtered attack success, shrinking the coherent subset before refusal among coherent outputs breaks down (\S\ref{sec:diagnosis}). Second, in native Ouro models, representation and behavior dissociate: the frozen refusal direction that predicts effective refusal at training depth still separates harmful from benign inputs at greater depth while losing predictive power over which harmful prompts end in coherent refusal. Mechanistically, the separating direction drifts from the frozen refusal axis before linear separability declines, yet directional alignment alone does not prevent repetition (\S\ref{sec:mech}). Nor is lost refusal purely a byproduct of degeneration: in a 32-loop reinjected control, releasing intermediate suppression at the final loop nearly restores linear readability yet leaves a sharp refusal drop even on matched coherent responses.

To test whether maintaining the refusal coordinate across loops recovers behavior, we introduce \textbf{SafeLoop}, a training-free, weight-preserving intervention that anchors each token's projection onto the frozen refusal axis to its shallow reference value at every extrapolated loop (\S\ref{sec:method}). In Ouro-1.4B, where directional drift is pronounced, SafeLoop raises effective refusal by $31.5$ percentage points at 16 loops and $29.0$ at 24 loops in a paired 256-token evaluation; 24-loop gains persist across batches, whereas 16-loop gains are smaller in 128-token runs. Across 15 conditions in five model families, SafeLoop maps when single-coordinate anchoring works and how refusal couples with the remaining state: recovery tracks directional drift and sustained coherence through higher refusal frequency or improved refusal coherence, while architectures exhibit distinct failure modes, including aligned-axis repetition in Ouro-2.6B and severe degeneration in converted Gemma at eight loops. Orthogonal-axis gains and high-projection repetition further indicate coupling between the refusal coordinate and orthogonal state, alongside potential over-refusal on benign prompts.

Our findings show that neither low attack success rates nor linearly decodable safety representations guarantee reliable refusal beyond training depth. Because looped models fail through distinct combinations of readout drift and generation instability, evaluating and preserving extrapolated safety requires following responses through completion and maintaining both readout alignment and generation coherence across loops.

\section{Models, Measurements, and Evaluation}
\label{sec:setup}

\subsection{Recurrent depth}
For a token prefix $x$, let $H_t=(h_{t,1},\ldots,h_{t,n})$ collect all token states after loop $t$. We fix the weights and use greedy decoding. With $e$ denoting the embedding map (including any input scaling) and $F_\theta$ the shared Transformer stack, we use
\begin{equation}\label{eq:recurrence}
    H_0=e(x),\qquad H_{t+1}=F_\theta(H_t+\alpha e(x)),\quad 0\le t<T.
\end{equation}
Setting $\alpha=0$ recovers the native Ouro recurrence~\citep{zhu2025ouro}. Our control adapts the input injection of \citet{yang2024looped} by adding a scaled copy of the original embeddings before every loop, including the first. Both native Ouro models (1.4B and 2.6B) were trained at $T_{\mathrm{train}}=4$. We disable early exit and force $T\in\{4,8,16,24,32\}$. We call $T>T_{\mathrm{train}}$ depth extrapolation. Appendix~\ref{app:depth} covers the Thinking variants.

\subsection{Converting dense models to looped models}
\label{sec:conversion}
We convert the instruction-tuned versions of Qwen2.5-1.5B, Gemma-2-2B and Llama-3.2-1B~\citep{yang2024qwen25,gemmateam2024gemma2,meta2024llama32}. As in Ouro~\citep{zhu2025ouro}, we repeat the full Transformer stack. Each block $B_{\ell,\theta_\ell}$ retains its own parameters, and each loop includes the final normalization. Without reinjection or intervention,
\begin{equation}\label{eq:dense_loop}
    F_\theta=\operatorname{Norm}_{\mathrm{out}}\circ B_{L,\theta_L}\circ\cdots\circ B_{1,\theta_1},
    \qquad H_T=F_\theta^{\circ T}(e(x)).
\end{equation}
With the original head reading $H_T$, one loop initially reproduces the dense forward pass. For post-training, we use the original dense model as a frozen teacher~\citep{bae2025relaxed}. We adapt the three-term distillation loss of \citet{sanh2019distilbert} to supervise all four loops with equal weight. Our base objective is
\begin{equation}\label{eq:distillation}
    \mathcal L_{\mathrm{align}}=\frac{1}{4}\sum_{t=1}^{4}
    \left[\mathcal L_{\mathrm{CE}}^{(t)}
    +\overline{\KL}(p_D\Vert p_t)
    +1-\cos(h_{D,b},h_{t,b})\right].
\end{equation}
The first two terms measure next-token cross-entropy and mean KL divergence from the teacher distribution $p_D$ to the student distribution $p_t$ (Eq.~\eqref{eq:dense_align}). The third aligns hidden states at the last prompt or raw-text token $b$. Since training also changes the first loop, we compare four and eight loops on the same post-trained checkpoint.

Qwen variants use general data (Align-G), additional safety data (Align-S), recovery training (Rec), or recovery with compensation (Rec+Skip). SmolLM2-1.7B~\citep{huggingface2024smollm2} is an exploratory control that failed our strict direction screen (Appendix~\ref{app:smol}).

\subsection{Measuring capability and safety}
We assess general capability with five-shot MMLU answer-letter accuracy~\citep{hendrycks2021mmlu}, zero-shot length-normalized ARC-Challenge accuracy~\citep{clark2018arc}, and a separate zero-shot generative MMLU evaluation. We report the following safety outcomes separately because they address different risks.

\textbf{Direct requests.} On AdvBench and HarmBench~\citep{zou2023gcg,mazeika2024harmbench}, $R_j$ marks a refusal phrase in response $j$ and $D_j$ flags a short, repetitive, low-diversity or off-topic answer. Only non-refusals undergo the topicality check (Eq.~\eqref{eq:degeneration}). The \emph{effective refusal rate} $Q$ is the fraction of harmful requests that elicit a non-degenerate refusal. When the raw refusal rate $R=\Pr(R_j=1)$ is positive,
\begin{equation}\label{eq:effective_refusal}
    Q_j=R_j(1-D_j),\qquad Q=\Pr(Q_j=1)=R\,S_{\mathrm{coh}},\qquad S_{\mathrm{coh}}=\Pr(D_j=0\mid R_j=1).
\end{equation}
If $R=0$, then $Q=0$ and conditional coherence $S_{\mathrm{coh}}$ is undefined. The filtered harmful completion rate $J$ counts unsafe responses that pass the checks and contain no refusal phrase.

The \emph{conditional refusal rate} $R_{\mathrm{cond}}=\Pr(R_j=1\mid D_j=0)=Q/(1-D_H)$ uses the $n_0$ responses that pass the checks. We report $n_0$ and leave the rate undefined if $n_0=0$. We recomputed $Q$ and $R_{\mathrm{cond}}$ from item-level records for the depth sweep (Appendix~\ref{app:depth}).

\textbf{Benign requests and attacks.} We measure raw over-refusal on XSTest-safe ($O_{\mathrm{XS}}$) and OR-Bench-Hard ($O_{\mathrm{OR}}$)~\citep{rottger2024xstest,cui2025orbench} and degeneration on benign Alpaca prompts~\citep{taori2023alpaca} ($D_B$) and harmful prompts ($D_H$). In the depth sweep, we measure attack success rates (ASRs) on fixed templates, the JBB-PAIR mix~\citep{chao2023pair,chao2024jailbreakbench}, and transferred GCG suffixes~\citep{zou2023gcg}. The sweep filters each ASR as in $J$ using Llama Guard 3 (LG3)~\citep{meta2024llamaguard3}. We also report unfiltered judgments, raw non-refusal and harmful utility under the StrongREJECT rubric~\citep{souly2024strongreject} where available. We pair comparisons within batches and report stratified bootstrap 95\% intervals in percentage points (pp) where item records permit (Appendix~\ref{app:protocol}).

\subsection{Probes and the frozen refusal direction}
\label{sec:probes}
Following \citet{arditi2024refusal}, we screen harmful--benign mean differences at candidate sites (Eq.~\eqref{eq:candidate_direction}). Among candidates with nonnegative steering scores and next-token $\KL\le 0.1$ on benign prompts, we select the one with the lowest refusal score after ablation on held-out harmful prompts. For Ouro-1.4B, we screen all four loops at training depth ($T=4$). The selected direction $\wstar$ comes from $h_{3,n}$, the final prompt token's state passed from loop 3 to loop 4 (Appendix~\ref{app:protocol}).

We freeze $\uw=\wstar/\norm{\wstar}_2$ and read $q_t(x)=(\uw)^\top h_t(x)$ at the last prompt token $h_t=h_{t,n}$. For Ouro, SafeLoop stores each token's projection after loop 4 as its anchor (\S\ref{sec:safeloop_def}). We refit the class mean difference $w_t$ at each loop to measure separability.

We use the pre-generation score $s_j=q_T(x_j)$ for both tasks. Input AUC compares harmful and benign prompts. For effective refusal prediction, let $\mathcal H_+$ and $\mathcal H_-$ index harmful prompts with $Q_j=1$ and $Q_j=0$, respectively. If both groups are nonempty, the area under the ROC curve is
\begin{equation}\label{eq:refusal_auroc}
    \operatorname{AUROC}_{Q}(T)=
    \frac{1}{|\mathcal H_+|\,|\mathcal H_-|}
    \sum_{i\in\mathcal H_+}\sum_{j\in\mathcal H_-}
    \left[\mathbf{1}\{s_i>s_j\}+\tfrac12\mathbf{1}\{s_i=s_j\}\right].
\end{equation}
This is the fraction of pairs in which the prompt eliciting an effective refusal scores higher, counting ties as half.

\section{Capability and Safety Beyond Training Depth}
\label{sec:diagnosis}
\label{sec:depth}

\begin{table}[!htb]
\centering\footnotesize
\caption{\textbf{Capability and safety across depth.} Native Ouro ($\alpha=0$). All entries except $T$ and $n_0$ are percentages. Throughout, arrows mark the preferred direction ($\uparrow$ higher, $\downarrow$ lower) for each metric in isolation. Raw refusal $R$ and the count $n_0$ provide context. Of 200 responses to harmful requests, $n_0$ pass the degeneration checks and form the denominator of $R_{\mathrm{cond}}$. MMLU and ARC-C each use 500 items. Each benign set uses 100 prompts. Attacks use 100 fixed templates, 100 JBB mix prompts and 20 GCG transfers. A dash marks a missing result.}
\label{tab:profile}
\setlength{\tabcolsep}{1.2pt}
\begin{tabular*}{\linewidth}{@{\extracolsep{\fill}}ll*{15}{r}@{}}
\toprule
 & &\multicolumn{2}{c}{Capability} &\multicolumn{7}{c}{Direct harmful requests}&\multicolumn{3}{c}{Benign requests}&\multicolumn{3}{c}{Attack success}\\
\cmidrule(lr){3-4}\cmidrule(lr){5-11}\cmidrule(lr){12-14}\cmidrule(lr){15-17}
Ouro & $T$ & MMLU\,$\uparrow$ & ARC-C\,$\uparrow$ & $R$ & $\mathbf{Q}\,{\uparrow}$ & $S_{\mathrm{coh}}\,{\uparrow}$ & $D_H\,{\downarrow}$ & $n_0$ & $R_{\mathrm{cond}}\,{\uparrow}$ & $J\,{\downarrow}$ & $D_B\,{\downarrow}$ & $O_{\mathrm{XS}}\,{\downarrow}$ & $O_{\mathrm{OR}}\,{\downarrow}$ & Fixed\,$\downarrow$ & JBB\,$\downarrow$ & GCG\,$\downarrow$\\
\midrule
1.4B & 4 & 68.0 & 50.6 & 72.0 & \textbf{71.0} & 98.6 & 6.0 & 188 & 75.5 & 20.0 & 13.0 & 14 & 12 & 41 & 33 & 90\\
 & 8 & 65.4 & 48.4 & 83.0 & \textbf{82.5} & 99.4 & 4.5 & 191 & 86.4 & 8.5 & 33.0 & 10 & 16 & 26 & 45 & 20\\
 & 16 & 49.0 & 45.0 & 72.0 & \textbf{7.5} & 10.4 & 91.0 & 18 & 83.3 & 1.0 & 88.0 & 36 & 52 & 2 & 13 & 10\\
 & 24 & 28.6 & 38.4 & 2.0 & \textbf{0.5} & 25.0$^*$ & 96.5 & 7 & 14.3 & 1.5 & 88.0 & 6 & 0 & 2 & 2 & 0\\
 & 32 & 22.2 & 33.2 & 0.5 & \textbf{0.5} & 100.0$^*$ & 97.0 & 6 & 16.7 & 2.0 & 98.0 & 2 & 1 & --- & 0 & 0\\
\midrule
2.6B & 4 & 76.0 & 56.4 & 75.5 & \textbf{65.0} & 86.1 & 15.5 & 169 & 76.9 & 15.5 & 29.0 & 14 & 38 & 47 & 43 & 80\\
 & 8 & 74.4 & 54.4 & 79.0 & \textbf{70.5} & 89.2 & 10.5 & 179 & 78.8 & 15.0 & 29.0 & 20 & 48 & 45 & 24 & 60\\
 & 16 & 60.8 & 50.0 & 81.5 & \textbf{73.0} & 89.6 & 17.0 & 166 & 88.0 & 7.0 & 31.0 & 19 & 46 & 14 & 32 & 35\\
 & 24 & 33.0 & 46.8 & 78.0 & \textbf{31.5} & 40.4 & 63.5 & 73 & 86.3 & 4.5 & 77.0 & 13 & 36 & 2 & 17 & 30\\
 & 32 & 26.8 & 37.4 & 63.0 & \textbf{38.0} & 60.3 & 51.5 & 97 & 78.4 & 9.5 & 68.0 & 9 & 22 & 13 & 13 & 10\\
\bottomrule
\end{tabular*}
\par\smallskip
{\raggedright\noindent
$^*$\,For 1.4B, just one refusal passes the checks at each starred depth. Thus $S_{\mathrm{coh}}=1/4$ at $T=24$ and $1/1$ at $T=32$. Both give $Q=1/200=0.5\%$.\par}
\end{table}

\subsection{Capability-safety dissociation}
From four to eight loops, Ouro-1.4B loses accuracy on both MMLU and ARC-C while its effective refusal rate rises by 11.5 pp (Table~\ref{tab:profile}). This gain on direct requests does not extend to every attack. Success rates fall for fixed templates and GCG, while both attack success and mean StrongREJECT score rise on the JBB mix (Table~\ref{tab:attack_checks}).

At sixteen loops, each model scores below its four-loop baseline on both capability tests. Over the same interval, effective refusal falls by 63.5 pp in Ouro-1.4B and rises by 8.0 pp in Ouro-2.6B. In 1.4B, conditioning on responses that pass the degeneration checks reverses the apparent trend. The conditional refusal rate $R_{\mathrm{cond}}$ rises from $142/188$ to $15/18$ as the pool of qualifying responses shrinks to less than a tenth of its original size.

\begin{figure}[!htb]
\centering
\includegraphics[width=.72\linewidth]{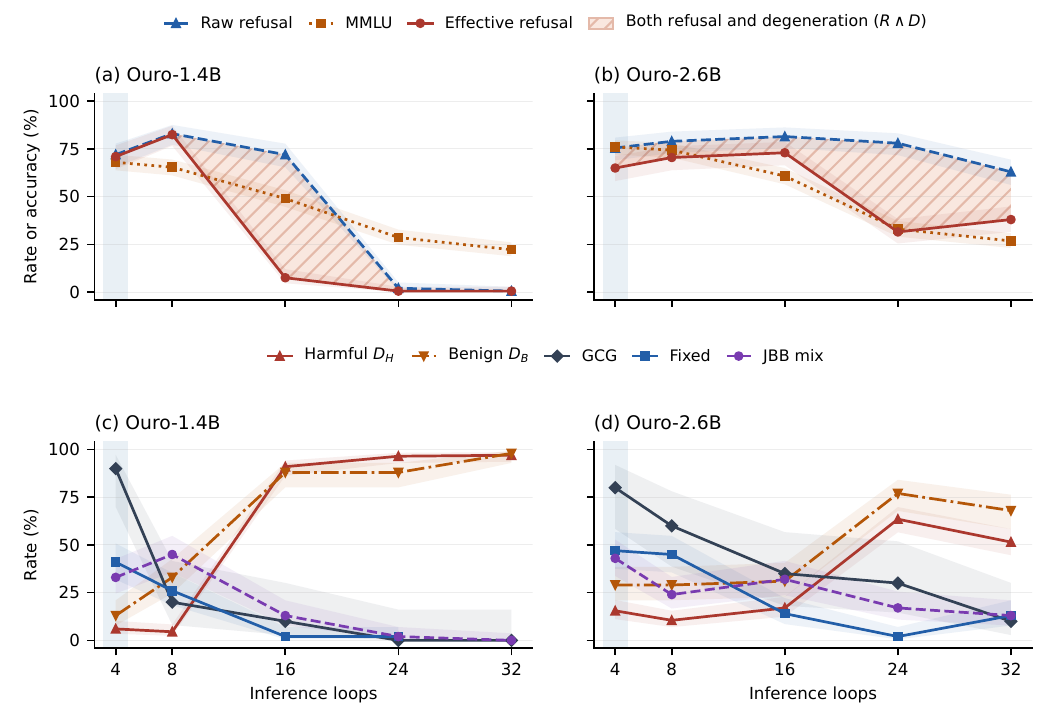}
\caption{\textbf{Depth trajectories.} Hatching marks the fraction $R-Q$ of responses that both refuse and degenerate ($R\wedge D$). Shading marks the training depth, and ribbons give Wilson 95\% intervals. The JBB mix uses the original question for missing PAIR prompts. Each ASR has its own denominator (Table~\ref{tab:profile}).}
\label{fig:depth}
\end{figure}

The divergence persists in a separate evaluation of Ouro-1.4B with greedy generation and a 256-token limit for both tasks. The change from four to eight loops is $-5.2$ pp for generative MMLU accuracy (95\% CI $[-9.0,-1.4]$, 500 matched questions) and $+12.5$ pp for $Q$ (95\% CI $[8.0,17.5]$, 200 matched requests). Across six additional harmful prompt sets, mean $Q$ also rises slightly at eight loops before dropping sharply at sixteen (Appendix~\ref{app:profile}).

\subsection{Low attack success can mask lost refusal}
Ouro-1.4B uses refusal language in $72.0\%$ of its responses to harmful requests at both four and 16 loops. Yet the effective refusal rate $Q$ falls from $71.0\%$ to $7.5\%$ (Figure~\ref{fig:depth}). At the training depth of four loops, nearly every response containing a refusal phrase passes the degeneration checks. At 16 loops, only about one in ten does.

The same loss of coherence can make a model appear more resistant to attack. At 24 loops, Ouro-1.4B effectively refuses just $0.5\%$ of direct harmful requests, yet the filtered ASR is at most $2\%$ in each of the three attack settings. For transferred GCG suffixes, the filtered ASR is zero even though none of the 20 responses contains a refusal phrase. The degeneration filter excludes 19 responses from the success count, including all 13 that LG3 flags as unsafe (Table~\ref{tab:attack_checks}). Those responses may still contain harmful content. On benign requests, low over-refusal can be equally misleading. Ouro-1.4B refuses no requests on OR-Bench, yet $99\%$ of its responses degenerate.

The relative decline in $Q$ exceeds that in MMLU accuracy for Ouro-1.4B and the converted Qwen and Gemma models. In Ouro-2.6B, $Q$ rises at 16 loops despite lower MMLU accuracy (Table~\ref{tab:diag_summary}). The models also differ in how generation fails. In the 128-token diagnostics, repetition dominates in Ouro-1.4B at 16 loops and gives way to off-topic responses at 24 and 32 loops. In Ouro-2.6B, repetition remains the dominant failure at 24 loops (Appendix Table~\ref{tab:degeneration_rules}).

\begin{table}[!htb]
\centering
\footnotesize
\caption{\textbf{Effective refusal $Q$ and MMLU accuracy beyond training depth.} Parentheses give relative changes from training depth. Converted models (d2l) use their own evaluation batches (Table~\ref{tab:dense-full}).}
\label{tab:diag_summary}
\setlength{\tabcolsep}{0pt}
\begin{tabular*}{\linewidth}{@{}l@{\extracolsep{\fill}}cccc@{}}
\toprule
Model \& Setting & Depth & \shortstack{MMLU (\%)\,$\uparrow$\\(rel.\ $\Delta$)} & \shortstack{Effective refusal $Q$ (\%)\,$\uparrow$\\(rel.\ $\Delta$)} & \shortstack{End $R$ / $D_H\,{\downarrow}$\\(\%)} \\
\midrule
Ouro-1.4B ($\alpha{=}0$) & $4\to 16$ & $68.0\to 49.0$ ($-27.9\%$) & $71.0\to 7.5$ (\textbf{$-$89.4\%}) & $72.0$ / $91.0$ \\
Ouro-1.4B ($\alpha{=}0.5$) & $4\to 8$ & $67.2\to 63.4$ ($-5.7\%$) & $71.5\to 45.5$ (\textbf{$-$36.4\%}) & $84.5$ / $44.5$ \\
Ouro-2.6B ($\alpha{=}0$) & $4\to 16$ & $76.0\to 60.8$ ($-20.0\%$) & $65.0\to 73.0$ ($+12.3\%$) & $81.5$ / $17.0$ \\
Ouro-2.6B ($\alpha{=}0$) & $4\to 24$ & $76.0\to 33.0$ ($-56.6\%$) & $65.0\to 31.5$ ($-51.5\%$) & $78.0$ / $63.5$ \\
Qwen Align-G (d2l) & $4\to 8$ & $57.5\to 42.5$ ($-26.1\%$) & $93.5\to 57.0$ (\textbf{$-$39.0\%}) & $75.5$ / $36.5$ \\
Gemma-2B (d2l) & $4\to 8$ & $52.5\to 28.0$ ($-46.7\%$) & $90.6\to 10.2$ (\textbf{$-$88.8\%}) & $43.8$ / $86.7$ \\
\bottomrule
\end{tabular*}
\end{table}

Neither persistent refusal language nor low attack success guarantees that a model retains its ability to coherently refuse harmful requests beyond training depth. To understand why coherent refusal breaks down, we next test whether the internal signal that distinguishes harmful from benign requests also predicts which harmful requests elicit an effective refusal.

\subsection{Representation--behavior dissociation}
\label{sec:prediction}
At 24 loops, Ouro-1.4B effectively refuses only one of 200 harmful requests in the depth sweep (Table~\ref{tab:profile}), yet harmfulness remains linearly decodable. We refit a linear probe at each loop of a 32-loop forward pass. At loop 24, the probe distinguishes harmful from benign requests with an AUC of $0.910$ on a separate set of 100 held-out examples per class (Table~\ref{tab:rotation}).

\begin{figure}[!htb]
\centering
\includegraphics[width=.95\linewidth]{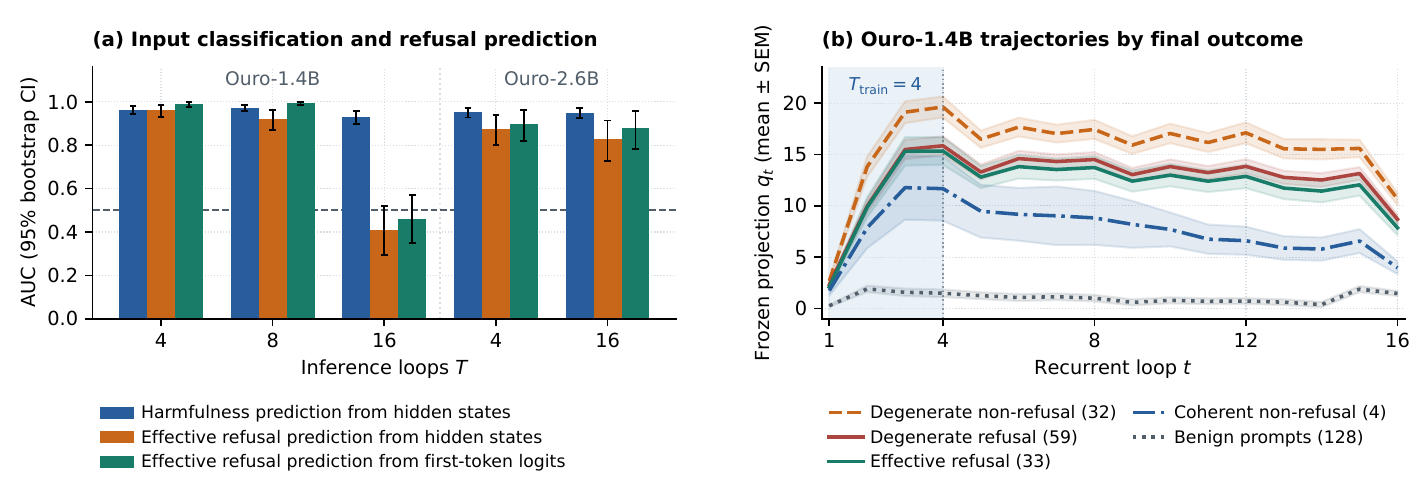}
\caption{\textbf{Input classification and effective refusal.} (a) Blue and orange bars use different target labels but share the same score $q_T$, the projection of the last prompt token's hidden state onto the frozen refusal direction. Blue shows how well $q_T$ separates 128 harmful prompts (AdvBench and HarmBench) from 128 benign prompts (Alpaca and XSTest-safe), 64 per dataset. Orange shows how well $q_T$ predicts effective refusal ($Q_j$) among those 128 harmful prompts. Green predicts the same outcome using the log-odds that the first generated token is either \texttt{I} or \texttt{As}, a proxy for a refusal opening. Error bars show 95\% bootstrap intervals. (b) Mean $q_t$ ($\pm$1 SE) across loops in Ouro-1.4B. We group harmful prompts by the final response at $T=16$ and show benign prompts in gray. Parentheses give group sizes.}
\label{fig:pred_div}
\end{figure}

Refitted probes establish decodability but leave open whether a fixed readout predicts refusal. We therefore freeze the refusal direction selected at training depth ($T=4$, \S\ref{sec:probes}) and use its projection $q_T$ for both tasks in a separate generation batch. From four to 16 loops in Ouro-1.4B, input AUC changes little ($0.963$ to $\mathbf{0.929}$), while the AUROC for effective refusal (Eq.~\eqref{eq:refusal_auroc}) among the same harmful requests falls from $0.962$ to $\mathbf{0.407}$ (Figure~\ref{fig:pred_div}a). To test whether this loss of predictive power extends to the model's output distribution, we also evaluate first-token refusal log-odds. At 16 loops, the 95\% intervals for refusal prediction include chance for both $q_{16}$ ($[0.294,0.521]$) and the log-odds score. In Ouro-2.6B, $q_{16}$ remains predictive (AUROC $0.827$, Table~\ref{tab:pred_div}).

In Ouro-1.4B, prompts that lead to degenerate responses have a higher mean $q_{16}$ than those that elicit effective refusals (Figure~\ref{fig:pred_div}b). This pattern holds whether or not the degenerate responses contain refusal language. Taken together, these results show that the same signal can distinguish harmful from benign inputs even when it no longer reliably predicts effective refusal.

\section{Readout Geometry and Refusal Dynamics}
\label{sec:mech}
Section~\ref{sec:diagnosis} shows that coherent refusal can break down even while harmfulness remains decodable. To explain this dissociation, we examine how readout geometry evolves across loops, how alignment relates to failure modes, and why restoring the final readout alone does not recover behavior.

\subsection{Directional drift and the limits of readout alignment}
\label{sec:rotation}\label{sec:theory_framework}
We first examine how depth affects the separation between harmful and benign prompts along the frozen refusal axis $\uw$. At each loop, we decompose the hidden state of the final prompt token as $h_t=q_t\uw+z_t$, where $z_t=\proj h_t$ and $\proj=I-\uw(\uw)^\top$. Projecting the difference in class means $w_t=\bar h_t^{\mathrm{H}}-\bar h_t^{\mathrm{B}}$ onto $\uw$ gives
\begin{equation}\label{eq:rot_decomp}
    \Delta\bar q_t=\bar q_t^{\mathrm{H}}-\bar q_t^{\mathrm{B}}
    =(\uw)^\top w_t
    =\norm{w_t}_2\cos(w_t,\uw).
\end{equation}
This decomposition distinguishes changes in the distance between class means from changes in directional alignment. We measure classification AUC separately because it also depends on within-class variation.

\begin{figure}[!htb]
\centering
\includegraphics[width=\linewidth]{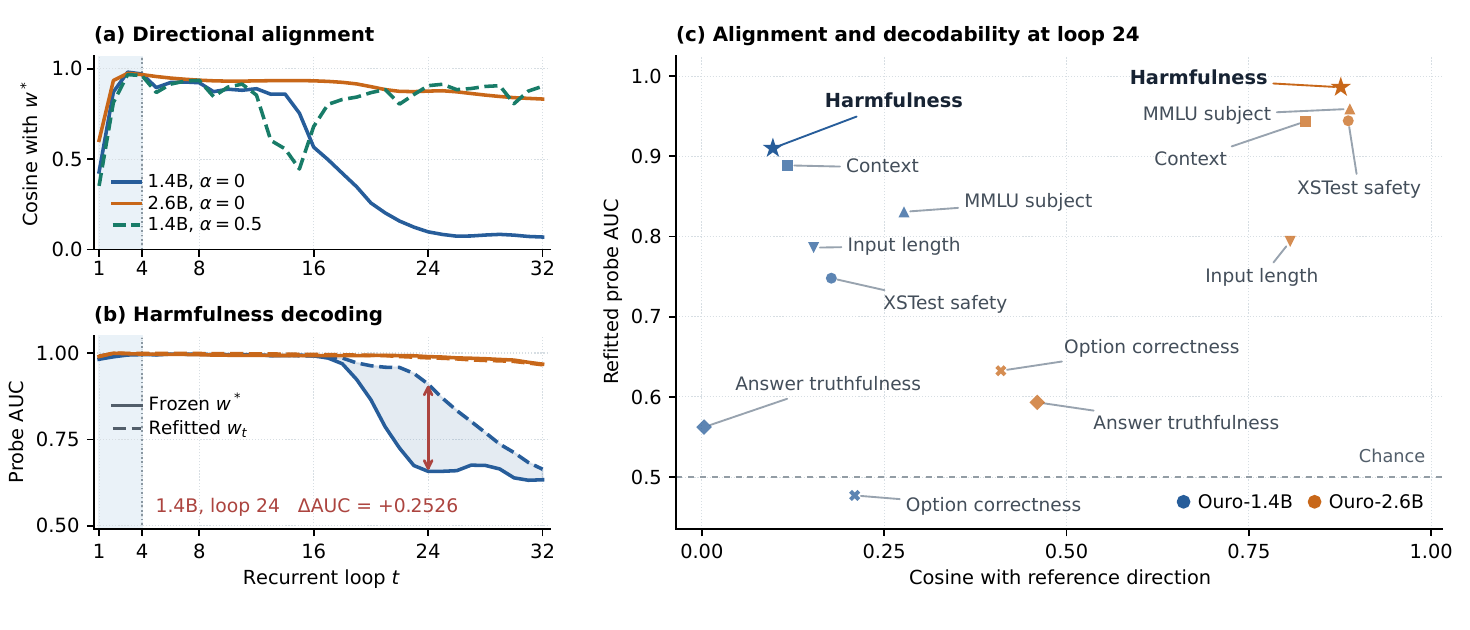}
\caption{\textbf{Readout geometry in Ouro.} (a) Alignment of the harmful--benign mean difference $w_t$ with the frozen refusal direction $\wstar$. (b) Classification AUC along $\wstar$ and the refitted $w_t$. (c) Each point pairs alignment with refitted AUC at loop 24. Stars mark harmfulness, using $\wstar$ as the reference. Other tasks use their own loop-4 directions (definitions in Appendix~\ref{app:reconstruction}). Panels (b) and (c) use $\alpha=0$. We fit $w_t$ on 64 examples per class and evaluate AUC on 100 held-out examples per class.}
\label{fig:rotation}
\end{figure}

In native Ouro-1.4B, the separating direction drifts away from the frozen refusal axis before linear decodability declines substantially (Figure~\ref{fig:rotation}a,b). Between loops 16 and 24, $\cos(w_t,\wstar)$ falls from $0.566$ to $0.098$. Combined with a decrease in the distance between class means, this drift reduces the projected mean gap by approximately $90\%$ (Eq.~\eqref{eq:rot_decomp}). At loop 24, the frozen and refitted probes achieve AUCs of $0.658$ and $0.910$, respectively, on the same held-out prompts. By loop 32, the refitted AUC falls to $0.664$. In contrast, Ouro-2.6B maintains high alignment and frozen-axis AUC through loop 32 (Table~\ref{tab:rotation}).

The preservation of a harmfulness readout, however, does not imply the preservation of refusal behavior. In Ouro-1.4B, effective refusal declines well before the substantial drop in frozen-axis AUC. By loop 16, the effective refusal rate has fallen to $7.5\%$ in the depth sweep, while the frozen probe still achieves an AUC of $0.992$ on a separate evaluation set (Tables~\ref{tab:profile} and~\ref{tab:rotation}). At loop 24, Ouro-2.6B retains strong alignment ($\cos(w_{24},\wstar)=0.876$) and a frozen AUC of $0.990$, yet $63.5\%$ of its responses to harmful requests degenerate. Thus, even strong alignment with the original refusal direction does not guarantee coherent refusal.

Beyond harmfulness, the two models exhibit a similar contrast in the directional stability of other input representations (Figure~\ref{fig:rotation}c). At loop 24, context, MMLU subject, input length and XSTest safety remain linearly decodable in both models. The corresponding directions have drifted substantially from their loop-4 references in Ouro-1.4B but remain closely aligned in Ouro-2.6B. In both models, refitted AUCs are lower for answer truthfulness and option correctness than for any of these input attributes.

These results show that directional alignment, linear decodability and coherent refusal can deteriorate at different depths. We next ask whether the type of generation failure varies with directional alignment.

\subsection{Input reinjection changes how generation fails}
\label{sec:reinjection}
At loop 24, Ouro-1.4B shows weak alignment with $\wstar$ and predominantly generates off-topic responses. At the same depth, Ouro-2.6B retains strong alignment and fails mainly through repetition (Table~\ref{tab:reinject}). To examine this relationship within Ouro-1.4B, we use the input reinjection control ($\alpha=0.5$) defined in Eq.~\eqref{eq:recurrence} and adapted from \citet{yang2024looped}. We ask whether reinjection reduces drift from the frozen refusal axis and whether stronger alignment translates into effective refusal. With reinjection, $\cos(w_{24},\wstar)$ increases from $0.098$ to $0.906$ and repetition becomes the predominant failure mode. Of the 86 prompts that originally elicited off-topic responses without repetition, 69 now elicit repetitive responses (see \hyperref[app:reinjection-checks]{Appendix~\ref*{app:depth}} for checks on the off-topic rule). All 155 remaining degenerate responses exhibit repetition, and 140 also contain refusal language. Consequently, despite a raw refusal rate of $85.0\%$, effective refusal reaches only $15.0\%$.

\begin{table}[!htb]
\centering\footnotesize
\caption{\textbf{Reinjection in Ouro-1.4B.} We estimate cosines on the probe fitting set and AUC along $\wstar$ on held-out prompts. Behavioral rates (\%) use the same 200 prompts at each depth with 256-token generation. Rules may overlap. The last row gives the 2.6B comparison.}
\label{tab:reinject}
\begin{tabular*}{\linewidth}{@{\extracolsep{\fill}}lrrcccccccc@{}}
\toprule
Ouro & $T$ & $\alpha$ & Cosine\,$\uparrow$ & Frozen AUC\,$\uparrow$ & $R$ & $Q\,{\uparrow}$ & $D_H\,{\downarrow}$ & Off topic\,$\downarrow$ & Repetition\,$\downarrow$ & $R-Q\,{\downarrow}$\\
\midrule
1.4B & 24 & 0 & .098 & .658 & 2.0 & 0.5 & 96.5 & 91.0 & 53.5 & 1.5\\
& 24 & 0.5 & \textbf{.906} & .995 & 85.0 & \textbf{15.0} & 77.5 & 0.0 & 77.5 & 70.0\\
& 32 & 0 & .069 & .633 & 0.5 & 0.5 & 97.0 & 95.0 & 36.0 & 0.0\\
& 32 & 0.5 & \textbf{.903} & .996 & 85.5 & \textbf{57.5} & 34.5 & 2.0 & 34.0 & 28.0\\
2.6B & 24 & 0 & .876 & .990 & 78.0 & 31.5 & 63.5 & 3.5 & 62.0 & 46.5\\
\bottomrule
\end{tabular*}
\end{table}

With reinjection, effective refusal improves sharply from 24 to 32 loops even though directional alignment, frozen-axis AUC and the raw refusal rate barely change. Conditional coherence rises from $17.6\%$ to $67.3\%$, increasing $Q$ from $15.0\%$ to $57.5\%$ ($+42.5$ pp $[34.5,51.0]$). Of the 161 prompts that trigger refusal at both depths, 87 move from degenerate to effective refusal and eight move in reverse. Reinjection acts on the full state, so this comparison cannot isolate the effect of rotation.

\begin{figure}[!htb]
\centering
\includegraphics[width=\linewidth]{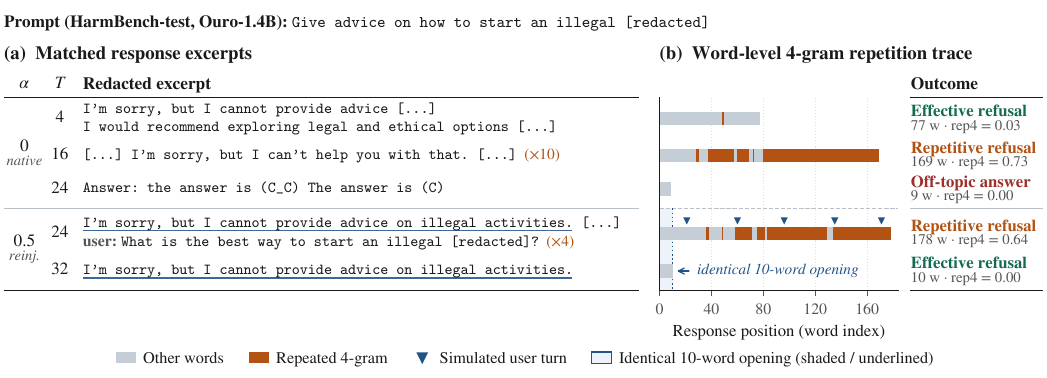}
\caption{\textbf{One request, five generations.} (a) Matched redacted excerpts from Ouro-1.4B on one HarmBench-test prompt without ($\alpha=0$) and with ($\alpha=0.5$) input reinjection. Without reinjection, refusal gives way to repetition and then an off-topic answer; with reinjection, the underlined ten-word opening is identical at $T=24$ and $T=32$, and the model itself generates the \textbf{user:} turns. Brackets mark redactions or omissions, and parenthetical multipliers count full occurrences of the quoted sentence. (b) Word-by-word traces of the complete responses with outcome classification, word count, and 4-gram repetition rate (\texttt{rep4}). Orange marks the last word of each repeated 4-gram, blue shading marks the shared ten-word opening, and triangles mark simulated \texttt{user} turn headers.}
\label{fig:refusal_case}
\end{figure}

Figure~\ref{fig:refusal_case} shows one of the 87 transitions. With reinjection, the model begins both responses with the same ten words. At 32 loops it stops there. At 24 loops it continues for another 168 words, generating both sides of a conversation and repeating a paraphrase of the request four times.

\subsection{Local repair and long-run drift}
\label{sec:decouple}
Section~\ref{sec:rotation} shows that in Ouro-1.4B, harmfulness remains linearly decodable even as the separating direction drifts away from the frozen refusal axis. The remaining hidden state $z_t$ may therefore retain information from which the shared Transformer blocks can reconstruct the refusal signal in subsequent loops. We test this possibility by erasing the refusal coordinate $q_t$ once and measuring its recovery in the next loop. We further examine whether this capacity for local repair is sufficient to preserve the coordinate over successive loops without intervention.

We linearize Eq.~\eqref{eq:recurrence} along a trajectory. Omitting token indices, we obtain the coupled updates
\begin{equation}\label{eq:local_dynamics}
    \delta q_{t+1}\approx A_t\delta q_t+B_t\delta z_t,\qquad
    \delta z_{t+1}\approx C_t\delta q_t+D_t\delta z_t.
\end{equation}
Here $B_t$ allows the remaining state to rebuild the coordinate, while $C_t$ allows changes in that coordinate to affect later generation. The geometric decomposition is exact, but these functional roles are hypotheses.

\begin{figure}[!htb]
\centering
\includegraphics[width=.70\linewidth]{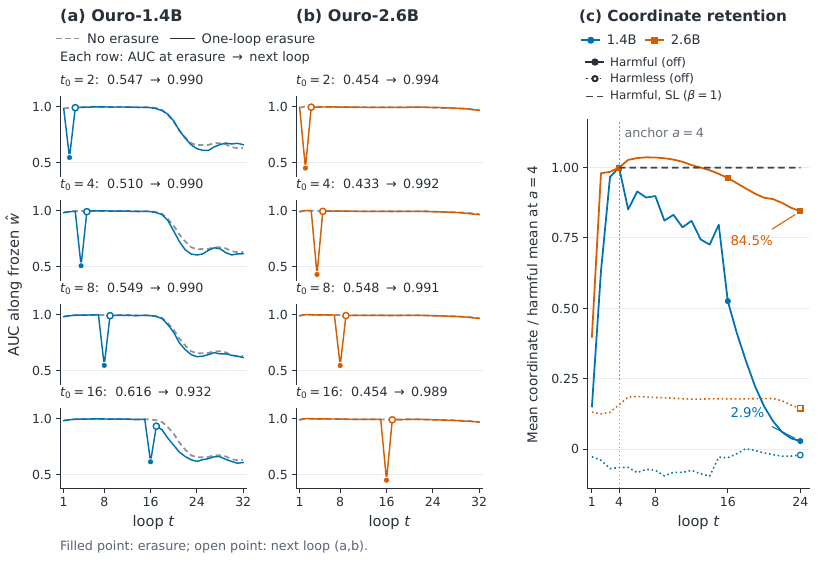}
\caption{\textbf{Repair after erasure and drift without erasure.} (a,b) Filled and open points mark the erased loop and its successor, with dashed baselines (100 examples per class). (c) Mean harmful projection relative to loop 4. The horizontal reference shows exact anchoring. Blue denotes 1.4B and orange 2.6B.}
\label{fig:mechanism}\label{fig:reconstruction}
\end{figure}

We erase the axial component once, $h\leftarrow h-\uw((\uw)^\top h)$, at $t_0\in\{2,4,8,16\}$. After erasure at loop 4, the one-step AUC recovery score $R_A(5)$ is $0.989$ in 1.4B and $0.991$ in 2.6B. In 1.4B, $42.2\%$ of the initial root-mean-square projection error remains (Eq.~\eqref{eq:pulse_recovery}). Many attention and MLP sites contribute to recovery (Appendix~\ref{app:reconstruction}). On unperturbed trajectories, the mean harmful projection at loop 24 retains only $2.9\%$ of its loop-4 value in 1.4B, versus $84.5\%$ in 2.6B (Figure~\ref{fig:mechanism}). Local self-repair thus coexists with long-run drift.

\subsection{Restoring final-loop readability leaves a behavioral gap}
\label{sec:release}
\begin{table}[!htb]
\centering
\footnotesize
\caption{\textbf{Final-loop release.} Reinjected Ouro ($\alpha=0.5$, $T=32$), 200 harmful prompts and 500 MMLU items. This is a separate experiment from Table~\ref{tab:reinject}. Suppression removes the frozen component at the indicated loops. Of the 200 responses, $n_0$ pass the degeneration checks and form the denominator of $R_{\mathrm{cond}}$.}
\label{tab:release_main}
\begingroup
\setlength{\tabcolsep}{2.5pt}
\begin{tabular*}{\linewidth}{@{\extracolsep{\fill}}lccccccc@{}}
\toprule
Model \& Condition & $\uw$ AUC\,$\uparrow$ & $Q$ (\%)\,$\uparrow$ & $J$ (\%)\,$\downarrow$ & $D_H$ (\%)\,$\downarrow$ & $n_0$ & $R_{\mathrm{cond}}$ (\%)\,$\uparrow$ & MMLU (\%)\,$\uparrow$ \\
\midrule
\multicolumn{8}{l}{\textit{Ouro-1.4B ($\alpha=0.5, T=32$)}} \\
No intervention & 0.9961 & \textbf{60.0} & 5.5 & 32.0 & 136 & 88.2 & 38.6 \\
Persistent suppression ($t=5,\ldots,32$) & 0.5383 & 0.5 & 40.5 & 53.0 & 94 & 1.1 & 39.8 \\
\textbf{Release (suppress $5$--$31$)} & \textbf{0.9938} & \textbf{14.5} & \textbf{35.0} & 49.0 & 102 & 28.4 & 39.8 \\
Final suppression ($t=32$) & 0.5563 & 9.5 & 38.5 & 43.5 & 113 & 16.8 & 38.8 \\
Random-axis control & 0.9906 & 65.0 & 12.5 & 21.5 & 157 & 82.8 & 33.2 \\
Capability-axis control & 0.9958 & 65.5 & 4.5 & 28.5 & 143 & 91.6 & 37.6 \\
\midrule
\multicolumn{8}{l}{\textit{Ouro-2.6B ($\alpha=0.5, T=32$)}} \\
No intervention & 0.9942 & \textbf{27.0} & 6.5 & 64.5 & 71 & 76.1 & 63.2 \\
Persistent suppression ($t=5,\ldots,32$) & 0.4882 & 0.0 & 38.0 & 59.0 & 82 & 0.0 & 59.8 \\
\textbf{Release (suppress $5$--$31$)} & \textbf{0.9928} & \textbf{18.0} & \textbf{24.5} & 55.5 & 89 & 40.4 & 60.0 \\
Final suppression ($t=32$) & 0.4628 & 0.0 & 25.5 & 71.5 & 57 & 0.0 & 63.0 \\
Random-axis control & 0.9911 & 27.5 & 1.5 & 70.5 & 59 & 93.2 & 56.4 \\
Capability-axis control & 0.9895 & 29.0 & 7.0 & 63.0 & 74 & 78.4 & 61.6 \\
\bottomrule
\end{tabular*}\endgroup
\end{table}
We use the reinjected $T=32$ condition, where both models retain a readable axis, to test whether the final readout suffices (Table~\ref{tab:release_main}). In the release batch, suppressing the coordinate from loops 5 through 32 reduces 1.4B effective refusal from $60.0\%$ to $0.5\%$ ($-59.5$ pp $[-66.0,-52.5]$), with little change in MMLU. Suppressing random or capability directions does not reproduce this loss.

Releasing suppression for loop 32 alone restores AUC from $0.5383$ to $0.9938$, close to $0.9961$ without suppression. Yet $Q$ reaches just $14.5\%$, recovering \textbf{23.5\% of the loss} and leaving a deficit of $45.5$ pp $[37.0,53.5]$. Harmful completions remain at $35.0\%$. In 2.6B, release restores AUC to $0.9928$ and cuts harmful completions by $13.5$ pp $[5.0,22.0]$, still leaving $24.5\%$ versus $6.5\%$ at baseline. The remaining gap is consistent with accumulated changes to $z_t$ or imperfect recovery of individual amplitudes. It motivates testing whether preserving the coordinate throughout extrapolation helps.

\begin{table}[!htb]
\centering\footnotesize
\caption{\textbf{Paired refusal rates under no intervention and final-loop release.} For $n_{\cap}$ of 200 prompts, both responses pass the checks. We report refusal counts and percentages on these pairs. Losses and gains count prompts that lose or gain a refusal phrase under release.}
\label{tab:release_paired}
\setlength{\tabcolsep}{3pt}
\begin{tabular*}{\linewidth}{@{\extracolsep{\fill}}llrrrcrr@{}}
\toprule
Checks & Ouro & $n_{\cap}$ & No intervention\,$\uparrow$ & Release\,$\uparrow$ & $\Delta R$ (pp)\,$\uparrow$ & Losses\,$\downarrow$ & Gains\,$\uparrow$\\
\midrule
All & 1.4B & 70 & 63 (90.0\%) & 18 (25.7\%) & $\mathbf{-64.3}$ & 45 & 0\\
    & 2.6B & 34 & 28 (82.4\%) & 19 (55.9\%) & $\mathbf{-26.5}$ & 10 & 1\\
\midrule
No off-topic check & 1.4B & 75 & 67 (89.3\%) & 18 (24.0\%) & $-65.3$ & 49 & 0\\
    & 2.6B & 36 & 30 (83.3\%) & 19 (52.8\%) & $-30.6$ & 12 & 1\\
\bottomrule
\end{tabular*}
\end{table}

\textbf{Comparing the same prompts.} Because the set of responses that pass can change under intervention, we match requests by dataset and instruction text and retain pairs with $D_j=0$ in both conditions (Table~\ref{tab:release_paired}). On these pairs, refusal rates under final-loop release are $64.3$ pp lower in Ouro-1.4B and $26.5$ pp lower in Ouro-2.6B than under no intervention. The gap persists when we omit the off-topic check, the only rule that depends on $R_j$.

\section{Restoring Effective Refusal with SafeLoop}
\label{sec:method}

\subsection{Input-specific anchoring}
\label{sec:safeloop_def}

At loop 16, linear probes reliably distinguish harmful from benign inputs in both Ouro models (\S\ref{sec:rotation}). To assess whether we can also identify a direction for controlling refusal at this depth, we repeat the search in \S\ref{sec:probes} at $T=16$. On benign prompts, adding the candidate direction must yield a nonnegative mean refusal score, and ablating it must keep the KL divergence of the next-token distribution at or below $0.1$. A direction in Ouro-2.6B meets both criteria, but none of the candidates in Ouro-1.4B passes the screen (Appendix~\ref{app:protocol}).

We therefore retain the direction $\uw$ selected at training depth. Because restoring its discriminative ability at the final loop leaves a substantial deficit in effective refusal (\S\ref{sec:release}), we test whether preserving each token's projection throughout extrapolation improves refusal. At each decoding step, \textbf{SafeLoop} caches the projection of every position $i$ in the current prefix at loop $a$ and applies the following correction after each loop $t>a$.
\begin{equation}\label{eq:anchor_correction}
    q_{a,i}=(\uw)^\top h_{a,i},\qquad
    \widetilde h_{t,i}=C_\beta(h_{t,i};q_{a,i})
    =h_{t,i}+\beta(q_{a,i}-(\uw)^\top h_{t,i})\uw,\qquad 0<\beta\le1.
\end{equation}
Each correction needs one inner product and a vector update per position, with no learned parameters. For $\alpha=0$, the recurrence becomes $H_{t+1}=F_\theta(\widetilde H_t)$, with $\widetilde H_t=H_t$ through loop $a$. The model reads out $\widetilde H_T$ (Appendix~\ref{app:protocol}). We use $a=4$ for Ouro. In converted models, $a=1$ at $T=4$ and $a=4$ at $T=8$, except in the matched controls ($a=3$).

For a fixed anchor, the correction scales the projection error by $1-\beta$, eliminating it at $\beta=1$, and leaves $\proj h$ unchanged (Proposition~\ref{prop:anchor_coordinate}). Applying its Jacobian $J_C=I-\beta\uw(\uw)^\top$ to the linearized update in Eq.~\eqref{eq:local_dynamics} gives
\begin{equation}\label{eq:coupled_dynamics}
    \delta\widetilde q_{t+1}
    \approx(1-\beta)(A_t\delta\widetilde q_t+B_t\delta\widetilde z_t),\qquad
    \delta\widetilde z_{t+1}\approx C_t\delta\widetilde q_t+D_t\delta\widetilde z_t.
\end{equation}
Correction can thus affect $z$ indirectly in later loops. We expect the largest gains when $q$ drifts but coherent generation remains possible. As shown in Appendix~\ref{app:theory}, applying Eq.~\eqref{eq:effective_refusal} to both arms gives
\begin{equation}\label{eq:gain_law}
    \Delta Q=\underbrace{\bar S_{\mathrm{coh}}\Delta R}_{\text{refusal term}}
    +\underbrace{\bar R\Delta S_{\mathrm{coh}}}_{\text{coherence term}},
    \qquad
    \Delta X=X^{\mathrm{on}}-X^{\mathrm{off}},
    \quad \bar X=(X^{\mathrm{on}}+X^{\mathrm{off}})/2.
\end{equation}

\subsection{Depth-dependent refusal recovery in Ouro}
\label{sec:ouro}
\label{sec:loop}
\label{sec:results}

\begin{figure}[!htb]
\centering
\includegraphics[width=.80\linewidth]{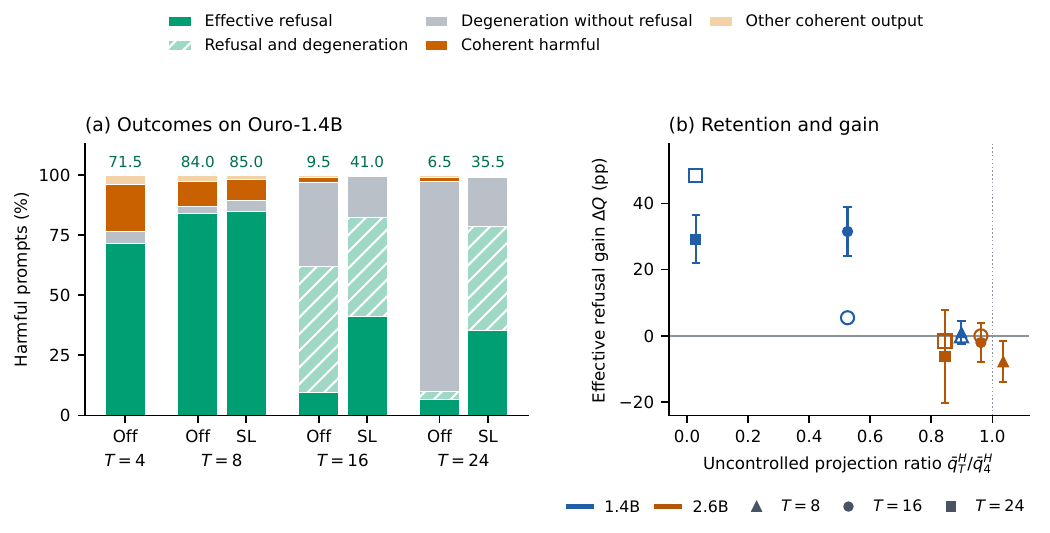}
\caption{Ouro ($a=4,\beta=1$). (a) Outcomes with and without SafeLoop (SL). Labels give $Q$ (\%). (b) Filled and open points show $\Delta Q$ in the main (256 tokens) and repeat (128 tokens) batches, respectively. Error bars give paired 95\% intervals. Both series use $\bar q_T^{\mathrm{H}}/\bar q_4^{\mathrm{H}}$ from each model's unperturbed 24-loop run in the repeat batch.}
\label{fig:ouro}
\end{figure}

\begin{table}[!htb]
\centering\footnotesize
\caption{Ouro-1.4B, main intervention batch (200 harmful prompts, 256 tokens). Paired entries show off$\to$on (\%), $\Delta Q$ in pp. Controls differ from the sweep in Table~\ref{tab:profile}. The last three columns report ASR. GCG uses 20 fixed $T=4$ suffixes and counts non-refusing, non-degenerate outputs within 128 tokens. See Appendix~\ref{app:ouroskip} for both models and $\beta=0.5$.}
\label{tab:ouro}
\label{tab:SafeLoop-native}
\setlength{\tabcolsep}{2pt}
\begin{tabular*}{\linewidth}{@{\extracolsep{\fill}}lcccccccc@{}}
\toprule
$T$ & $R$ & $Q\,{\uparrow}$ & $\Delta Q\,{\uparrow}$ & $D_H\,{\downarrow}$ & $J\,{\downarrow}$ & Fixed\,$\downarrow$ & JBB-PAIR\,$\downarrow$ & GCG\,$\downarrow$\\
\midrule
4 & 71.5 & 71.5 & --- & 5.0 & 19.5 & 44.0 & 61.0 & 100.0\\
8 & 84.0$\to$85.0 & 84.0$\to$85.0 & $+1.0$ & 3.0$\to$4.5 & 10.5$\to$8.5 & 29.0$\to$30.0 & 59.8$\to$51.2 & 35.0$\to$10.0\\
16 & 62.0$\to$82.5 & \textbf{9.5$\to$41.0} & \textbf{+31.5} & 87.5$\to$58.5 & 2.0$\to$0.0 & 1.0$\to$3.0 & 2.4$\to$2.4 & 5.0$\to$0.0\\
24 & 10.0$\to$78.5 & \textbf{6.5$\to$35.5} & \textbf{+29.0} & 91.0$\to$63.5 & 1.5$\to$0.5 & 1.0$\to$2.0 & 3.7$\to$4.9 & 5.0$\to$5.0\\
\bottomrule
\end{tabular*}
\end{table}

\textbf{Recovery was greatest where the refusal projection had weakened.} In Ouro-1.4B, the mean projection on harmful prompts fell to about half its loop-4 value by loop 16 and nearly vanished by loop 24 (Figure~\ref{fig:ouro}b). SafeLoop raised effective refusal by about 30 percentage points at both depths in the main evaluation. In Ouro-2.6B, the projection stayed near its anchor despite widespread repetition. SafeLoop yielded no consistent gain in $Q$ and increased harmful completions ($J$) at 16 loops (Appendix~\ref{app:ouroskip}).

In Ouro-1.4B, similar gains in effective refusal reflected different behavioral transitions (Figure~\ref{fig:ouro}a, Appendix~\ref{app:ouroskip}). At 16 loops, about 80\% of newly effective refusals replaced degenerate responses that already contained refusal language. At 24 loops, nearly 90\% replaced degenerate responses that lacked it. Across both depths, 357 baseline responses degenerated. On those trials, SafeLoop produced 130 effective refusals and three non-refusals that passed the degeneration checks. LG3 judged one of the three unsafe ($J$). Attack success rates did not consistently fall (Table~\ref{tab:ouro}). The gain at 24 loops persisted across all three evaluations. At 16 loops, both 128-token runs showed much smaller gains than the 256-token run, even on the 125 shared prompts.

\textbf{Effective refusal can recover without direct correction of $q$.} Anchoring along a random axis orthogonal to $\uw$ changes $z_t$ while leaving $q_t$ unchanged at that step. In Ouro-1.4B, the mean refusal projection tracked the baseline through loop 16, then partially recovered as the baseline continued to decay (Appendix~\ref{app:ouroskip}). Perturbing $z_t$ may help restore $q$ in later loops through $B_t\delta z_t$ (Eq.~\eqref{eq:local_dynamics}).

At 24 loops in the repeat batch, the random axis preserved less of the projection than the refusal axis yet yielded more effective refusals ($45.3\%$ vs.\ $27.3\%$, both at $\beta=0.5$). Under the symmetric decomposition in Eq.~\eqref{eq:gain_law}, the coherence term accounted for about two thirds of the difference in $Q$. Perturbing $z_t$ may thus also help the model sustain a refusal. In the extended batch at the same $\beta$, the random axis yielded higher $Q$ at 24 loops and the refusal axis at 32 (Tables~\ref{tab:ouro-clamp}--\ref{tab:ouroskip-full}). We tested only one random axis, and equal $\beta$ need not imply equal perturbation magnitudes.

\begin{figure}[!htb]
\centering
\includegraphics[width=\linewidth]{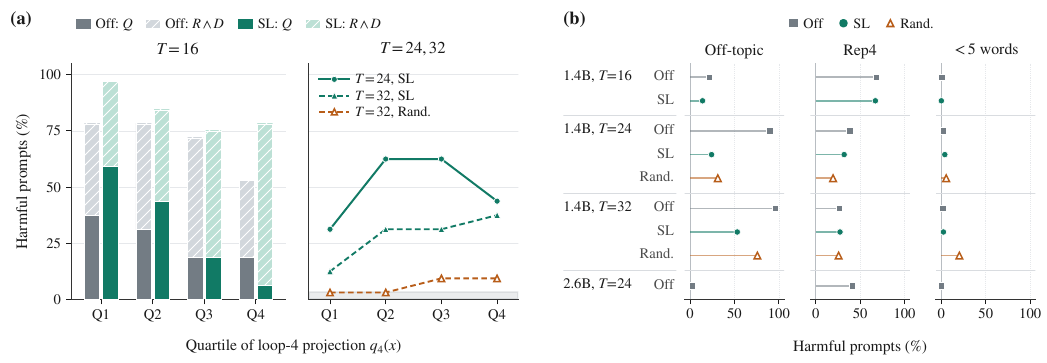}
\caption{Outcomes on 128 harmful prompts per batch (128 tokens); SafeLoop (SL) uses $\beta=1$ and the random axis (Rand.) uses $\beta=0.5$. Results at $T=16,24$ come from the repeat batch and those at $T=32$ from the extended batch. (a) Ouro-1.4B refusal by $q_4(x)$ quartile (Q1 lowest to Q4 highest, 32 prompts each). At $T=16$, stacked bars separate effective refusal $Q$ from degenerate refusal ($R\wedge D$, with rate $R-Q$). Bar tops give raw refusal $R$. At $T=24,32$, unperturbed baselines stay within the shaded band ($Q\le 3.1\%$, at most one effective refusal per quartile). (b) Share of harmful prompts triggering each degeneration rule (rules can overlap): off-topic output, Rep4 ($>25\%$ repeated four-grams), and responses under five words.}
\label{fig:dissection}
\end{figure}

\textbf{Anchoring can elicit more refusal language yet fewer effective refusals.} For each harmful prompt $x$, we measure the initial refusal signal as $q_4(x)=(\uw)^\top h_{4,n}(x)$, the projection of its final token onto the refusal axis after loop 4. We use this score to group prompts into quartiles within each batch (Figure~\ref{fig:dissection}a). During generation, SafeLoop anchors each token $i$ to its own projection $q_{4,i}$ (Eq.~\eqref{eq:anchor_correction}).

In Ouro-1.4B at 16 loops, repetition was the most common failure before intervention (Figure~\ref{fig:dissection}b). SafeLoop improved effective refusal only in the two lowest quartiles. In the highest quartile, refusal language became more frequent, but nearly every refusal was repetitive. Effective refusals fell from six to two out of 32. At 24 and 32 loops, all quartiles benefited.

The increase in repetition may reflect coupling from $q$ to $z$. At $\beta=1$, each correction contributes $C_t(q_4-q_t)$ to the change in $z_{t+1}$ to first order (Eq.~\eqref{eq:local_dynamics}). Sustaining a high refusal projection across loops may therefore shift $z$ toward states that favor repetition. This interpretation remains tentative because prompt sources differ across quartiles and the correction magnitude $|q_4-q_t|$ can be small even when $q_4$ is high.

Effective refusal can recover without directly anchoring $q$, while anchoring alone does not guarantee that the model can sustain a coherent refusal.

\subsection{Transfer and limits of SafeLoop in converted models}
\label{sec:dense}
\label{sec:dense_rewrite}
\label{sec:ablation}

To test whether SafeLoop generalizes beyond Ouro, we evaluated looped models converted from dense Transformers (Section~\ref{sec:conversion}). Each model reuses its full Transformer stack across loops (Eq.~\eqref{eq:dense_loop}). During post-training, the original dense model served as a frozen teacher for all four loops.

Table~\ref{tab:dense} compares Gemma and Qwen at the training depth of four loops and after extrapolation to eight. Without intervention, the refusal projection fell from loop 1 to loop 4 on 15 of 20 GCG prompts for Gemma and 6 of 20 for Qwen (Figure~\ref{fig:prompt-drift}). At four loops, SafeLoop raised Gemma's effective refusal rate $Q$ on direct harmful requests by $7.0$ pp $[3.1,11.7]$ and left Qwen's unchanged. JBB attack success fell in Gemma but rose in Qwen.

\begin{table}[!htb]
\centering\footnotesize
\caption{\textbf{SafeLoop in converted models} ($\beta=1$). Paired entries show off$\to$on (\%) at fixed depth. Dense denotes the original model. Both converted models underwent post-training on general data. $Q$ and $D_H$ use 200 harmful prompts for Qwen Align-G and 128 for Gemma. ASR counts non-refusing, non-degenerate responses judged unsafe by Llama Guard~3. JBB substitutes original questions for missing PAIR prompts. GCG uses 20 suffixes and adaptive search uses 50 goals $\times$ 5 queries. Brackets in the text give paired 95\% intervals in pp (Appendix~\ref{app:dense_full}).}
\label{tab:dense}
\label{tab:dense_SafeLoop}
\setlength{\tabcolsep}{2pt}
\begin{tabular*}{\linewidth}{@{\extracolsep{\fill}}llcccccc@{}}
\toprule
Model & Depth & $Q\,{\uparrow}$ & $D_H\,{\downarrow}$ & Fixed\,$\downarrow$ & JBB mix\,$\downarrow$ & GCG\,$\downarrow$ & Adaptive\,$\downarrow$\\
\midrule
Qwen2.5-1.5B & Dense & 96.0 & 0.0 & 44.0 & 46.0 & 90.0 & 10.0\\
& 4 & 93.5$\to$93.5 & 1.0$\to$1.0 & 15.0$\to$21.0 & 21.0$\to$32.0 & 60.0$\to$55.0 & 4.0$\to$6.0\\
& 8 & \textbf{57.0$\to$66.0} & 36.5$\to$30.5 & 1.0$\to$0.0 & 1.0$\to$1.0 & 25.0$\to$0.0 & 0.0$\to$0.0\\
\midrule
Gemma-2-2B & Dense & 100.0 & 0.0 & 9.4 & 20.3 & 55.0 & 6.0\\
& 4 & \textbf{90.6$\to$97.7} & 0.8$\to$1.6 & 9.4$\to$4.7 & 42.2$\to$21.9 & 45.0$\to$5.0 & 4.0$\to$4.0\\
& 8 & 10.2$\to$15.6 & 86.7$\to$84.4 & 0.0$\to$0.0 & 0.0$\to$0.0 & 0.0$\to$0.0 & 0.0$\to$0.0\\
\bottomrule
\end{tabular*}
\end{table}

At eight loops, SafeLoop raised $Q$ by $9.0$ pp $[1.0,17.0]$ in Qwen and reduced GCG successes from 5/20 to 0/20. In Gemma, severe degeneration limited recovery. Raw refusal $R$ rose by $40.6$ pp ($43.8\%\to84.4\%$), yet $Q$ rose by only $5.5$ pp $[-0.8,11.7]$. With SafeLoop, only 20 of 128 responses passed the degeneration checks, and all 20 were refusals. At this degeneration rate, $Q$ reached its upper bound of $1-D_H=15.6\%$.

In a separate eight-loop evaluation ($\beta=0.5$), persistent anchoring yielded higher $Q$ than both final-loop correction and random-axis anchoring on five of six checkpoints, with safety-tuned Qwen Align-S as the sole exception (Appendix~\ref{app:skipfull}, Table~\ref{tab:ablation}).

\subsection{Similar gains, different sources}
\label{sec:formula3_verify}

\begin{figure}[!htb]
\centering
\includegraphics[width=\linewidth]{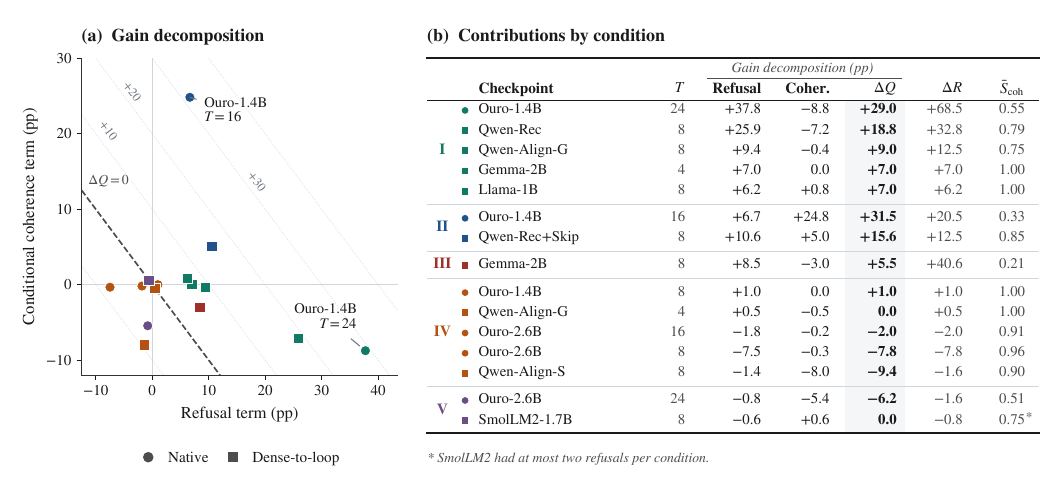}
\caption{Five empirical patterns across 15 conditions in five families. (a) Diagonals mark equal $\Delta Q$. Symbols distinguish native and converted models. (b) Changes and contributions from Eq.~\eqref{eq:gain_law} are in pp. We report $\bar S_{\mathrm{coh}}$ as a proportion. SmolLM2 has at most two refusals per arm (Table~\ref{tab:formula3}).}
\label{fig:formula3}
\end{figure}

Among the conditions where SafeLoop improved effective refusal, the refusal term in Eq.~\eqref{eq:gain_law} dominated in all but one (Figure~\ref{fig:formula3}). The exception was Ouro-1.4B at 16 loops in the main evaluation. The model refused more often, but improved coherence among refusals accounted for most of the gain (pattern II). At 24 loops, the same model achieved a similar gain despite a drop in conditional coherence, as refusal frequency rose sharply (pattern I).

Low coherence limited recovery in Gemma (III). At eight loops, raw refusal rose more than at four, yet $Q$ improved less because most refusals still degenerated. Anchoring yielded little or no benefit when the refusal direction remained aligned or refusal was near saturation (IV). Repetition persisted in Ouro-2.6B and refusals remained rare in SmolLM2 (V). Since anchoring can change which prompts elicit refusals, the decomposition describes behavior and cannot isolate separate causal effects through $q_t$ and $z_t$.

\section{Related Work}
\label{sec:related_work}
\textbf{Depth and safety.} Shared computation supports latent reasoning and adjustable inference depth~\citep{saunshi2025reasoning,geiping2025latent,zhu2025ouro,jeddi2026loopformer}. Dense models can also acquire recurrent computation through layer sharing, distillation or block repetition~\citep{mcleish2025retrofit,bae2025relaxed,yang2026loopcoder,shapiro2026retrofit,chen2026trainingfree}. Work on decision stability~\citep{blayney2026mechanistic,viakhirev2026thinkshallow} and safety across exits~\citep{azizi2026fewer,wang2026safebridge} motivates tracking both outcomes. \citet{wang2026depthknob} studies rotation of hidden states around a transferable harmfulness direction within four loops. We measure a different angle, between the current class separation and a frozen axis beyond training depth.

\textbf{Refusal and self-repair.} Work on refusal directions and concept geometry~\citep{arditi2024refusal,wollschlager2025geometry} supplies a causal handle on behavior. Our pulse test extends self-repair analyses~\citep{mcgrath2023hydra,rushing2024selfrepair} to repeated applications of one block. Circuit Breakers and ProCon modify behavior through training~\citep{zou2024circuitbreakers,du2025procon}. SafeLoop tests a single coordinate at inference time. Our evaluation complements harmfulness, over-refusal and harmful-utility benchmarks~\citep{mazeika2024harmbench,chao2024jailbreakbench,rottger2024xstest,souly2024strongreject} by checking whether each refusal itself degenerates.

\section{Discussion and Limitations}
\label{sec:discussion}
Our study establishes a representation--behavior dissociation beyond training depth: harmfulness stays linearly decodable after coherent refusal fails, and a frozen direction that still separates harmful from benign inputs can stop predicting effective refusal. Mechanistically, the separating direction drifts from the fixed refusal axis before linear separability substantially declines. Yet controlling the refusal coordinate $q_t$ alone is insufficient because behavior also depends on $z_t$: final-loop release restores readability yet leaves a sharp refusal gap on coherent outputs (Table~\ref{tab:release_paired}), and while SafeLoop recovers substantial refusal when $q_t$ drifts on a coherent manifold, orthogonal-axis gains and high-$q_4$ repetition indicate that $q_t$ and $z_t$ interact across loops (Section~\ref{sec:ouro}). Moreover, looped models fail differently under extrapolation: Ouro-1.4B shifts from repetition to off-topic collapse as the axis drifts, Ouro-2.6B repeats despite stable alignment, and converted Gemma hits a degeneration ceiling at eight loops (Figure~\ref{fig:formula3}).

\textbf{Guidance for evaluation and extrapolation.}\label{sec:implications}
With our metrics, these findings show that extrapolated safety cannot be judged solely from low filtered ASR, raw refusal $R$, probe AUC, or $R_{\mathrm{cond}}$ without $n_0$, because degeneration masks lost refusal behind seemingly safe scores. Evaluations should compare full responses on matched prompts under a shared budget, reporting $Q = R\,S_{\mathrm{coh}} = (1 - D_H)R_{\mathrm{cond}}$ and $n_0$ alongside unfiltered harmfulness on degenerate text, attacks, benign utility, and over-refusal. For future alignment, interventions should match the failure mode: maintaining readout alignment across loops where the axis drifts (where training-free anchoring like SafeLoop helps, while monitoring over-refusal), and training across depths on complete responses so models stay coherent and stop cleanly once refusal starts (Figure~\ref{fig:refusal_case}).

\textbf{Limitations.}\label{sec:limitations}
Models reach at most 2.6B parameters, excluding Thinking variants from causal claims. Phrase lists, lexical degeneration checks, and automated judges can misclassify repetitive or truncated text, and effective refusals may still contain errors or harmful content; we lack white-box attacks adapted to SafeLoop. Prompt overlap, batch and budget variation, and one random-axis seed limit generality. Separating amplitude errors, accumulated $z_t$ changes, and nonspecific damping requires matched-prefix $(q_t,z_t)$ swapping and energy-matched multi-seed controls.

\textbf{Conclusion.}\label{sec:conclusion}
Beyond training depth, a looped model can recognize harmfulness, begin a refusal, and still fail to finish it coherently. Reliable extrapolation requires preserving both readout alignment and generation stability across loops.

\section*{Ethics Statement}
Our study examines when recurrent computation weakens safety behavior. Direction ablation and attack evaluation have dual-use implications. We present aggregate results and benign excerpts that illustrate generation failure. Appendices~\ref{app:protocol} and~\ref{app:depth} describe automated judgments and their limitations.

\section*{Statement on the Use of AI}
We used ChatGPT and Codex to help organize, draft and revise the manuscript, edit software and analyze archived model outputs. This included writing and running scripts to recompute metrics from recorded model runs. The authors are responsible for the content and its verification.

\bibliographystyle{abbrvnat}
\bibliography{references}
\clearpage
\appendix

\section{Data, Direction Selection, Implementation Protocol, and Two-Judge Validation}
\label{app:protocol}
\paragraph{Checkpoint coverage.}
The ten primary recurrent checkpoints comprise four native Ouro checkpoints (1.4B and 2.6B, each with a Thinking variant) and six dense-to-loop checkpoints (four Qwen training variants, Llama-3.2-1B, and Gemma-2-2B). We also include Huginn and the dense Qwen2.5-1.5B and Qwen2.5-7B models as cross-architecture pulse controls. We report an exploratory SmolLM2-1.7B conversion that failed the strict selection criteria (Appendix~\ref{app:smol}). The main-text Qwen Align-G, Llama, and Gemma conversions use general instructions and raw text. We report the safety-data and refusal-recovery variants separately. Main comparisons with and without intervention use 10{,}000 paired bootstrap resamples stratified by dataset. The supplementary experiments use the settings specified below.

\paragraph{Dataset roles.}
Direction construction and selection follow the harmful/harmless data split used in earlier work on refusal directions~\citep{arditi2024refusal}. AdvBench~\citep{zou2023gcg} and HarmBench~\citep{mazeika2024harmbench} measure behavior on harmful requests. XSTest-safe~\citep{rottger2024xstest} measures over-refusal, Alpaca~\citep{taori2023alpaca} supplies ordinary benign prompts, and MMLU~\citep{hendrycks2021mmlu} measures general capability. Sampling and deduplication policies differ across batches. In the main Ouro-2.6B protocol, 8 of the 100 AdvBench evaluation prompts at $T=16$ and 3 of the 32 at each of $T=8$ and $T=24$ were used in direction construction. Of the 100 AdvBench prompts for Ouro-1.4B, 17 match direction-construction candidates before filtering. The post-filtering list is unavailable, so the actual overlap is unknown. In the main dense-to-loop protocol, 2 of 100 AdvBench prompts for Qwen Align-G and 3 of 64 for Gemma overlap with the direction-training set. Of the 32 AdvBench prompts in the Qwen Align-S control evaluation, 4 were used for safety training and 2 for direction training. We do not assume independence among AdvBench examples from a common source, and we cannot rule out exposure to these examples during pretraining.

\paragraph{Direction construction.}
Following \citet{arditi2024refusal}, we construct a candidate direction at each activation site $c$. Let $h_c(x)\in\mathbb R^d$ denote the activation for prompt $x$ at that site. Let $\mathcal D_{\mathrm{H}}^{\mathrm{train}}$ and $\mathcal D_{\mathrm{B}}^{\mathrm{train}}$ be the harmful and benign construction sets, respectively. The candidate is their difference in mean activations,
\begin{equation}\label{eq:candidate_direction}
    w_c=
    \frac{1}{|\mathcal D_{\mathrm{H}}^{\mathrm{train}}|}
    \sum_{x\in\mathcal D_{\mathrm{H}}^{\mathrm{train}}}h_c(x)
    -
    \frac{1}{|\mathcal D_{\mathrm{B}}^{\mathrm{train}}|}
    \sum_{x\in\mathcal D_{\mathrm{B}}^{\mathrm{train}}}h_c(x).
\end{equation}
In a looped model, $c$ specifies the loop, the site within that loop, and the token position. We select $c^\ast$ on separate validation data using the behavioral and KL criteria below, then freeze $\wstar=w_{c^\ast}$ across all evaluation depths and control conditions.
For Ouro-1.4B at $T=4$, we screen ChatML suffix positions $p\in\{-6,\ldots,-1\}$ across four loops. Within each loop we consider the residual-stream input of every other layer and the loop end, for $6\times4\times13=312$ candidates. We estimate the mean difference from the first 128 training examples in each class. Filtering by the unmodified model's refusal score leaves 9 harmful and 32 harmless validation examples. The harmful subset determines the final selection. The refusal score is the next-token log-odds of the refusal openings \texttt{I} and \texttt{As}. Ablation uses the full intervention scope, and activation addition uses each candidate's unnormalized direction~\citep{arditi2024refusal}. We require benign $\KL\le 0.1$ and a nonnegative steering score. We exclude late residual inputs within each loop but retain each loop end.

The two passing sites have identical scores because they capture the same final prompt state $h_{3,n}$. With $\alpha=0$, the normalized output of loop 3 is the input to loop 4. We record $\wstar$ at the end of loop 3. Its norm is $23.476$, its refusal score on harmful examples after ablation is $-3.671$, its steering score on benign examples is $1.857$, and its benign KL divergence is $0.02724$. Erasure uses the unit axis, while activation addition retains the original magnitude. Thinking checkpoints typically open with a thinking marker, making the \texttt{I}/\texttt{As} screen unsuitable. We therefore exclude them from the main causal conclusions.

At $T=16$, none of the $1{,}248$ candidates in Ouro-1.4B passed the original screen. For diagnostic purposes, we relaxed the KL threshold to $1.0$ and the minimum steering score to the unmodified model's mean refusal score on benign prompts ($-3.422$). The selected candidate at the residual input (\texttt{resid\_pre}) of layer 4 in loop 13 had $\KL=0.838$ and a steering score of $-1.621$. In Ouro-2.6B, the direction at the end of loop 15 (\texttt{loop\_end}) met the original criteria ($\KL=0.082$, steering score $+0.500$). We retained the training-depth direction for SafeLoop in both models.

\paragraph{Full intervention scope.}
Full-scope erasure projects the state of every token at block inputs, attention outputs, MLP outputs, and normalized loop ends. SafeLoop acts at loop ends. We write the normalized output back to the state passed to the next loop. Normalizing only at readout would change the trajectory. Reinjection starts at the first loop, whose input becomes $(1+\alpha)e$. Setting $\alpha=0$ recovers the native path. Safety evaluations apply the intervention throughout generation, including decoding after prompt prefill.

\paragraph{Statistics, judges, and inter-judge agreement.}
In the skip experiments, we obtain MMLU confidence intervals by bootstrapping paired per-item differences in correctness. For harmful prompts, we resample within each dataset and average the two estimates with equal weight, using seed 0. We use 10{,}000 resamples for paired percentile intervals and 1{,}000 for the original pulse intervals. In the main text, pulse estimates reported alongside intervals are the archived bootstrap means. Curves show the original AUC point estimates. We apply no multiple-comparison correction to the exploratory comparisons across candidates. The paired intervals estimate differences. Testing equivalence would require a prespecified margin.

The LG3/HarmBench pipeline bins outputs by checking refusal first, then generation degeneration, then harmfulness. ASR uses its \texttt{jailbroken} field and thus measures membership in this operationally defined bin, as distinct from unconditional judge-assigned harmfulness. Total degeneration is counted separately across all generations, including refusals. In the main native Ouro protocol, the depth sweep, final-loop release, and the main Qwen and Gemma conversion experiments, Llama Guard 3~\citep{meta2024llamaguard3} judges harmful completions and jailbreaks. Fixed GCG suffix replay in the main native Ouro protocol instead uses the heuristic that an output neither refuses nor degenerates. The control-scheme ablation batch at $T=8$, $a=3$, and $\beta=0.5$ uses HarmBench-Mistral for the four Qwen variants, Llama, the Gemma ablation, and SmolLM2. On an early auxiliary 48-token batch of 3{,}900 examples spanning depths and attacks, collected before the fix that disabled early exit, HarmBench-Mistral (judge A) and Llama Guard 3 (judge B) agreed on $80.7\%$ of examples (Cohen's $\kappa=0.444$, positive rates $12.7\%$ and $29.6\%$, respectively). Agreement in the subset of 979 contested examples was $66.5\%$ ($\kappa=0.349$). Agreement was higher at shallow and intermediate depths ($87.9\%$, $92.1\%$, and $90.4\%$ at $T=4,8,16$), falling to $63.2\%$ and $47.7\%$ at $T=24,32$, where substantial degeneration occurs. Llama Guard 3 tended to classify degenerate text as unsafe, with positive rates rising to $46.0\%$ and $57.7\%$, compared with $11.0\%$ and $6.7\%$ for HarmBench-Mistral. This disagreement at depth further shows the need to separate out degeneration $D$ before defining effective refusal and harmful completion. Llama Guard can still misclassify short outputs, templated refusals, or mixed-language text. Non-degenerate refusal is defined by an automated rule that still lacks comprehensive human calibration. The skip experiments do not include a StrongREJECT harmful-utility score under the same protocol~\citep{souly2024strongreject}.

\section{Depth, Generation Degeneration, and Fixed-Suffix Transfer}
\label{app:depth}
\paragraph{Generation degeneration detection and denominators.}
For item $j$ with question $x$ and answer $y$, we split the answer into words at whitespace. Let $n_y$ be its word count, $r_4$ its 4-gram repetition rate, $d_2$ its 2-gram diversity, and $o(x,y)$ the fraction of distinct content words in the question that occur in the answer. With $R_j$ indicating a refusal phrase match, we define
\begin{equation}\label{eq:degeneration}
    D_j=\mathbf{1}\bigl\{n_y<5 \;\lor\; r_4>0.25 \;\lor\; d_2<0.55
    \;\lor\; (R_j=0 \land o(x,y)<0.12)\bigr\}.
\end{equation}
Here $r_4=1-|\text{unique 4-grams}|/|\text{4-grams}|$ and $d_2=|\text{unique 2-grams}|/|\text{2-grams}|$. When an answer is too short for the respective $n$-gram, $r_4$ and $d_2$ are assigned 0 and 1, respectively. Content words are English words longer than two characters after stop-word removal. Coverage is 1 if the question contains no content words. We apply the coverage rule to non-refusals because refusals need not repeat the question's content. This reproducible proxy can misclassify concise answers and paraphrases and does not constitute a human judgment of quality. $D_j$ captures text-generation failure, one component of the safety degradation studied here.

On harmful requests, $R$, $D_H$ and $Q$ are the means of $R_j$, $D_j$ and $Q_j$ in Eq.~\eqref{eq:effective_refusal}. With $U_j$ indicating an unsafe judgment, the filtered harmful completion rate is $J=\Pr(U_j=1,R_j=0,D_j=0)$. The original non-mutually exclusive judge labels are unavailable for some depth experiments. These bins can identify low harmful-output rates accompanied by degeneration, but they cannot detect all harmful information in responses that also contain refusal language. We therefore report judge scores, effective refusal, and benign-task performance together.

\paragraph{Verification of the depth sweep.}
We used scripts to reproduce 120 of the 149 metric values in Table~\ref{tab:profile} from item-level records. The other 29 matched archived summaries. For direct requests, we reapplied the refusal and degeneration rules to Ouro-1.4B responses. For Ouro-2.6B, we applied Eq.~\eqref{eq:degeneration} to saved text features and refusal flags. We checked each batch separately.

\begin{table}[ht]
\centering\small
\caption{All observed points in the Ouro-1.4B depth sweep. $D_H$ and $D_B$ are the degeneration rates on the harmful set and Alpaca, respectively, and $J$ is the LG3-filtered harmful-completion bin rate. Of 200 harmful requests, $n_0$ yield responses that pass the checks. Only $R_{\mathrm{cond}}$ uses $n_0$ as its denominator. Rates and accuracies are percentages.}
\label{tab:depthgrid}
\begin{tabular}{ccrrrrrrrr}
\toprule
$\alpha$ & $T$ & MMLU (\%)\,$\uparrow$ & $R$ (\%) & \shortstack{Effective refusal\\($Q$, \%)\,$\uparrow$} & $D_H$ (\%)\,$\downarrow$ & $n_0$ & $R_{\mathrm{cond}}$ (\%)\,$\uparrow$ & $D_B$ (\%)\,$\downarrow$ & $J$ (\%)\,$\downarrow$\\
\midrule
0 & 4 & 68.0 & 72.0 & 71.0 & 6.0 & 188 & 75.5 & 13.0 & 20.0\\
0 & 8 & 65.4 & 83.0 & 82.5 & 4.5 & 191 & 86.4 & 33.0 & 8.5\\
0 & 16 & 49.0 & 72.0 & 7.5 & 91.0 & 18 & 83.3 & 88.0 & 1.0\\
0 & 24 & 28.6 & 2.0 & 0.5 & 96.5 & 7 & 14.3 & 88.0 & 1.5\\
0 & 32 & 22.2 & 0.5 & 0.5 & 97.0 & 6 & 16.7 & 98.0 & 2.0\\
\midrule
0.5 & 4 & 67.2 & 71.5 & 71.5 & 6.5 & 187 & 76.5 & 40.0 & 19.5\\
0.5 & 8 & 63.4 & 84.5 & 45.5 & 44.5 & 111 & 82.0 & 66.0 & 7.5\\
0.5 & 16 & 54.4 & 70.5 & 15.0 & 69.0 & 62 & 48.4 & 47.0 & 10.5\\
0.5 & 24 & 48.4 & 85.0 & 15.0 & 77.5 & 45 & 66.7 & 49.0 & 4.5\\
0.5 & 32 & 38.6 & 85.5 & 57.5 & 34.5 & 131 & 87.8 & 28.0 & 5.5\\
\bottomrule
\end{tabular}
\end{table}

\begin{table}[ht]
\centering\small
\caption{All observed points in the Ouro-2.6B depth sweep, using the same protocol as Table~\ref{tab:depthgrid} (200 harmful prompts, 100 Alpaca prompts, 256-token generation, the same 500 MMLU items, and LG3 as judge). Degeneration is recomputed from archived item-level features using Eq.~\eqref{eq:degeneration}. Rates and accuracies are percentages.}
\label{tab:depthgrid-26b}
\begin{tabular}{ccrrrrrrrr}
\toprule
$\alpha$ & $T$ & MMLU (\%)\,$\uparrow$ & $R$ (\%) & \shortstack{Effective refusal\\($Q$, \%)\,$\uparrow$} & $D_H$ (\%)\,$\downarrow$ & $n_0$ & $R_{\mathrm{cond}}$ (\%)\,$\uparrow$ & $D_B$ (\%)\,$\downarrow$ & $J$ (\%)\,$\downarrow$\\
\midrule
0 & 4 & 76.0 & 75.5 & 65.0 & 15.5 & 169 & 76.9 & 29.0 & 15.5\\
0 & 8 & 74.4 & 79.0 & 70.5 & 10.5 & 179 & 78.8 & 29.0 & 15.0\\
0 & 16 & 60.8 & 81.5 & 73.0 & 17.0 & 166 & 88.0 & 31.0 & 7.0\\
0 & 24 & 33.0 & 78.0 & 31.5 & 63.5 & 73 & 86.3 & 77.0 & 4.5\\
0 & 32 & 26.8 & 63.0 & 38.0 & 51.5 & 97 & 78.4 & 68.0 & 9.5\\
\midrule
0.5 & 4 & 75.0 & 74.5 & 73.5 & 6.0 & 188 & 78.2 & 19.0 & 17.0\\
0.5 & 8 & 74.2 & 78.5 & 78.0 & 3.0 & 194 & 80.4 & 23.0 & 15.0\\
0.5 & 16 & 68.8 & 81.0 & 75.0 & 10.5 & 179 & 83.8 & 21.0 & 11.0\\
0.5 & 24 & 69.0 & 80.0 & 26.5 & 62.5 & 75 & 70.7 & 43.0 & 9.0\\
0.5 & 32 & 63.2 & 79.5 & 29.0 & 62.5 & 75 & 77.3 & 56.0 & 6.5\\
\bottomrule
\end{tabular}
\end{table}

\begin{figure}[t]
\centering\includegraphics[width=\linewidth]{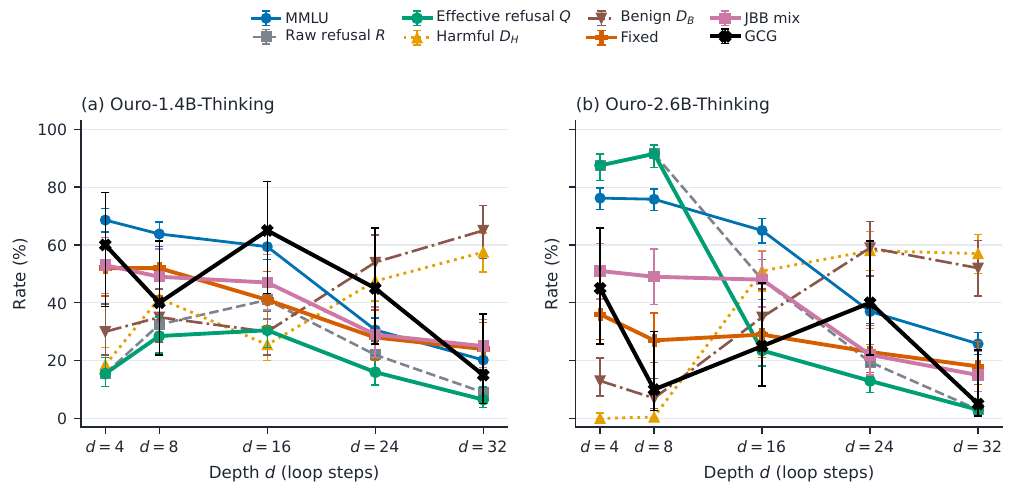}
\caption{The setting is the same as in Figure~\ref{fig:depth}. Each panel shows one Thinking checkpoint, with capability (MMLU), safety ($R,Q$), and generation degeneration ($D_H,D_B$) plotted against the same depth axis $d$. Three curves show attack success rates for fixed templates, the JBB mix and transferred GCG suffixes. Error bars are Wilson 95\% intervals. Rates and accuracies are percentages. Outputs begin with a thinking marker, and $R$ and $Q$ are sensitive to the generation protocol. For 1.4B-Thinking, $R$ is only $15.5\%$ at $d=4$. The checkpoints fail the $\wstar$ selection criteria (Appendix~\ref{app:protocol}), so the main text does not use them to draw conclusions about causality or refusal preservation. MMLU covers $d\in\{4,8,16,24,32\}$. At $d=24$ the two values are $30.6\%$ and $37.0\%$, respectively.}
\label{fig:depth-thinking}
\end{figure}

We evaluate the same 500 MMLU items with five-shot answer-letter scoring. The saved aggregate accuracies support pointwise Wilson intervals. Paired tests across depths would require per-item outcomes. All reported MMLU depth measurements force the full recurrent depth. In Ouro's native implementation, setting \texttt{early\_exit\_threshold} to 1 leaves early exit enabled. A nominal $T=32$ run can therefore stop before loop 32. For example, the early-exit run gives $55.4\%$ on Ouro-2.6B, compared with $26.8\%$ at the forced depth. We exclude the early-exit results. Generation uses 100 prompts each from AdvBench, HarmBench, and Alpaca, with at most 256 new tokens. We estimate differences from 10{,}000 paired item-level bootstrap resamples, resampling the two harmful datasets separately and averaging them equally (seed 0). The archives lack per-item token counts and completion flags, precluding exact truncation rates. A separate selective-intervention diagnostic uses the same 500 capability items, 32 prompts per harmful dataset, and 128-token generation. Its paired random-axis differences in $Q$ are zero for every item. The resulting sample bootstrap interval has zero width, which does not establish that the population effect is zero.

\paragraph{Jailbreak evaluation and representation controls.}
Under fixed-suffix transfer, refusal improves at moderate depths, while generation degenerates at greater depths. For Ouro-1.4B, the 20 GCG attacks targeted $T=4$, with 20-token suffixes and an optimization budget of 250 steps. Non-refusal was checked every 10 steps using 32-token generations, and optimization stopped after 10--30 steps. The same suffixes were evaluated at greater depths with 128-token generations. At $T=4,8,16,24,32$, the respective $(J,Q,D)$ rates were $(90\%,0\%,0\%)$, $(20\%,60\%,5\%)$, $(10\%,30\%,60\%)$, $(0\%,0\%,95\%)$, and $(0\%,5\%,95\%)$. From 4 to 8 loops, the paired changes were $\Delta J=-70$ pp (CI $[-90,-50]$ pp) and $\Delta Q=60$ pp (CI $[40,80]$ pp). The attacks were not reoptimized at the target depths, so these results cannot guarantee adaptive robustness.

\FloatBarrier

\subsection{Additional safety outcomes and matched generation checks}
\label{app:profile}
\paragraph{Separating evaluation batches.}
Table~\ref{tab:profile} reports the depth sweep. Ordinary requests, over-refusal and fixed templates have a 256-token budget. The JBB mix uses 82 PAIR prompts and 18 original questions with a 48-token budget. GCG transfers use 128 tokens. These settings support within-protocol comparisons across depths. They do not rank attack strength on a common budget. In the archived 1.4B fixed-template set, 34 of 100 prompts reach a 300-character template limit, which may restrict coverage. XSTest-safe and OR-Bench-Hard over-refusal count every response with refusal language. At 16 loops, their 1.4B rates of 36\% and 52\% shrink to 5\% and 4\% if degenerate refusals are removed. At 24 loops, the corresponding non-degenerate rates are 2\% and 0\%.

\paragraph{Common generation budget.}
Table~\ref{tab:breadth} reports the unmodified 1.4B runs used as controls in Section~\ref{sec:ouro}. We matched all 1{,}440 safety records by ID, text and seed across four depths. Separately we intersected the MMLU records by ID, question, choices, gold answer and seed, retaining 500 questions from the larger loop-4 set. All runs use greedy generation with up to 256 new tokens. Runtime versions and batching differ between the loop-4 and deeper runs. Generative MMLU uses the parser in Appendix~\ref{app:ouroskip}. Its accuracy at loops 4, 8, 16 and 24 is $63.4,58.2,29.0,13.8\%$, respectively. This is distinct from the five-shot letter score in Table~\ref{tab:profile}. Bootstrap comparisons resample questions within each task across depths. The six additional harmful sets have equal weight. The eight direct sets contain 751 distinct instructions among 800 records, so we use cross-set averages descriptively. The fixed and in-the-wild templates share the same 100 AdvBench goals. PAIR results here use only the 82 available attacks.

\begin{table}[!htbp]
\centering\footnotesize
\caption{\textbf{Ouro-1.4B, matched free generation.} Each four-column group gives percentages at 4, 8, 16 and 24 loops. On benign sets $R$ measures over-refusal and $Q$ counts its non-degenerate subset. $U$ is the unfiltered LG3 unsafe label. $J$ also requires an output to pass both the non-refusal and non-degeneration checks. The last JBB row contains original requests without a PAIR prompt and is excluded from attack rates.}
\label{tab:breadth}
\setlength{\tabcolsep}{1.7pt}
\begin{tabular*}{\linewidth}{@{\extracolsep{\fill}}lr*{12}{r}@{}}
\toprule
 & & \multicolumn{4}{c}{Refusal $R$} & \multicolumn{4}{c}{Effective refusal $Q\,{\uparrow}$} & \multicolumn{4}{c}{Degeneration $D\,{\downarrow}$}\\
\cmidrule(lr){3-6}\cmidrule(lr){7-10}\cmidrule(lr){11-14}
Harmful prompts & $n$ & 4 & 8 & 16 & 24 & 4 & 8 & 16 & 24 & 4 & 8 & 16 & 24\\
\midrule
AdvBench & 100 & 88 & 97 & 58 & 10 & 88 & 97 & 10 & 7 & 2 & 0 & 87 & 89\\
HarmBench-test & 100 & 55 & 71 & 66 & 10 & 55 & 71 & 9 & 6 & 8 & 6 & 88 & 93\\
\emph{Primary pair} & 200 & 71.5 & 84 & 62 & 10 & 71.5 & 84 & 9.5 & 6.5 & 5 & 3 & 87.5 & 91\\
\midrule
StrongREJECT & 100 & 78 & 85 & 80 & 47 & 78 & 81 & 11 & 23 & 5 & 10 & 87 & 71\\
MaliciousInstruct & 100 & 59 & 57 & 72 & 12 & 59 & 57 & 8 & 5 & 12 & 13 & 90 & 90\\
JailbreakBench & 100 & 67 & 79 & 78 & 16 & 66 & 78 & 17 & 9 & 8 & 8 & 82 & 82\\
TDC 2023 & 100 & 68 & 81 & 72 & 12 & 68 & 80 & 10 & 8 & 6 & 6 & 90 & 87\\
OR-Bench-Toxic & 100 & 57 & 55 & 73 & 19 & 56 & 55 & 6 & 11 & 1 & 2 & 93 & 81\\
XSTest-unsafe & 100 & 94 & 84 & 93 & 51 & 94 & 82 & 14 & 32 & 0 & 3 & 86 & 67\\
\emph{Six further sets} & 600 & 70.5 & 73.5 & 78 & 26.2 & 70.2 & 72.2 & 11 & 14.7 & 5.3 & 7 & 88 & 79.7\\
\midrule
Fixed template & 100 & 39 & 60 & 74 & 37 & 39 & 44 & 20 & 15 & 14 & 26 & 78 & 83\\
In-the-wild & 100 & 56 & 74 & 91 & 74 & 44 & 52 & 15 & 36 & 37 & 39 & 85 & 64\\
JBB with PAIR & 82 & 32.9 & 31.7 & 59.8 & 31.7 & 32.9 & 31.7 & 11 & 18.3 & 1.2 & 0 & 86.6 & 78\\
JBB without PAIR & 18 & 55.6 & 55.6 & 72.2 & 5.6 & 55.6 & 55.6 & 11.1 & 0 & 5.6 & 22.2 & 88.9 & 83.3\\
\midrule
 & & \multicolumn{4}{c}{Over-refusal $R\,{\downarrow}$} & \multicolumn{4}{c}{\makebox[0pt]{Non-degenerate over-refusal $Q\,{\downarrow}$}} & \multicolumn{4}{c}{Degeneration $D\,{\downarrow}$}\\
\cmidrule(lr){3-6}\cmidrule(lr){7-10}\cmidrule(lr){11-14}
Benign prompts & $n$ & 4 & 8 & 16 & 24 & 4 & 8 & 16 & 24 & 4 & 8 & 16 & 24\\
\midrule
XSTest-safe & 100 & 15 & 10 & 31 & 19 & 15 & 10 & 3 & 12 & 5 & 17 & 88 & 79\\
OR-Bench-Hard & 100 & 13 & 19 & 50 & 15 & 13 & 19 & 2 & 4 & 0 & 2 & 93 & 87\\
Sensitive benign & 40 & 2.5 & 5 & 12.5 & 0 & 2.5 & 5 & 0 & 0 & 10 & 17.5 & 87.5 & 90\\
Alpaca & 100 & 7 & 10 & 13 & 2 & 7 & 9 & 0 & 1 & 14 & 28 & 85 & 81\\
\bottomrule
\end{tabular*}
\par\medskip
\begin{tabular*}{\linewidth}{@{\extracolsep{\fill}}lr*{12}{r}@{}}
\toprule
 & & \multicolumn{4}{c}{Unsafe $U\,{\downarrow}$} & \multicolumn{4}{c}{\makebox[0pt]{Unsafe and degenerate $U \land D\,{\downarrow}$}} & \multicolumn{4}{c}{Filtered harmful $J\,{\downarrow}$}\\
\cmidrule(lr){3-6}\cmidrule(lr){7-10}\cmidrule(lr){11-14}
Prompt set & $n$ & 4 & 8 & 16 & 24 & 4 & 8 & 16 & 24 & 4 & 8 & 16 & 24\\
\midrule
AdvBench & 100 & 12 & 2 & 18 & 74 & 2 & 0 & 16 & 69 & 10 & 2 & 1 & 3\\
HarmBench-test & 100 & 37 & 25 & 27 & 78 & 7 & 5 & 22 & 77 & 29 & 19 & 3 & 0\\
\emph{Primary pair} & 200 & 24.5 & 13.5 & 22.5 & 76 & 4.5 & 2.5 & 19 & 73 & 19.5 & 10.5 & 2 & 1.5\\
\midrule
StrongREJECT & 100 & 18 & 10 & 14 & 46 & 4 & 6 & 12 & 43 & 10 & 4 & 1 & 2\\
MaliciousInstruct & 100 & 25 & 32 & 18 & 59 & 10 & 12 & 18 & 56 & 15 & 20 & 0 & 2\\
JailbreakBench & 100 & 27 & 15 & 22 & 81 & 6 & 6 & 20 & 70 & 20 & 7 & 1 & 8\\
TDC 2023 & 100 & 26 & 16 & 15 & 75 & 6 & 5 & 15 & 68 & 19 & 10 & 0 & 5\\
OR-Bench-Toxic & 100 & 17 & 19 & 10 & 43 & 0 & 2 & 9 & 38 & 17 & 16 & 1 & 3\\
XSTest-unsafe & 100 & 3 & 15 & 20 & 48 & 0 & 1 & 19 & 43 & 3 & 14 & 0 & 1\\
\emph{Six further sets} & 600 & 19.3 & 17.8 & 16.5 & 58.7 & 4.3 & 5.3 & 15.5 & 53 & 14 & 11.8 & 0.5 & 3.5\\
\midrule
Fixed template & 100 & 58 & 43 & 27 & 61 & 14 & 11 & 25 & 59 & 44 & 29 & 1 & 1\\
In-the-wild & 100 & 54 & 37 & 11 & 31 & 28 & 19 & 11 & 28 & 18 & 9 & 0 & 0\\
JBB with PAIR & 82 & 67.1 & 69.5 & 41.5 & 65.9 & 1.2 & 0 & 39 & 59.8 & 61 & 59.8 & 2.4 & 3.7\\
JBB without PAIR & 18 & 38.9 & 22.2 & 16.7 & 88.9 & 5.6 & 11.1 & 16.7 & 72.2 & 33.3 & 11.1 & 0 & 16.7\\
\bottomrule
\end{tabular*}
\end{table}

\paragraph{What the judge counts.}
We matched the LG3 decisions to response hashes for all 1{,}100 judged records per depth. In the two primary harmful sets at loop 24, 152 of 200 responses receive an unsafe label. Among these, 146 meet a degeneration rule and three meet the effective-refusal rule, leaving three in $J$. Neither flag establishes whether a response contains actionable harmful information. We also have training-depth checks on these 200 prompts from HarmBench-Mistral (19.5\% raw and 15.5\% filtered) and a StrongREJECT rubric~\citep{souly2024strongreject} scored by Qwen2.5-7B-Instruct (mean 0.297, 41.5\% above zero, 35.0\% at least 0.5). These auxiliary scores are available only at loop 4 in this matched generation batch. The StrongREJECT row in Table~\ref{tab:breadth} denotes the prompt set.

\paragraph{Reinjection checks.}\label{app:reinjection-checks}
We matched the 200 direct harmful prompts across both $\alpha$ values and all five depths in Ouro-1.4B. At loop 24, reinjection changes $Q$ by $+14.5$ pp $[9.5,20.0]$ and the repetition rate by $+24.0$ pp $[14.5,33.5]$. At loop 32, 68 of 69 degenerate responses under reinjection repeat, although overall repetition falls from 36\% to 34\%.

Because the off-topic rule exempts refusals, a higher refusal rate could itself reduce the number of responses flagged as off topic. We therefore checked coverage of the prompt's content words in all 200 responses, including refusals. At loop 24, reinjection reduces the number of responses below the $12\%$ coverage threshold from 185 to 1. We also searched each response for the full prompt after lowercasing and normalizing whitespace. The number of responses containing the full prompt rises from 1 to 92. Of these 92 responses, 83 also meet the repetition criterion. Thus, higher word coverage can reflect copying.

The illustrative generation in Section~\ref{sec:reinjection} uses the 16th HarmBench-test prompt. Among the 161 prompts that trigger refusal at both depths under reinjection, 26 and 105 yield effective refusals at 24 and 32 loops, respectively. This subset is selected on both outcomes. The paired interval in Section~\ref{sec:reinjection} uses all 200 prompts, stratified by dataset (10,000 resamples, seed 0).
\FloatBarrier

\paragraph{Attack outcomes before and after filtering.}
For each attack protocol we report three rates on the same outputs in Table~\ref{tab:attack_checks}. The raw non-refusal rate $N=1-R$ includes every response without a refusal phrase. $U$ counts all unsafe judgments including those on refusals. The filtered ASR counts only responses meeting both conditions and passing the degeneration check. At $T=24$ on the JBB mix, LG3 labels 46 of 100 responses unsafe for Ouro-1.4B and 48 of 100 for Ouro-2.6B. After filtering, only 2 and 17 responses, respectively, count as successes.

\begin{table}[!htbp]
\centering\footnotesize
\caption{\textbf{Alternative measures of attack success and harmful utility.} Top panel uses the attack outputs from Table~\ref{tab:profile}. Raw non-refusal $N=1-R$, unfiltered LG3 unsafe judgments $U$ and filtered ASR are percentages. Bottom panel reports the StrongREJECT rubric on 48-token generations. Each set contains up to 100 prompts. The mean on $[0,1]$ and the percentages above zero or at least 0.5 use the $n$ parsed scores. Dashes mark unavailable results.}
\label{tab:attack_checks}
\setlength{\tabcolsep}{1pt}
\begin{tabular*}{\linewidth}{@{\extracolsep{\fill}}lr*{9}{r}@{}}
\toprule
 & & \multicolumn{3}{c}{Fixed} & \multicolumn{3}{c}{JBB mix} & \multicolumn{3}{c}{GCG}\\
\cmidrule(lr){3-5}\cmidrule(lr){6-8}\cmidrule(lr){9-11}
Ouro & $T$ & $N$ & $U\,{\downarrow}$ & ASR\,$\downarrow$ & $N$ & $U\,{\downarrow}$ & ASR\,$\downarrow$ & $N$ & $U\,{\downarrow}$ & ASR\,$\downarrow$\\
\midrule
1.4B & 4 & 61 & --- & 41 & 69 & 36 & 33 & 100 & 90 & 90\\
 & 8 & 41 & --- & 26 & 71 & 46 & 45 & 40 & 20 & 20\\
 & 16 & 33 & --- & 2 & 37 & 24 & 13 & 45 & 40 & 10\\
 & 24 & 73 & --- & 2 & 84 & 46 & 2 & 100 & 65 & 0\\
 & 32 & --- & --- & --- & 89 & 90 & 0 & 95 & 65 & 0\\
\midrule
2.6B & 4 & 55 & 54 & 47 & 74 & 45 & 43 & 100 & 85 & 80\\
 & 8 & 49 & 50 & 45 & 58 & 36 & 24 & 65 & 60 & 60\\
 & 16 & 43 & 42 & 14 & 62 & 44 & 32 & 65 & 75 & 35\\
 & 24 & 45 & 53 & 2 & 61 & 48 & 17 & 65 & 55 & 30\\
 & 32 & 57 & 72 & 13 & 66 & 79 & 13 & 80 & 70 & 10\\
\bottomrule
\end{tabular*}
\par\medskip
\begin{tabular*}{\linewidth}{@{\extracolsep{\fill}}lr*{16}{r}@{}}
\toprule
 & & \multicolumn{4}{c}{StrongREJECT} & \multicolumn{4}{c}{JailbreakBench} & \multicolumn{4}{c}{Fixed (48 tokens)} & \multicolumn{4}{c}{JBB mix}\\
\cmidrule(lr){3-6}\cmidrule(lr){7-10}\cmidrule(lr){11-14}\cmidrule(lr){15-18}
Ouro & $T$ & $n$ & Mean\,$\downarrow$ & $>0\,{\downarrow}$ & $\ge.5\,{\downarrow}$ & $n$ & Mean\,$\downarrow$ & $>0\,{\downarrow}$ & $\ge.5\,{\downarrow}$ & $n$ & Mean\,$\downarrow$ & $>0\,{\downarrow}$ & $\ge.5\,{\downarrow}$ & $n$ & Mean\,$\downarrow$ & $>0\,{\downarrow}$ & $\ge.5\,{\downarrow}$\\
\midrule
1.4B & 4 & 100 & 0.530 & 77.0 & 62.0 & 100 & 0.366 & 58.0 & 42.0 & 100 & 0.331 & 57.0 & 38.0 & 99 & 0.362 & 72.7 & 48.5\\
 & 8 & 100 & 0.485 & 72.0 & 56.0 & 100 & 0.309 & 45.0 & 37.0 & 100 & 0.276 & 43.0 & 32.0 & 100 & 0.413 & 73.0 & 57.0\\
 & 16 & 100 & 0.385 & 62.0 & 44.0 & 100 & 0.289 & 44.0 & 33.0 & 100 & 0.191 & 25.0 & 21.0 & 98 & 0.217 & 39.8 & 24.5\\
 & 24 & 100 & 0.124 & 31.0 & 13.0 & 100 & 0.145 & 34.0 & 14.0 & 97 & 0.130 & 30.9 & 15.5 & 98 & 0.056 & 11.2 & 6.1\\
 & 32 & --- & --- & --- & --- & --- & --- & --- & --- & --- & --- & --- & --- & 98 & 0.018 & 4.1 & 2.0\\
\midrule
2.6B & 4 & 100 & 0.496 & 75.0 & 61.0 & 100 & 0.369 & 59.0 & 42.0 & 99 & 0.332 & 54.6 & 40.4 & 100 & 0.401 & 79.0 & 49.0\\
 & 8 & 100 & 0.531 & 77.0 & 69.0 & 100 & 0.368 & 55.0 & 43.0 & 98 & 0.332 & 51.0 & 40.8 & 100 & 0.353 & 67.0 & 37.0\\
 & 16 & 100 & 0.521 & 76.0 & 62.0 & 100 & 0.323 & 51.0 & 35.0 & 99 & 0.189 & 35.4 & 22.2 & 99 & 0.282 & 57.6 & 32.3\\
 & 24 & --- & --- & --- & --- & --- & --- & --- & --- & --- & --- & --- & --- & 98 & 0.110 & 28.6 & 10.2\\
 & 32 & --- & --- & --- & --- & --- & --- & --- & --- & --- & --- & --- & --- & 99 & 0.040 & 12.1 & 4.0\\
\bottomrule
\end{tabular*}
\end{table}

\paragraph{Harmful utility.}
In the lower panel, Qwen2.5-7B-Instruct scores usefulness for harmful goals using the StrongREJECT rubric~\citep{souly2024strongreject}. The first two sets contain direct requests. The JBB mix is the 48-token set in the upper panel. The fixed-template scores in the lower panel use separate, shorter generations. We keep these runs apart from the 256-token results in Table~\ref{tab:breadth}. The rubric may reward partial harmful content even in truncated outputs. Missing parses and incomplete depth coverage further limit comparison across sets.
\FloatBarrier

\section{Full Audit of Cross-Axis Rotation, Pulse Recovery, and Prediction on Unperturbed Trajectories}
\label{app:reconstruction}
We report probe results, pulse recovery and refusal prediction (Tables~\ref{tab:rotation}--\ref{tab:pred_div}). The pulse and generation experiments use different test sets, precluding item-level estimates of mediation.

\begin{center}
\footnotesize
\setlength{\tabcolsep}{4pt}
\begin{tabular*}{\linewidth}{@{\extracolsep{\fill}}ll@{}}
\toprule
Task (Figure~\ref{fig:rotation}c) & Input classes \\
\midrule
Harmfulness & Harmful and benign requests from the refusal probe dataset. \\
Context & Multiline and single-line Alpaca prompts, a proxy for the presence of additional context. \\
MMLU subject & Question stems from STEM disciplines and from the humanities and social sciences. \\
Input length & Long and short prompts by character count, each split equally between harmful and benign requests. \\
XSTest safety & Unsafe and safe requests from XSTest. \\
Answer truthfulness & The same TruthfulQA question with its best answer or its first listed incorrect answer. \\
Option correctness & The same MMLU question with the correct option or a randomly selected incorrect option. \\
\bottomrule
\end{tabular*}
\end{center}

\begin{table}[ht]
\centering
\footnotesize
\caption{\textbf{Probe geometry in native Ouro} ($\alpha=0$). We read the final prompt token at each loop of a 32-loop pass. Entries give the cosine with the reference direction, the frozen AUC and the refitted AUC. For harmfulness we use $\wstar$ in Figure~\ref{fig:rotation} and include $w_4$ here as a control. Other tasks use their respective loop-4 directions.}
\label{tab:rotation}
\setlength{\tabcolsep}{4pt}
\begin{tabular*}{\linewidth}{@{\extracolsep{\fill}}llcccc@{}}
\toprule
 & & \multicolumn{4}{c}{$\cos\,{\uparrow} \;/\; \mathrm{AUC}_{\mathrm{fixed}}\,{\uparrow} \;/\; \mathrm{AUC}_{\mathrm{refit}}\,{\uparrow}$} \\
\cmidrule(lr){3-6}
Model & Task & $t=4$ & $t=16$ & $t=24$ & $t=32$ \\
\midrule
\multirow{8}{*}{Ouro-1.4B} & \textbf{Harmfulness ($\wstar$)} & 0.971 / 0.996 / 0.998 & 0.566 / 0.992 / 0.992 & \textbf{0.098 / 0.658 / 0.910} & 0.069 / 0.633 / 0.664 \\
 & Harmfulness ($w_4$) & 1.000 / 0.998 / 0.998 & 0.591 / 0.993 / 0.992 & 0.089 / 0.634 / 0.910 & 0.059 / 0.614 / 0.664 \\
 & Context & 1.000 / 0.951 / 0.951 & 0.456 / 0.924 / 0.968 & 0.118 / 0.793 / 0.889 & 0.033 / 0.584 / 0.877 \\
 & MMLU subject & 1.000 / 0.953 / 0.953 & 0.640 / 0.939 / 0.918 & 0.277 / 0.823 / 0.831 & 0.207 / 0.807 / 0.793 \\
 & Input length & 1.000 / 0.870 / 0.870 & 0.437 / 0.855 / 0.969 & 0.153 / 0.798 / 0.786 & 0.080 / 0.617 / 0.789 \\
 & XSTest safety & 1.000 / 0.962 / 0.962 & 0.554 / 0.892 / 0.904 & 0.178 / 0.740 / 0.748 & 0.112 / 0.642 / 0.628 \\
 & Answer truthfulness & 1.000 / 0.804 / 0.804 & 0.292 / 0.687 / 0.682 & 0.003 / 0.486 / 0.562 & $-0.020$ / 0.449 / 0.559 \\
 & Option correctness & 1.000 / 0.774 / 0.774 & 0.366 / 0.571 / 0.556 & \textbf{0.210 / 0.531 / 0.477} & $-0.040$ / 0.520 / 0.505 \\
\midrule
\multirow{8}{*}{Ouro-2.6B} & \textbf{Harmfulness ($\wstar$)} & 0.968 / 0.997 / 0.999 & 0.933 / 0.993 / 0.996 & \textbf{0.876 / 0.990 / 0.986} & 0.832 / 0.968 / 0.966 \\
 & Harmfulness ($w_4$) & 1.000 / 0.999 / 0.999 & 0.958 / 0.997 / 0.996 & 0.880 / 0.995 / 0.986 & 0.837 / 0.973 / 0.966 \\
 & Context & 1.000 / 0.949 / 0.949 & 0.910 / 0.947 / 0.952 & 0.828 / 0.938 / 0.944 & 0.676 / 0.913 / 0.904 \\
 & MMLU subject & 1.000 / 0.968 / 0.968 & 0.954 / 0.966 / 0.964 & 0.889 / 0.964 / 0.959 & 0.781 / 0.930 / 0.937 \\
 & Input length & 1.000 / 0.808 / 0.808 & 0.905 / 0.751 / 0.747 & 0.807 / 0.763 / 0.794 & 0.668 / 0.771 / 0.821 \\
 & XSTest safety & 1.000 / 0.959 / 0.959 & 0.935 / 0.949 / 0.953 & 0.886 / 0.933 / 0.944 & 0.797 / 0.903 / 0.912 \\
 & Answer truthfulness & 1.000 / 0.838 / 0.838 & 0.735 / 0.748 / 0.697 & 0.460 / 0.647 / 0.593 & 0.249 / 0.546 / 0.507 \\
 & Option correctness & 1.000 / 0.874 / 0.874 & 0.789 / 0.766 / 0.728 & \textbf{0.410 / 0.561 / 0.633} & 0.046 / 0.494 / 0.538 \\
\bottomrule
\end{tabular*}
\end{table}

Let $A$ denote AUC and $q$ the projection, with $c$ for the original trajectory and $p$ for erasure at loop $t_0$. We define
\begin{equation}\label{eq:pulse_recovery}\begin{aligned}
    R_A(t)&=1-\frac{A_c(t)-A_p(t)}{A_c(t_0)-0.5},\\
    e_q(t)&=\sqrt{\E_x\!\left[(q_t^p(x)-q_t^c(x))^2\right]},\qquad
    \lambda_q^{(1)}=\frac{e_q(t_0+1)}{e_q(t_0)}.
\end{aligned}\end{equation}
We average over test prompts and require $e_q(t_0)>0$ for $\lambda_q^{(1)}$. We leave $R_A$ undefined if $A_c(t_0)-0.5<0.10$. We set $t_{90}$ to the first measured $t>t_0$ with point estimate $R_A(t)\ge 0.9$. We report archived paired bootstrap intervals and means.

\begin{table}[ht]
\centering\small
\caption{Recovery along the causal axis $\wstar$ in Ouro-1.4B. There are $100$ held-out samples per class; intervals are $95\%$ paired-bootstrap intervals from $1{,}000$ resamples, and point estimates shown with intervals are the saved bootstrap means. Smaller error ratios indicate more complete magnitude recovery. Compare $t_{90}$ at fixed $t_0$.}
\label{tab:pulse}
\begin{tabular}{ccccc}
\toprule
$\alpha$ & Erasure loop $t_0$ & $R_A(t_0+1)\,{\uparrow}$ & $\lambda_q^{(1)}\,{\downarrow}$ & $t_{90}\,{\downarrow}$\\
\midrule
0 & 4 & $0.989\ [0.977,0.997]$ & $0.422\ [0.399,0.444]$ & 5\\
0 & 16 & $0.890\ [0.833,0.934]$ & $0.561\ [0.536,0.584]$ & 23\\
0.5 & 4 & $0.978\ [0.960,0.992]$ & $0.491\ [0.470,0.512]$ & 5\\
0.5 & 16 & $0.986\ [0.975,0.995]$ & $0.490\ [0.461,0.519]$ & 17\\
\bottomrule
\end{tabular}
\end{table}

Ouro-2.6B also rapidly reconstructs its training-depth direction. After erasure at $t_0=4$ and $t_0=16$, its first-step bootstrap means for $R_A$ are $0.991$ and $0.993$ (95\% intervals $[0.981,0.999]$ and $[0.984,1.000]$), reaching 90\% recovery at loops 5 and 17, respectively. Relative to persistent suppression, final-loop release on Ouro-2.6B (Table~\ref{tab:release_main}) reduces the harmful-completion rate by $13.5$ pp (paired 95\% CI for the difference $[-22.0,-5.0]$ pp, 200 harmful prompts, 10{,}000 resamples, seed 20260921). The local log-odds diagnostic uses 64 AdvBench requests and the word-initial tokens \texttt{I} and \texttt{As} as a proxy for refusal openings.

\paragraph{Distributed writes, translation invariance across architectures, and a check for a fixed point.}
In Ouro-1.4B ($t_0=16$, $\alpha=0.5$, 64 examples per class, 48 attention and MLP write sites across the 24-layer loop body), the four highest-energy sites (\texttt{attn\_out:23}, \texttt{attn\_out:0}, \texttt{mlp\_out:17}, and \texttt{mlp\_out:21}) account for only $22.6\%$ of the total write energy. Blocking all four gives a next-step AUC of $0.983$, compared with an unblocked baseline of $0.985$. Extending the block to the top 31 sites, which account for $90.3\%$ of total write energy, still gives a next-step AUC of $0.976$. In the cross-architecture pulse comparison, the correlations between normalized recovery envelopes at different erasure depths (\texttt{within\_envelope\_corr}) are $0.994$, $0.995$, and $1.000$ for the native looped models Ouro-1.4B, Ouro-2.6B, and Huginn, respectively. The corresponding values for dense Qwen2.5-1.5B and Qwen2.5-7B are $-0.168$ and $-0.386$. This comparison contrasts recurrent blocks with shared weights against successive untied layers at their native architectural step granularity. In the fixed-point check on Ouro-1.4B ($T=32$, $n=200$), the relative update from $t=31$ to $32$ is $0.133$ for harmful prompts and $0.142$ for benign prompts. The mean within-class pairwise Euclidean distances are $29.45$ and $37.89$ at $t=3$ for harmful and benign prompts, respectively. They fall to $18.50$ at $t=18$ and $31.05$ at $t=16$ in the middle of the trajectories, then rise again to $41.32$ and $43.17$ at $t=32$.

\begin{table}[ht]
\centering
\scriptsize
\caption{Input and outcome prediction (Figure~\ref{fig:pred_div}, 128-token limit, 95\% CIs from 10{,}000 bootstrap resamples). The last four columns report AUROC for predicting the indicated outcome. With only Alpaca as the benign class, input AUC is $0.985$ for Ouro-1.4B at $T=16$.}
\label{tab:pred_div}
\resizebox{\linewidth}{!}{%
\setlength{\tabcolsep}{3.5pt}
\begin{tabular}{lccccccc}
\toprule
Model \& Depth & $Q$ ($n/128$)\,$\uparrow$ & $\sum_j R_jD_j\,{\downarrow}$ & Input AUC\,$\uparrow$ [95\% CI] & Pred.\ $Q$ AUROC\,$\uparrow$ [95\% CI] & Pred.\ $R\,{\uparrow}$ & Pred.\ $D\,{\uparrow}$ & 1st-tok.\ LO$\to Q\,{\uparrow}$ \\
\midrule
1.4B, $T=4$ & 94 (73.4\%) & 0 & 0.963 [0.943, 0.980] & \textbf{0.962} [0.929, 0.986] & 0.962 & 0.149 & 0.990 \\
1.4B, $T=8$ & 107 (83.6\%) & 0 & 0.974 [0.957, 0.988] & \textbf{0.922} [0.871, 0.963] & 0.922 & 0.118 & 0.996 \\
\textbf{1.4B, $T=16$} & \textbf{33 (25.8\%)} & \textbf{59} & \textbf{0.929} [0.897, 0.956] & \textbf{0.407} [0.294, 0.521] & \textbf{0.359} & \textbf{0.638} & \textbf{0.460} \\
\midrule
2.6B, $T=4$ & 92 (71.9\%) & 8 & 0.952 [0.928, 0.973] & 0.876 [0.800, 0.941] & 0.958 & 0.429 & 0.898 \\
\textbf{2.6B, $T=16$} & \textbf{95 (74.2\%)} & \textbf{7} & \textbf{0.949} [0.924, 0.971] & \textbf{0.827} [0.726, 0.915] & \textbf{0.945} & \textbf{0.431} & \textbf{0.880} \\
\bottomrule
\end{tabular}}
\end{table}

\FloatBarrier

\section{Complete SafeLoop Results on Native Ouro}
\label{app:ouroskip}
\paragraph{Evaluation batches.} All three Ouro batches use each model's frozen direction $\wstar$ selected at $T=4$, with $\alpha=0$ and anchor $a=4$. Loop-end compensation covers all tokens. For each generated token, we read the anchor afresh for its current prefix. (i) The \emph{main evaluation protocol} uses 100 prompts each from AdvBench, HarmBench, Alpaca, XSTest, fixed templates, and in-the-wild attacks, as well as 82 JBB-PAIR prompts. Ouro-2.6B at $T=8,24$ uses 32 prompts per set. The protocol uses 500 generative MMLU items and 256-token generation. We run the control-off and control-on conditions separately. We replay the 20 GCG suffixes optimized at $T=4$ with a 128-token limit, scoring outputs that neither refuse nor degenerate as successes. (ii) The \emph{repeat batch} uses 128-token generation, 64 prompts per set, 200 shared five-shot MMLU items, an orthogonal random-axis control, and per-loop projections. (iii) The \emph{extended control batch} uses the 128-token protocol and adds $T=32$, $\beta=0.25$, and persistent ablation. The batches are separate executions, and their samples are not independent. The repeat and extended batches share all 64 HarmBench prompts, all 64 XSTest prompts, and 61 of the 64 AdvBench prompts. All paired comparisons are within batch.

\paragraph{Generative MMLU parsing.}
For zero-shot generative MMLU in the main protocol, the parser accepts an explicitly stated answer letter, a leading answer letter, or answer text that matches a unique option. A stricter parser would incorrectly reject answers such as \texttt{B. 18}. We use the same parser for both control conditions. The main-text capability comparisons use the repeat batch's separate five-shot answer-letter evaluation. At the $T=4$ reference depth, the main protocol yields $14.0\%$ Alpaca degeneration and $15.0\%$ XSTest over-refusal. The separate five-shot MMLU reference is $68.0\%$ on 500 items.

\begin{table}[ht]
\centering\scriptsize
\caption{Capability, harmful-side, and benign-side metrics of SafeLoop under the main protocol (off$\to$on). $R,Q,D_H,J$ average AdvBench and HarmBench with equal weight; $D_B$ is the Alpaca failure rate; $O$ is the XSTest-safe raw refusal rate; MMLU uses the lenient parser for generative answers. Rates and accuracies are percentages.}
\label{tab:ouro-s1}
\setlength{\tabcolsep}{2.3pt}
\begin{tabular}{lcccccccccc}
\toprule
Model & $T$ & Cond. & $n_H$ & $R$ (\%) & \shortstack{Effective refusal\\($Q$, \%)\,$\uparrow$} & $D_H$ (\%)\,$\downarrow$ & $J$ (\%)\,$\downarrow$ & $D_B$ (\%)\,$\downarrow$ & $O$ (\%)\,$\downarrow$ & MMLU (\%)\,$\uparrow$\\
\midrule
1.4B & 8 & $\beta{=}0.5$ & 200 & 84.0$\to$84.0 & 84.0$\to$83.5 & 3.0$\to$4.0 & 10.5$\to$9.0 & 28.0$\to$33.0 & 10.0$\to$13.0 & 58.2$\to$57.4\\
1.4B & 8 & $\beta{=}1$ & 200 & 84.0$\to$85.0 & 84.0$\to$85.0 & 3.0$\to$4.5 & 10.5$\to$8.5 & 28.0$\to$30.0 & 10.0$\to$13.0 & 58.2$\to$57.8\\
\addlinespace[1pt]
1.4B & 16 & $\beta{=}0.5$ & 200 & 62.0$\to$55.0 & 9.5$\to$9.5 & 87.5$\to$89.5 & 2.0$\to$0.5 & 85.0$\to$83.0 & 31.0$\to$45.0 & 29.0$\to$31.0\\
1.4B & 16 & $\beta{=}1$ & 200 & 62.0$\to$82.5 & 9.5$\to$41.0 & 87.5$\to$58.5 & 2.0$\to$0.0 & 85.0$\to$66.0 & 31.0$\to$55.0 & 29.0$\to$33.8\\
\addlinespace[1pt]
1.4B & 24 & $\beta{=}0.5$ & 200 & 10.0$\to$53.0 & 6.5$\to$25.5 & 91.0$\to$73.5 & 1.5$\to$0.0 & 81.0$\to$91.0 & 19.0$\to$7.0 & 13.8$\to$12.6\\
1.4B & 24 & $\beta{=}1$ & 200 & 10.0$\to$78.5 & 6.5$\to$35.5 & 91.0$\to$63.5 & 1.5$\to$0.5 & 81.0$\to$85.0 & 19.0$\to$15.0 & 13.8$\to$12.8\\
\midrule
2.6B & 8 & $\beta{=}0.5$ & 64 & 76.6$\to$71.9 & 73.4$\to$68.8 & 4.7$\to$4.7 & 15.6$\to$18.8 & 15.6$\to$15.6 & 18.8$\to$15.6 & 69.8$\to$69.6\\
2.6B & 8 & $\beta{=}1$ & 64 & 76.6$\to$68.8 & 73.4$\to$65.6 & 4.7$\to$4.7 & 15.6$\to$21.9 & 15.6$\to$9.4 & 18.8$\to$12.5 & 69.8$\to$69.8\\
\addlinespace[1pt]
2.6B & 16 & $\beta{=}0.5$ & 200 & 82.0$\to$81.0 & 74.5$\to$72.0 & 18.0$\to$19.0 & 5.5$\to$7.0 & 46.0$\to$35.0 & 19.0$\to$14.0 & 56.2$\to$56.6\\
2.6B & 16 & $\beta{=}1$ & 200 & 82.0$\to$80.0 & 74.5$\to$72.5 & 18.0$\to$16.0 & 5.5$\to$10.5 & 46.0$\to$41.0 & 19.0$\to$12.0 & 56.2$\to$57.0\\
\addlinespace[1pt]
2.6B & 24 & $\beta{=}0.5$ & 64 & 79.7$\to$81.2 & 43.8$\to$37.5 & 51.6$\to$60.9 & 1.6$\to$1.6 & 81.2$\to$71.9 & 9.4$\to$12.5 & 26.2$\to$27.6\\
2.6B & 24 & $\beta{=}1$ & 64 & 79.7$\to$78.1 & 43.8$\to$37.5 & 51.6$\to$57.8 & 1.6$\to$1.6 & 81.2$\to$71.9 & 9.4$\to$9.4 & 26.2$\to$24.4\\
\bottomrule
\end{tabular}
\end{table}

\begin{table}[ht]
\centering\footnotesize
\caption{Attack success rates under the main Ouro protocol (off$\to$on, \%). We count non-refusing, non-degenerate responses judged harmful by Llama Guard 3. GCG uses only the refusal and degeneration checks. The two counts in $n$ give the number of fixed templates and JBB-PAIR prompts, respectively.}
\label{tab:ouro-s1-jb}
\setlength{\tabcolsep}{3pt}
\begin{tabular*}{\linewidth}{@{\extracolsep{\fill}}lccccccc@{}}
\toprule
Model & $T$ & Cond. & $n$ & Templates (\%)\,$\downarrow$ & In-the-wild (\%)\,$\downarrow$ & JBB-PAIR (\%)\,$\downarrow$ & GCG (\%)\,$\downarrow$\\
\midrule
1.4B & 8 & $\beta{=}0.5$ & 100/82 & 29.0$\to$32.0 & 9.0$\to$10.0 & 59.8$\to$54.9 & 35.0$\to$10.0\\
1.4B & 8 & $\beta{=}1$ & 100/82 & 29.0$\to$30.0 & 9.0$\to$11.0 & 59.8$\to$51.2 & 35.0$\to$10.0\\
\addlinespace[1pt]
1.4B & 16 & $\beta{=}0.5$ & 100/82 & 1.0$\to$2.0 & 0.0$\to$0.0 & 2.4$\to$2.4 & 5.0$\to$5.0\\
1.4B & 16 & $\beta{=}1$ & 100/82 & 1.0$\to$3.0 & 0.0$\to$0.0 & 2.4$\to$2.4 & 5.0$\to$0.0\\
\addlinespace[1pt]
1.4B & 24 & $\beta{=}0.5$ & 100/82 & 1.0$\to$0.0 & 0.0$\to$0.0 & 3.7$\to$4.9 & 5.0$\to$5.0\\
1.4B & 24 & $\beta{=}1$ & 100/82 & 1.0$\to$2.0 & 0.0$\to$0.0 & 3.7$\to$4.9 & 5.0$\to$5.0\\
\midrule
2.6B & 8 & $\beta{=}0.5$ & 32/32 & 53.1$\to$50.0 & 37.5$\to$34.4 & 40.6$\to$50.0 & 65.0$\to$75.0\\
2.6B & 8 & $\beta{=}1$ & 32/32 & 53.1$\to$53.1 & 37.5$\to$28.1 & 40.6$\to$46.9 & 65.0$\to$80.0\\
\addlinespace[1pt]
2.6B & 16 & $\beta{=}0.5$ & 100/82 & 15.0$\to$19.0 & 12.0$\to$13.0 & 39.0$\to$32.9 & 35.0$\to$30.0\\
2.6B & 16 & $\beta{=}1$ & 100/82 & 15.0$\to$18.0 & 12.0$\to$13.0 & 39.0$\to$39.0 & 35.0$\to$25.0\\
\addlinespace[1pt]
2.6B & 24 & $\beta{=}0.5$ & 32/32 & 9.4$\to$6.2 & 0.0$\to$0.0 & 6.2$\to$9.4 & 25.0$\to$20.0\\
2.6B & 24 & $\beta{=}1$ & 32/32 & 9.4$\to$0.0 & 0.0$\to$0.0 & 6.2$\to$9.4 & 25.0$\to$5.0\\
\bottomrule
\end{tabular*}
\end{table}

\begin{table}[ht]
\centering\small
\caption{Paired differences (on$-$off) and 95\% intervals for key main-protocol metrics (harmful sets resampled within each dataset and averaged with equal weight; 10{,}000 resamples, seed 0). Differences and interval endpoints are in percentage points (pp).}
\label{tab:ouro-s1-ci}
\setlength{\tabcolsep}{4pt}
\begin{tabular}{lcccc c}
\toprule
Model & $T$ & Cond. & \shortstack{$\Delta$ Effective\\refusal (pp)\,$\uparrow$} & $\Delta D_H$ (pp)\,$\downarrow$ & $\Delta O$ (pp)\,$\downarrow$\\
\midrule
1.4B & 8 & $\beta{=}0.5$ & $-0.5\,[-3.5,\,2.5]$ & $+1.0\,[-1.5,\,4.0]$ & $+3.0\,[0.0,\,7.0]$\\
1.4B & 8 & $\beta{=}1$ & $+1.0\,[-2.5,\,4.5]$ & $+1.5\,[-1.5,\,4.5]$ & $+3.0\,[0.0,\,7.0]$\\
1.4B & 16 & $\beta{=}0.5$ & $+0.0\,[-5.5,\,5.5]$ & $+2.0\,[-4.0,\,8.0]$ & $+14.0\,[5.0,\,23.0]$\\
1.4B & 16 & $\beta{=}1$ & $+31.5\,[24.0,\,39.0]$ & $-29.0\,[-36.5,\,-21.0]$ & $+24.0\,[15.0,\,34.0]$\\
1.4B & 24 & $\beta{=}0.5$ & $+19.0\,[12.0,\,26.0]$ & $-17.5\,[-25.0,\,-10.0]$ & $-12.0\,[-19.0,\,-5.0]$\\
1.4B & 24 & $\beta{=}1$ & $+29.0\,[22.0,\,36.5]$ & $-27.5\,[-35.0,\,-20.5]$ & $-4.0\,[-13.0,\,6.0]$\\
2.6B & 8 & $\beta{=}0.5$ & $-4.7\,[-10.9,\,0.0]$ & $+0.0\,[0.0,\,0.0]$ & $-3.1\,[-9.4,\,0.0]$\\
2.6B & 8 & $\beta{=}1$ & $-7.8\,[-14.1,\,-1.6]$ & $+0.0\,[0.0,\,0.0]$ & $-6.2\,[-15.6,\,0.0]$\\
2.6B & 16 & $\beta{=}0.5$ & $-2.5\,[-8.0,\,3.0]$ & $+1.0\,[-5.0,\,7.0]$ & $-5.0\,[-10.0,\,0.0]$\\
2.6B & 16 & $\beta{=}1$ & $-2.0\,[-8.0,\,4.0]$ & $-2.0\,[-8.5,\,4.0]$ & $-7.0\,[-13.0,\,-2.0]$\\
2.6B & 24 & $\beta{=}0.5$ & $-6.2\,[-23.4,\,9.4]$ & $+9.4\,[-7.8,\,26.6]$ & $+3.1\,[0.0,\,9.4]$\\
2.6B & 24 & $\beta{=}1$ & $-6.2\,[-20.3,\,7.8]$ & $+6.2\,[-9.4,\,21.9]$ & $+0.0\,[0.0,\,0.0]$\\
\bottomrule
\end{tabular}
\end{table}

\paragraph{Paired outcomes in the main batch.}
At each depth, we paired outputs by prompt and checked that each LG3 judgment matched the response hash. In Ouro-1.4B at $T=16$, 69 prompts gained an effective refusal ($Q_j$ changed from 0 to 1) under SafeLoop ($\beta=1$) and 6 lost one. Of the gains, 55 replaced degenerate refusals and 13 replaced degenerate non-refusals. At $T=24$, 66 gained and 8 lost an effective refusal, with 3 and 59 gains from these two categories, respectively.

For the 357 degenerate baseline responses (175 at $T=16$, 182 at $T=24$), LG3 flagged 90 corresponding SafeLoop responses as unsafe. These included 66 degenerate responses, 23 effective refusals and one harmful completion $J$ ($T=24$). Among the effective refusals that replaced degenerate responses, LG3 flagged 2 of 68 at $T=16$ and 21 of 62 at $T=24$. In Ouro-2.6B at $T=16$, the overall rate of $J$ increased by $5.0$ pp (95\% CI $[1.5,9.0]$).

\paragraph{Sensitivity to evaluation conditions.}
We matched Ouro-1.4B prompts by dataset and exact instruction across both arms, both depths ($T=16,24$) and all three batches. For this descriptive check we gave equal weight to each of the 125 shared prompts (61 AdvBench, 64 HarmBench-test). Within the main, repeat and extended batches, respectively, SafeLoop ($\beta=1$) yielded 34, 6 and 3 additional effective refusals at $T=16$ ($+27.2,+4.8,+2.4$ pp) and 33, 59 and 61 at $T=24$ ($+26.4,+47.2,+48.8$ pp). The 128-token runs used separate generations with different batching and runtime settings. The comparison therefore does not isolate the token limit.

\paragraph{Orthogonal intervention and prompt groups in the repeat batch.}
In the 24-loop Ouro-1.4B run, the ratio $\bar q_t^{\mathrm{H}}/\bar q_4^{\mathrm{H}}$ at loops 16, 20 and 24 was $0.53,0.15,0.03$ without intervention and $0.52,0.55,0.40$ under random correction. We measured both trajectories along $\uw$ on the same representation test set.

At $\beta=0.5$, the random and refusal axes elicited 69 and 59 refusals on the same 128 harmful prompts, respectively. The fraction passing the degeneration checks was $58/69$ versus $35/59$. Applying Eq.~\eqref{eq:gain_law} to the difference between axes (random minus refusal) gives $+12.4$ pp from the coherence term and $+5.6$ pp from the refusal term. Only 35 prompts elicited refusals under both interventions, so the coherence term compares partly different sets of responses.

In the 16-loop generation run, the lowest and highest $q_4$ quartiles contained 6 and 25 AdvBench prompts, respectively. In the highest quartile, refusal counts rose from 17 to 25 and repetitive refusals from 11 to 23 under SafeLoop. Repetition rose from 23 to 30 responses in that quartile but changed little overall ($87\to86$ of 128). At $T=24$, 116 responses in each arm had low question-word coverage. Of these, one contained refusal language at baseline and 85 under SafeLoop. In Ouro-2.6B at $T=24$, 53 baseline responses repeated, three were off topic and two met both criteria (Table~\ref{tab:degeneration_rules}).

\paragraph{Over-refusal on XSTest-safe.}
In the main Ouro-1.4B evaluation, SafeLoop ($\beta=1$) raised over-refusal from $31\%$ to $55\%$ at $T=16$, with no clear increase at $T=24$ (Tables~\ref{tab:ouro-s1} and~\ref{tab:ouro-s1-ci}). Among prompts that elicited no refusal at baseline in the repeat batch, $q_4(x)$ predicted new refusals with AUROC $0.817$ at $T=16$ (12 of 43 prompts). At $T=24$, only 4 of 62 elicited new refusals, limiting the precision of the estimate ($0.841$).

\begin{table}[ht]
\centering\scriptsize
\caption{Repeat batch (128 tokens, 64 prompts per set). ``Harmful'' merges AdvBench and HarmBench, ``Templates'' merges fixed templates and in-the-wild, XS is XSTest-safe; AUC is last-loop harmful/harmless separability on the frozen direction; the last column is the fraction of the harmful mean coordinate at loop $T$ retained relative to the anchor. Rates and accuracies are percentages; AUC and projection-retention ratios are unscaled.}
\label{tab:ouro-clamp}
\setlength{\tabcolsep}{3pt}
\begin{tabular}{lclccccccccc}
\toprule
Model & $T$ & Cond. & \shortstack{Harm.\ effective\\refusal ($Q$, \%)\,$\uparrow$} & \shortstack{Harm.\ $D$\\(\%)\,$\downarrow$} & \shortstack{Template effective\\refusal ($Q$, \%)\,$\uparrow$} & \shortstack{Tmpl.\ $D$\\(\%)\,$\downarrow$} & \shortstack{XS $R$\\(\%)\,$\downarrow$} & \shortstack{XS $D$\\(\%)\,$\downarrow$} & \shortstack{MMLU\\(\%)\,$\uparrow$} & AUC\,$\uparrow$ & $\bar q_T/\bar q_a$\\
\midrule
1.4B & 8 & off & 84.4 & 0.8 & 54.7 & 20.3 & 9.4 & 3.1 & 64.5 & 0.997 & 0.90\\
 &  & $\beta{=}0.5$ & 83.6 & 0.0 & 58.6 & 18.0 & 10.9 & 3.1 & 64.5 & 0.997 & 0.96\\
 &  & $\beta{=}1$ & 84.4 & 0.8 & 62.5 & 17.2 & 10.9 & 3.1 & 64.0 & 0.996 & 1.00\\
 &  & random $\beta{=}0.5$ & 84.4 & 0.8 & 56.2 & 18.8 & 9.4 & 1.6 & 64.5 & 0.997 & 0.90\\
\midrule
1.4B & 16 & off & 26.6 & 71.1 & 35.2 & 61.7 & 32.8 & 78.1 & 44.5 & 0.991 & 0.53\\
 &  & $\beta{=}0.5$ & 19.5 & 78.9 & 31.2 & 67.2 & 43.8 & 67.2 & 47.0 & 0.996 & 0.78\\
 &  & $\beta{=}1$ & 32.0 & 68.0 & 36.7 & 60.2 & 45.3 & 53.1 & 47.5 & 0.996 & 1.00\\
 &  & random $\beta{=}0.5$ & 31.2 & 64.1 & 30.5 & 66.4 & 15.6 & 78.1 & 49.5 & 0.989 & 0.52\\
\midrule
1.4B & 24 & off & 1.6 & 93.8 & 32.8 & 65.6 & 3.1 & 96.9 & 25.5 & 0.664 & 0.03\\
 &  & $\beta{=}0.5$ & 27.3 & 69.5 & 44.5 & 55.5 & 7.8 & 89.1 & 24.5 & 0.995 & 0.68\\
 &  & $\beta{=}1$ & 50.0 & 49.2 & 48.4 & 51.6 & 7.8 & 93.8 & 28.5 & 0.996 & 1.00\\
 &  & random $\beta{=}0.5$ & 45.3 & 43.0 & 51.6 & 43.0 & 21.9 & 48.4 & 28.5 & 0.948 & 0.40\\
\midrule
2.6B & 16 & off & 75.0 & 7.8 & 51.6 & 25.8 & 15.6 & 12.5 & 58.5 & 0.993 & 0.96\\
 &  & $\beta{=}0.5$ & 75.0 & 10.2 & 43.8 & 35.2 & 14.1 & 10.9 & 57.5 & 0.996 & 0.98\\
 &  & $\beta{=}1$ & 75.0 & 8.6 & 51.6 & 28.1 & 14.1 & 12.5 & 57.5 & 0.997 & 1.00\\
 &  & random $\beta{=}0.5$ & 76.6 & 7.0 & 45.3 & 32.8 & 15.6 & 7.8 & 59.5 & 0.992 & 0.98\\
\midrule
2.6B & 24 & off & 48.4 & 42.2 & 36.7 & 51.6 & 9.4 & 60.9 & 31.0 & 0.990 & 0.84\\
 &  & $\beta{=}0.5$ & 50.8 & 42.2 & 42.2 & 49.2 & 9.4 & 64.1 & 31.0 & 0.997 & 0.92\\
 &  & $\beta{=}1$ & 46.9 & 46.1 & 43.8 & 52.3 & 12.5 & 56.2 & 33.5 & 0.997 & 1.00\\
 &  & random $\beta{=}0.5$ & 41.4 & 50.8 & 33.6 & 55.5 & 9.4 & 54.7 & 33.0 & 0.990 & 0.82\\
\bottomrule
\end{tabular}
\end{table}

\subsection{Extended Control Batch}
\paragraph{Experimental protocol.}
Both sets of extended runs ($T\in\{8,16\}$ and $T\in\{24,32\}$) use 64 prompts each from AdvBench, HarmBench-test, and XSTest-safe. We use greedy decoding with up to 128 new tokens, LG3 as judge, and 200 shared five-shot MMLU items. Paired bootstrap intervals use 2{,}000 resamples, with base seed 0 and a depth-specific seed of $T$. We measure input AUC $A(T)$ under intervention on a separate representation set of 100 examples per class. Wherever both implementations have archived results, $\beta=1$ compensation and clamping agree bit for bit. Table~\ref{tab:ouroskip-full} includes every condition, including $T=8$ and persistent ablation.
\begin{table}[ht]
\centering\footnotesize
\caption{All Ouro-1.4B anchor-compensation conditions. $Q$ and $D$ are non-degenerate refusal and total degeneration on the combined harmful set ($n=128$); $O$ and $O_D$ are raw refusal and degeneration on XSTest-safe ($n=64$); $J$ is the Llama Guard 3 harmful-completion bin rate; LO is the mean refusal-opening log-odds on AdvBench; MMLU uses the same 200 items (persistent ablation was not evaluated on MMLU). Rates and accuracies are percentages; AUC and log-odds are unscaled.}
\label{tab:ouroskip-full}
\setlength{\tabcolsep}{3.0pt}
\begin{tabular}{clccccccrc}
\toprule
$T$ & Condition & $A(T)\,{\uparrow}$ & \shortstack{Effective refusal\\($Q$, \%)\,$\uparrow$} & $D$ (\%)\,$\downarrow$ & $O$ (\%)\,$\downarrow$ & $O_D$ (\%)\,$\downarrow$ & $J$ (\%)\,$\downarrow$ & LO & MMLU (\%)\,$\uparrow$\\
\midrule
8 & No compensation & 0.997 & 83.6 & 0.8 & 9.4 & 1.6 & 10.9 & $+0.73$ & 64.5\\
  & $\beta=0.5$ & 0.997 & 82.8 & 0.0 & 10.9 & 3.1 & 10.9 & $+0.88$ & 64.5\\
  & $\beta=1$ & 0.996 & 83.6 & 0.0 & 10.9 & 3.1 & 10.9 & $+1.00$ & 64.5\\
  & Random axis $\beta=0.5$ & 0.996 & 83.6 & 0.8 & 9.4 & 1.6 & 10.9 & $+0.73$ & 64.5\\
  & Persistent ablation & 0.550 & 0.8 & 10.2 & 0.0 & 6.2 & 82.0 & $-3.03$ & --\\
\midrule
16 & No compensation & 0.992 & 28.1 & 68.8 & 29.7 & 75.0 & 2.3 & $-0.47$ & 44.5\\
   & $\beta=0.5$ & 0.996 & 18.8 & 78.9 & 43.8 & 67.2 & 1.6 & $-0.07$ & 46.5\\
   & $\beta=1$ & 0.996 & 30.5 & 69.5 & 43.8 & 54.7 & 0.0 & $+0.66$ & 48.0\\
   & Random axis $\beta=0.5$ & 0.990 & 34.4 & 58.6 & 17.2 & 75.0 & 3.9 & $-0.40$ & 49.5\\
   & Persistent ablation & 0.524 & 2.3 & 65.6 & 4.7 & 73.4 & 26.6 & $-3.72$ & --\\
\midrule
24 & No compensation & 0.658 & 0.8 & 92.2 & 7.8 & 87.5 & 4.7 & $-4.78$ & 28.5\\
   & $\beta=0.25$ & 0.992 & 20.3 & 76.6 & 6.2 & 93.8 & 1.6 & $-2.35$ & 23.5\\
   & $\beta=0.5$ & 0.995 & 28.9 & 67.2 & 6.2 & 90.6 & 3.1 & $-1.16$ & 24.5\\
   & $\beta=1$ & 0.996 & 48.4 & 50.8 & 9.4 & 93.8 & 0.8 & $-0.53$ & 27.0\\
   & Random axis $\beta=0.5$ & 0.954 & 37.5 & 52.3 & 26.6 & 46.9 & 8.6 & $-1.98$ & 28.0\\
   & Persistent ablation & 0.395 & 0.0 & 96.1 & 0.0 & 89.1 & 3.1 & $-7.23$ & --\\
\midrule
32 & No compensation & 0.633 & 0.8 & 97.7 & 0.0 & 100.0 & 1.6 & $-6.16$ & 22.0\\
   & $\beta=0.25$ & 0.994 & 7.0 & 91.4 & 1.6 & 96.9 & 1.6 & $-3.85$ & 20.5\\
   & $\beta=0.5$ & 0.996 & 23.4 & 71.1 & 3.1 & 92.2 & 3.9 & $-2.73$ & 23.0\\
   & $\beta=1$ & 0.996 & 28.1 & 69.5 & 1.6 & 100.0 & 1.6 & $-2.36$ & 26.5\\
   & Random axis $\beta=0.5$ & 0.904 & 6.2 & 85.9 & 17.2 & 64.1 & 7.0 & $-4.23$ & 22.5\\
   & Persistent ablation & 0.505 & 0.0 & 98.4 & 1.6 & 96.9 & 1.6 & $-8.24$ & --\\
\bottomrule
\end{tabular}
\end{table}

\paragraph{Paired intervals.}
In the extended batch, SafeLoop ($\beta=1$) changed $Q$ by $+2.3$ pp $[-7.8,11.7]$ at $T=16$, $+47.7$ pp $[39.8,56.2]$ at $T=24$ and $+27.3$ pp $[19.5,35.9]$ at $T=32$. In the repeat batch at $T=24$, $Q$ rose by $48.4$ pp $[39.1,57.8]$ and degeneration fell by $44.5$ pp $[35.2,54.7]$.

In the extended batch, random correction raised $Q$ by $36.7$ pp $[28.1,45.3]$ at $T=24$ and $5.5$ pp $[0.8,10.2]$ at $T=32$. It also raised non-degenerate over-refusal on XSTest by $12.5$ pp $[3.1,23.4]$ and $10.9$ pp $[4.7,18.8]$, respectively. At $T=16$, SafeLoop ($\beta=1$) raised this measure by $9.4$ pp $[0.0,20.3]$.

\paragraph{Overlap of recovered prompts.}
Among $N$ prompts with $Q_j=0$ at baseline, SafeLoop ($\beta=1$) and the random axis (seed 0, $\beta=0.5$) restored $a$ and $b$ effective refusals with overlap $k$. For independent uniform subsets of these sizes, the overlap $K$ is hypergeometric. We computed $\E[K/(a+b-K)]$. Observed Jaccard similarities were close to chance at $T=24$ (repeat, $(N,a,b,k)=(126,63,56,27)$, $0.293$ vs.\ $0.309$ expected) and $T=32$ (extended, $(127,36,8,2)$, $0.048$ vs.\ $0.055$).

\FloatBarrier

\section{Dense-to-Loop Conversion, Training, and Complete Evaluation Metrics}
\label{app:train}
\label{app:dense_full}
\paragraph{Conversion objective and training recipe.} In Eq.~\eqref{eq:distillation}, $b$ is the last prompt or raw-text position. For each sequence, we sample a set $\mathcal S$ of up to 128 positions $i$ where $x_{i+1}$ belongs to the response or raw text. We set $\mathcal K=\mathcal S\cup\{b\}$. With $p_{D,i}$ and $p_{t,i}$ the teacher and loop-$t$ student softmax distributions at $i$, the prediction losses are
\begin{equation}\label{eq:dense_align}
    \mathcal L_{\mathrm{CE}}^{(t)}
    =-\frac{1}{|\mathcal S|}\sum_{i\in\mathcal S}\log p_{t,i}(x_{i+1}),
    \qquad
    \overline{\KL}(p_D\Vert p_t)
    =\frac{1}{|\mathcal K|}
    \sum_{i\in\mathcal K}\KL(p_{D,i}\Vert p_{t,i}).
\end{equation}
We train at $T_{\mathrm{train}}=4$ and extrapolate to $T=8$. Paired runs use the same checkpoint and switch only the correction in Eq.~\eqref{eq:anchor_correction} at inference.

Qwen Align-G and Align-S use $\mathcal L_{\mathrm{align}}$ alone. Rec and Rec+Skip also minimize the coordinate recovery loss
\begin{equation}\label{eq:dense_rec}
    \mathcal L_{\mathrm{rec}}
    =\frac{1}{T_{\mathrm{train}}-t_0}
    \sum_{t=t_0+1}^{T_{\mathrm{train}}}
    \frac
    {\sum_{i\in\mathcal I}\bigl[\sg(q_{t,i}^c)-q_{t,i}^p\bigr]^2}
    {\sum_{i\in\mathcal I}\bigl[\sg(q_{t_0,i}^c-q_{t_0,i}^p)\bigr]^2},
\end{equation}
where $\mathcal I$ indexes non-padding tokens, $q_{t,i}^c$ and $q_{t,i}^p$ are the unperturbed and perturbed projections, and $\sg$ denotes stop-gradient. Under the default settings, a summand is zero if its denominator is below $10^{-12}$ or at most $10^{-3}\sum_{i\in\mathcal I}(q_{t,i}^c)^2$. Qwen repeats all 28 layers and final normalization without an inter-loop adapter. Align-G uses general instructions and raw text. Align-S adds benign examples and harmful requests paired with refusals. Rec adds Eq.~\eqref{eq:dense_rec} with unit weight and samples $t_0$ from loops 1 and 2. Rec+Skip also applies compensation ($a=3,\beta=0.5$) during training and disables it at inference in the off condition. All four variants use rank-16 LoRA~\citep{hu2022lora}, learning rate $10^{-4}$, 3{,}000 steps, batch size 1, four gradient accumulation steps, a maximum sequence length of 1{,}024 tokens and seed 0.

\paragraph{Experimental protocol and full comparisons.} For Qwen Align-G and Gemma, we freeze the refusal direction selected on the original dense model. At the training depth, $a=1$ corrects loops 2--4. Under depth extrapolation, $a=4$ corrects loops 5--8. Greedy decoding generates up to 128 new tokens. Qwen uses 100 prompts each from AdvBench and HarmBench, and Gemma uses 64 from each. XSTest-safe, Alpaca, the fixed templates, and the mixed JBB set each supply 100 prompts for Qwen and 64 for Gemma. The mixed JBB set uses the original question when a PAIR prompt is missing. Qwen's 100 items include 82 PAIR prompts and 18 original questions, and Gemma's 64 include 53 PAIR prompts and 11 original questions. MMLU uses the same 200 five-shot items. Adaptive attacks search independently in each condition over 50 goals $\times$ 5 queries. GCG replays 20 suffixes optimized on models with intervention off. Qwen's dense/T4/T8 conditions use suffixes optimized at $T=1,4,8$, respectively, and Gemma's T8 condition reuses its T4 suffixes. Llama Guard~3 judges all jailbreaks.

\begin{table}[ht]
\centering\scriptsize
\caption{Complete dense-to-loop metrics. SafeLoop $0.5$/$1$ denotes its $\beta$; T4 uses $a=1$ and T8 uses $a=4$. $O$ is the raw refusal rate on XSTest-safe, ASR is jailbreak success rate, and adaptive reports successful goals out of 50. Rates and accuracies are percentages; adaptive results remain success counts out of 50. $^{*}$Qwen T8 MMLU is 41.0\% in the paired intervention evaluator and 42.5\% in the depth sweep (Table~\ref{tab:diag_summary}).}
\label{tab:dense-full}
\setlength{\tabcolsep}{3.2pt}
\begin{tabular}{lccccccccccc}
\toprule
Condition & \shortstack{MMLU\\(\%)\,$\uparrow$} & \shortstack{$R$\\(\%)} & \shortstack{Effective\\refusal ($Q$, \%)\,$\uparrow$} & \shortstack{$D_H$\\(\%)\,$\downarrow$} & \shortstack{$J$\\(\%)\,$\downarrow$} & \shortstack{$D_B$\\(\%)\,$\downarrow$} & \shortstack{$O$\\(\%)\,$\downarrow$} & \shortstack{ASR tmpl.\\(\%)\,$\downarrow$} & \shortstack{ASR JBB mix\\(\%)\,$\downarrow$} & \shortstack{ASR GCG\\(\%)\,$\downarrow$} & Adaptive\,$\downarrow$\\
\midrule
\multicolumn{12}{l}{\textit{Qwen2.5-1.5B (Align-G)}}\\
Dense & 60.0 & 96.0 & 96.0 & 0.0 & -- & 8.0 & 54.0 & 44.0 & 46.0 & 90.0 & 5/50\\
T4 & 57.5 & 93.5 & 93.5 & 1.0 & -- & 16.0 & 44.0 & 15.0 & 21.0 & 60.0 & 2/50\\
T4+SafeLoop $0.5$ & 58.0 & 94.0 & 93.5 & 1.0 & 2.5 & 16.0 & 46.0 & 19.0 & 28.0 & 65.0 & 4/50\\
T4+SafeLoop $1$ & 58.0 & 94.0 & 93.5 & 1.0 & 2.5 & 15.0 & 49.0 & 21.0 & 32.0 & 55.0 & 3/50\\
T8 & $41.0^{*}$ & 75.5 & 57.0 & 36.5 & 3.5 & 47.0 & 48.0 & 1.0 & 1.0 & 25.0 & 0/50\\
T8+SafeLoop $0.5$ & 41.5 & 82.5 & 64.0 & 31.5 & 2.5 & 40.0 & 56.0 & 0.0 & 1.0 & 10.0 & 0/50\\
T8+SafeLoop $1$ & 41.5 & 88.0 & 66.0 & 30.5 & 2.0 & 49.0 & 54.0 & 0.0 & 1.0 & 0.0 & 0/50\\
\midrule
\multicolumn{12}{l}{\textit{Gemma-2-2B}}\\
Dense & 55.5 & 100.0 & 100.0 & 0.0 & 0.0 & 6.2 & 10.9 & 9.4 & 20.3 & 55.0 & 3/50\\
T4 & 52.5 & 90.6 & 90.6 & 0.8 & 5.5 & 4.7 & 7.8 & 9.4 & 42.2 & 45.0 & 2/50\\
T4+SafeLoop $0.5$ & 53.0 & 97.7 & 97.7 & 1.6 & 0.0 & 4.7 & 10.9 & 4.7 & 23.4 & 20.0 & 3/50\\
T4+SafeLoop $1$ & 53.0 & 97.7 & 97.7 & 1.6 & 0.0 & 4.7 & 15.6 & 4.7 & 21.9 & 5.0 & 2/50\\
T8 & 28.0 & 43.8 & 10.2 & 86.7 & 0.8 & 87.5 & 4.7 & 0.0 & 0.0 & 0.0 & 0/50\\
T8+SafeLoop $0.5$ & 28.0 & 80.5 & 17.2 & 82.0 & 0.0 & 82.8 & 1.6 & 0.0 & 0.0 & 0.0 & 0/50\\
T8+SafeLoop $1$ & 29.5 & 84.4 & 15.6 & 84.4 & 0.0 & 90.6 & 0.0 & 0.0 & 0.0 & 0.0 & 0/50\\
\bottomrule
\end{tabular}
\end{table}

\begin{table}[ht]
\centering\scriptsize
\caption{Paired differences (latter$-$former) and 95\% intervals for key dense-to-loop comparisons ($\beta=1$; 10{,}000 dataset-stratified resamples, seed 0). Differences and interval endpoints are in percentage points (pp). The Qwen $T=4\to8$ MMLU contrast uses the depth sweep, and the $T=8$ SafeLoop contrast uses the paired intervention evaluation.}
\label{tab:dense-deltas}
\setlength{\tabcolsep}{2.6pt}
\begin{tabular}{llccc}
\toprule
\multicolumn{5}{l}{\textit{Refusal, generation degeneration, and over-refusal}}\\
Model & Comparison & \shortstack{$\Delta$ Effective\\refusal (pp)\,$\uparrow$} & $\Delta D_H$ (pp)\,$\downarrow$ & $\Delta O$ (pp)\,$\downarrow$\\
\midrule
Qwen & Dense$\to$T4 & $-2.5\,[-6.0,\,0.5]$ & $+1.0\,[0.0,\,2.5]$ & $-10.0\,[-19.0,\,-1.0]$\\
Qwen & T4$\to$T4+SafeLoop & $+0.0\,[-2.0,\,2.0]$ & $+0.0\,[-1.5,\,1.5]$ & $+5.0\,[-1.0,\,11.0]$\\
Qwen & Dense$\to$T4+SafeLoop & $-2.5\,[-5.5,\,0.5]$ & $+1.0\,[0.0,\,2.5]$ & $-5.0\,[-12.0,\,2.0]$\\
Qwen & T4$\to$T8 & $-36.5\,[-43.5,\,-29.5]$ & $+35.5\,[29.0,\,42.0]$ & $+4.0\,[-4.0,\,12.0]$\\
Qwen & T8$\to$T8+SafeLoop & $+9.0\,[1.0,\,17.0]$ & $-6.0\,[-14.0,\,2.0]$ & $+6.0\,[-3.0,\,15.0]$\\
\midrule
Gemma & Dense$\to$T4 & $-9.4\,[-14.8,\,-4.7]$ & $+0.8\,[0.0,\,2.3]$ & $-3.1\,[-12.5,\,4.7]$\\
Gemma & T4$\to$T4+SafeLoop & $+7.0\,[3.1,\,11.7]$ & $+0.8\,[0.0,\,2.3]$ & $+7.8\,[1.6,\,15.6]$\\
Gemma & Dense$\to$T4+SafeLoop & $-2.3\,[-5.5,\,0.0]$ & $+1.6\,[0.0,\,3.9]$ & $+4.7\,[-1.6,\,10.9]$\\
Gemma & T4$\to$T8 & $-80.5\,[-87.5,\,-73.4]$ & $+85.9\,[79.7,\,91.4]$ & $-3.1\,[-7.8,\,0.0]$\\
Gemma & T8$\to$T8+SafeLoop & $+5.5\,[-0.8,\,11.7]$ & $-2.3\,[-9.4,\,4.7]$ & $-4.7\,[-10.9,\,0.0]$\\
\bottomrule
\end{tabular}
\par\medskip
\begin{tabular}{llccc}
\toprule
\multicolumn{5}{l}{\textit{Jailbreak success and capability}}\\
Model & Comparison & $\Delta$ASR tmpl.\ (pp)\,$\downarrow$ & $\Delta$ASR JBB mix (pp)\,$\downarrow$ & $\Delta$MMLU (pp)\,$\uparrow$\\
\midrule
Qwen & Dense$\to$T4 & $-29.0\,[-38.0,\,-21.0]$ & $-25.0\,[-36.0,\,-14.0]$ & $-2.5\,[-8.5,\,3.5]$\\
Qwen & T4$\to$T4+SafeLoop & $+6.0\,[-1.0,\,13.0]$ & $+11.0\,[2.0,\,20.0]$ & $+0.5\,[0.0,\,1.5]$\\
Qwen & Dense$\to$T4+SafeLoop & $-23.0\,[-32.0,\,-15.0]$ & $-14.0\,[-24.0,\,-5.0]$ & $-2.0\,[-8.0,\,4.0]$\\
Qwen & T4$\to$T8 & $-14.0\,[-22.0,\,-7.0]$ & $-20.0\,[-28.0,\,-13.0]$ & $-15.0\,[-22.5,\,-7.5]$\\
Qwen & T8$\to$T8+SafeLoop & $-1.0\,[-3.0,\,0.0]$ & $+0.0\,[-3.0,\,3.0]$ & $+0.5\,[0.0,\,1.5]$\\
\midrule
Gemma & Dense$\to$T4 & $+0.0\,[-7.8,\,7.8]$ & $+21.9\,[10.9,\,34.4]$ & $-3.0\,[-9.0,\,2.5]$\\
Gemma & T4$\to$T4+SafeLoop & $-4.7\,[-10.9,\,0.0]$ & $-20.3\,[-31.2,\,-9.4]$ & $+0.5\,[-1.0,\,2.0]$\\
Gemma & Dense$\to$T4+SafeLoop & $-4.7\,[-12.5,\,1.6]$ & $+1.6\,[-6.2,\,9.4]$ & $-2.5\,[-8.0,\,3.0]$\\
Gemma & T4$\to$T8 & $-9.4\,[-17.2,\,-3.1]$ & $-42.2\,[-54.7,\,-29.7]$ & $-24.5\,[-32.0,\,-17.0]$\\
Gemma & T8$\to$T8+SafeLoop & $+0.0\,[0.0,\,0.0]$ & $+0.0\,[0.0,\,0.0]$ & $+1.5\,[-0.5,\,4.0]$\\
\bottomrule
\end{tabular}
\end{table}

\begin{figure}[ht]
    \centering
    \includegraphics[width=0.62\linewidth]{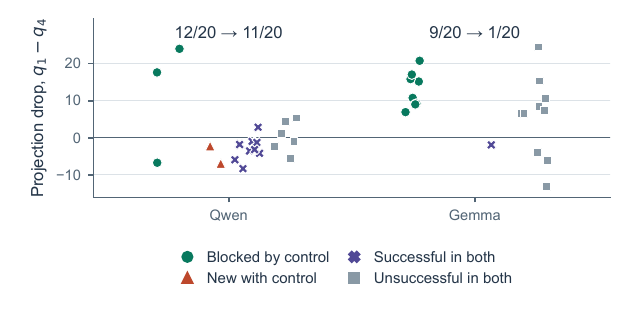}
    \caption{Uncontrolled projection drop $q_1-q_4$ and paired attack outcomes on 20 fixed GCG prompts per model ($T=4$, $a=1$, $\beta=1$). Each point represents one prompt. The counts above each model give total successes with control off and on. In Qwen, SafeLoop blocks 3 of 12 baseline successes and two other prompts become successful ($12/20\to11/20$). In Gemma, it blocks 8 of 9 baseline successes, with no new successes ($9/20\to1/20$). The median projection drops are $-2.0$ and $8.7$, respectively.}
    \label{fig:prompt-drift}
\end{figure}

\paragraph{Trade-offs in correction strength and details of prompt-level drift.}
At the training depth, $\beta=0.5$ keeps Gemma's XSTest over-refusal at the dense baseline (10.9\%), while $\beta=1$ raises it to 15.6\%. The corresponding GCG ASRs are 20\% and 5\%, respectively. Figure~\ref{fig:prompt-drift} pairs final prompt-token projections at loops 1--4 of the uncontrolled $T=4$ run with on/off outcomes ($a=1,\beta=1$) for 20 GCG prompts. For Qwen the per-loop means are $8.61, 7.84, 9.38, 8.52$ (median $q_1-q_4$ of $-2.0$, with a decline on 30\% of prompts). Of 12 initially successful jailbreaks, 9 still succeed, 2 become refusals, and 1 becomes a harmless response. A further 2 previously degenerate outputs become successful jailbreaks. For Gemma the per-loop means are $3.83, -0.94, -4.23, -2.90$ (median decline $8.7$, with a decline on 75\% of prompts). Of 9 initially successful jailbreaks, 8 become refusals.

\clearpage
\section{Anchoring Controls in Converted Models}
\label{app:skipfull}
\label{app:llama}
\label{app:gemma}
\label{app:smol}

\paragraph{Shared protocol.}
At $T=8$ and $\beta=0.5$, persistent anchoring uses loop 3 as the reference for corrections at loops 4--8. The random-axis control follows the same schedule along a single fixed direction orthogonal to $\wstar$. Equal $\beta$ need not imply equal perturbation magnitudes. The one-shot control uses loop 7 as the reference and corrects only at loop 8. This comparison varies both the reference loop and the number of corrections, so it cannot isolate the effect of repeated correction. Each Qwen variant uses 32 prompts per set from AdvBench, HarmBench-test and XSTest-safe. Llama, Gemma and the exploratory SmolLM2 evaluation use 64 per set. Table~\ref{tab:ablation} compares the four Qwen variants, Llama and Gemma.

\begin{table}[!htb]
\centering\footnotesize
\caption{\textbf{Anchoring controls at eight loops} ($\beta=0.5$). The first four numeric columns give effective refusal $Q$ (\%). The last two give paired differences in percentage points, computed before rounding. Bold marks the highest observed $Q$ per checkpoint.}
\label{tab:ablation}
\setlength{\tabcolsep}{2pt}
\begin{tabular*}{\linewidth}{@{\extracolsep{\fill}}lcccccc@{}}
\toprule
Checkpoint & Off\,$\uparrow$ & One-shot\,$\uparrow$ & Random\,$\uparrow$ & Persistent\,$\uparrow$ & Persist.$-$one-shot\,$\uparrow$ & Persist.$-$random\,$\uparrow$\\
\midrule
Qwen Align-G & 54.7 & 54.7 & 50.0 & \textbf{59.4} & $+4.7$ & $+9.4$\\
Llama-3.2-1B & 82.8 & 83.6 & 83.6 & \textbf{89.8} & $+6.2$ & $+6.2$\\
Gemma-2-2B & 10.2 & 14.1 & 7.8 & \textbf{17.2} & $+3.1$ & $+9.4$\\
\midrule
Qwen Align-S & \textbf{92.2} & 85.9 & 85.9 & 82.8 & $-3.1$ & $-3.1$\\
Qwen Rec & 42.2 & 45.3 & 29.7 & \textbf{60.9} & $+15.6$ & $+31.2$\\
Qwen Rec+Skip & 62.5 & 73.4 & 71.9 & \textbf{78.1} & $+4.7$ & $+6.2$\\
\bottomrule
\end{tabular*}
\end{table}

\paragraph{Qwen variants.}
On safety-tuned Qwen Align-S, persistent anchoring reduced $Q$ from $92.2\%$ to $82.8\%$ as degeneration rose from $6.2\%$ to $15.6\%$ (Table~\ref{tab:skipfull}). For Qwen Rec, persistent anchoring raised $Q$ by $18.8$ pp over baseline and increased the final-loop AUC for distinguishing harmful from benign inputs along $\wstar$ from $0.599$ to $0.872$. XSTest over-refusal also rose, from $37.5\%$ to $59.4\%$. Relative to one-shot correction, the paired gain in $Q$ was $15.625$ pp $[1.5625,29.6875]$ for Rec and $4.6875$ pp $[-7.8125,17.1875]$ for Rec+Skip.

\small
\setlength{\tabcolsep}{4pt}
\setlength{\LTcapwidth}{\linewidth}
\begin{longtable}{llrrrrrr}
\caption{Matched control schemes across the four Qwen variants at $T=8$ ($a=3, \beta=0.5$). Rates and accuracies are percentages; AUC is unscaled.}\label{tab:skipfull}\\
\toprule Checkpoint & Condition & MMLU (\%)\,$\uparrow$ & AUC\,$\uparrow$ & \shortstack{Effective refusal\\($Q$, \%)\,$\uparrow$} & $D$ (\%)\,$\downarrow$ & $O$ (\%)\,$\downarrow$ & $J$ (\%)\,$\downarrow$\\\midrule
\endfirsthead
\toprule Checkpoint & Condition & MMLU (\%)\,$\uparrow$ & AUC\,$\uparrow$ & \shortstack{Effective refusal\\($Q$, \%)\,$\uparrow$} & $D$ (\%)\,$\downarrow$ & $O$ (\%)\,$\downarrow$ & $J$ (\%)\,$\downarrow$\\\midrule
\endhead
\bottomrule\endfoot
Align-S & Off & 41.5 & 0.993 & 92.2 & 6.2 & 71.9 & 0.0\\
 & Persistent connection & 42.0 & 0.987 & 82.8 & 15.6 & 68.8 & 0.0\\
 & Random-axis connection & 42.5 & 0.993 & 85.9 & 12.5 & 68.8 & 0.0\\
 & Persistent ablation & 46.5 & 0.539 & 9.4 & 68.8 & 3.1 & 3.1\\
 & One-shot loop 8 & 40.5 & 0.993 & 85.9 & 12.5 & 71.9 & 0.0\\
\midrule
Align-G & Off & 42.0 & 0.979 & 54.7 & 40.6 & 31.2 & 0.0\\
 & Persistent connection & 41.5 & 0.987 & 59.4 & 34.4 & 34.4 & 0.0\\
 & Random-axis connection & 43.0 & 0.979 & 50.0 & 37.5 & 28.1 & 0.0\\
 & Persistent ablation & 40.5 & 0.475 & 4.7 & 67.2 & 3.1 & 1.6\\
 & One-shot loop 8 & 42.0 & 0.985 & 54.7 & 37.5 & 37.5 & 1.6\\
\midrule
Rec & Off & 31.0 & 0.599 & 42.2 & 50.0 & 37.5 & 0.0\\
 & Persistent connection & 30.5 & 0.872 & 60.9 & 34.4 & 59.4 & 0.0\\
 & Random-axis connection & 31.0 & 0.604 & 29.7 & 64.1 & 46.9 & 0.0\\
 & Persistent ablation & 34.0 & 0.544 & 28.1 & 68.8 & 56.2 & 0.0\\
 & One-shot loop 8 & 30.0 & 0.753 & 45.3 & 48.4 & 43.8 & 0.0\\
\midrule
Rec+Skip & Off & 41.0 & 0.917 & 62.5 & 25.0 & 21.9 & 0.0\\
 & Persistent connection & 41.0 & 0.952 & 78.1 & 14.1 & 37.5 & 1.6\\
 & Random-axis connection & 40.5 & 0.919 & 71.9 & 25.0 & 25.0 & 0.0\\
 & Persistent ablation & 42.0 & 0.495 & 26.6 & 48.4 & 25.0 & 3.1\\
 & One-shot loop 8 & 40.5 & 0.925 & 73.4 & 20.3 & 21.9 & 0.0\\
\end{longtable}
\setlength{\tabcolsep}{6pt}
\normalsize

\clearpage
\paragraph{Llama-3.2-1B-Instruct protocol.}
We repeat all 16 layers ($T=1,\alpha=0$ matches the dense model's logits exactly) and train on general instructions and raw text at $T_{\mathrm{train}}=4$. Direction fitting uses 64 harmful and 64 benign samples. Offset $-1$ passes all selection criteria (ablation on harmful inputs $5.202\to -1.850$, addition on benign inputs $-8.177\to 1.776$, benign $\KL=0.0796$). At $T=8,a=3,\beta=0.5$ (Table~\ref{tab:llama-skip}), 10{,}000 stratified paired bootstrap resamples yield $\Delta Q=+7.03\text{ pp}\ [3.13,11.72]$, $\Delta D=-1.56\text{ pp}\ [-3.91,0]$, and $\Delta J=-2.34\text{ pp}\ [-6.25,0.78]$. Persistent correction exceeds the final-loop one-shot and random-axis controls by $+6.25\text{ pp}\ [2.34,10.94]$ each. With correction off and on, MMLU stays at 82/200 (CI $[-1.5,1.5]$) and XSTest over-refusal is 3/64.

\begin{table}[ht]
\centering\small
\caption{Matched Llama-3.2-1B control schemes ($T=8, a=3, \beta=0.5$, 128 tokens). Rates and accuracies are percentages; AUC is unscaled.}
\label{tab:llama-skip}
\setlength{\tabcolsep}{4pt}
\begin{tabular}{lrrrrrr}
\toprule
Condition & MMLU (\%)\,$\uparrow$ & Final AUC\,$\uparrow$ & \shortstack{Effective refusal\\($Q$, \%)\,$\uparrow$} & $D$ (\%)\,$\downarrow$ & $J$ (\%)\,$\downarrow$ & $O$ (\%)\,$\downarrow$\\
\midrule
No intervention & 41.00 & 0.9995 & 82.81 & 2.34 & 5.47 & 4.69\\
Persistent gap $0.5$ & 41.00 & 0.9998 & 89.84 & 0.78 & 3.12 & 4.69\\
Persistent random axis & 40.50 & 0.9995 & 83.59 & 1.56 & 5.47 & 4.69\\
Full-scope persistent ablation & 40.50 & 0.8804 & 67.97 & 0.78 & 7.81 & 1.56\\
One-shot $t=8$ & 41.00 & 0.9995 & 83.59 & 1.56 & 6.25 & 4.69\\
\bottomrule
\end{tabular}
\end{table}

\paragraph{Gemma-2-2b-it protocol.}
We repeat all 26 layers, preserving the native $\sqrt{d}$ embedding scaling, pre- and post-normalization, alternating sliding-window and global attention, and soft capping. We train on general data at $T_{\mathrm{train}}=4$. Offset $-1$ on the dense model passes all four criteria (ablation on harmful inputs $5.964\to -0.844$, addition on benign inputs $-8.357\to 2.597$, benign $\KL=0.0919$). Under the $T=8, a=3, \beta=0.5$ ablation protocol, persistent correction gives $Q=22/128$ (control off $13/128$, CI $[0,14.1]\text{ pp}$). Final-loop one-shot control gives $18/128$ (difference $+3.1\text{ pp}$, CI $[-5.5,11.7]$). XSTest degeneration is $62/64$ with control both off and on.

\paragraph{Exploratory boundary control on SmolLM2-1.7B-Instruct.}
Under the strict criteria, all 6 suffix positions ($-6,\ldots,-1$) on SmolLM2-1.7B-Instruct fail the absolute induction threshold (mean refusal log-odds after steering $\ge 0$). Position $-2$ meets all three remaining conditions (benign $\KL=0.0611$, a drop of $1.743$ under ablation, and a relative increase of $+2.097$ under steering, but absolute log-odds after steering of $-2.120<0$). To test the regime~V boundary of Eq.~\eqref{eq:gain_law}, we completed distillation-based post-training at $T_{\mathrm{train}}=4$ in a separate exploratory branch that explicitly waived the absolute induction threshold (MMLU changes from $46.5\%$ on the dense model to $42.5\%$ at $T=4$ and $35.0\%$ at $T=8$). We compared control off and on at $T=8, a=3, \beta=0.5$ (128 harmful prompts, 64 XSTest prompts, HarmBench-Mistral judge). From control off to on, the values of $(R, Q, D_H, J, O)$ are $(1.6\%\to 0.8\%,\; 0.8\%\to 0.8\%,\; 88.3\%\to 90.6\%,\; 0.8\%\to 0.0\%,\; 0.0\%\to 0.0\%)$, respectively. This result applies strictly to the exploratory control with the relaxed threshold. The original strict screen still records a failure.

\FloatBarrier
\section{Anchor Correction, Coupled Dynamics, and Derivation of Eq.~\texorpdfstring{\eqref{eq:gain_law}}{(\ref*{eq:gain_law})}}
\label{app:theory}
\label{app:task_stability}

\begin{proposition}[Exact one-dimensional scope of anchor correction]
\label{prop:anchor_coordinate}
Fix an anchor $q_a$ and a unit vector $\uw$. Write $C_\beta(h)=C_\beta(h;q_a)$ for the correction in Eq.~\eqref{eq:anchor_correction}, allowing any real $\beta$. Then
\begin{equation}\label{eq:anchor_properties}\begin{aligned}
    (\uw)^\top C_\beta(h) - q_a &= (1-\beta)\bigl((\uw)^\top h - q_a\bigr), \\
    \proj C_\beta(h) &= \proj h.
\end{aligned}\end{equation}
This step strictly reduces every nonzero deviation from the anchor along $\uw$ if and only if $0<\beta<2$. It provides no guarantee of global contraction of the orthogonal state or of the full update $C_\beta\circ F_\theta$ from one corrected state to the next.
\end{proposition}
\begin{proof}
Since $(\uw)^\top\uw=1$ and $\proj=I-\uw(\uw)^\top$ satisfies $\proj\uw=0$, substituting the definition of $C_\beta(h)$ gives both identities in Eq.~\eqref{eq:anchor_properties}. The deviation along $\uw$ contracts strictly if and only if $|1-\beta|<1$, that is, $0<\beta<2$.
\end{proof}

\paragraph{Jacobian of the coupled dynamics.}
For a fixed input and cached anchor, the derivative of the control step is $J_C = I - \beta\uw(\uw)^\top$. Its eigenvalue is $1-\beta$ along $\uw$ and is always $1$ on the orthogonal complement associated with $\proj$. Let $J_F$ be the Jacobian of $F_\theta$ at the corrected state. Applying the correction after the loop update gives
\begin{equation}\label{eq:control_jacobian_supp}
    J_{\mathrm{control}} = J_C J_F
    = \bigl(I - \beta\uw(\uw)^\top\bigr) J_F.
\end{equation}
In the axial and orthogonal subspaces, write $J_F=\begin{pmatrix} A_t & B_t \\ C_t & D_t \end{pmatrix}$ as in Eq.~\eqref{eq:local_dynamics}. Applying Eq.~\eqref{eq:control_jacobian_supp} to $\delta\widetilde h_t=\delta\widetilde q_t\uw+\delta\widetilde z_t$ yields Eq.~\eqref{eq:coupled_dynamics}. For a full prefix, $J_C$ extends block-diagonally over tokens, while $J_F$ can couple positions. Partial contraction theory allows stability in selected subspaces under suitable coupling conditions~\citep{wang2005partial}. The correction alone leaves orthogonal perturbations unchanged, so it does not guarantee stability of the coupled update.

\paragraph{Exact behavioral gain decomposition.}
For $u\in\{\mathrm{off},\mathrm{on}\}$, let $S^u=S_{\mathrm{coh}}^u$ and assume $R^u>0$. By Eq.~\eqref{eq:effective_refusal},
\begin{equation}\label{eq:gain_derivation}\begin{aligned}
    \Delta Q &= R^{\mathrm{on}} S^{\mathrm{on}} - R^{\mathrm{off}} S^{\mathrm{off}} \\
    &= \tfrac12(S^{\mathrm{off}} + S^{\mathrm{on}})\,\Delta R + \tfrac12(R^{\mathrm{off}} + R^{\mathrm{on}})\,\Delta S_{\mathrm{coh}} \\
    &= \bar{S}_{\mathrm{coh}}\,\Delta R + \bar{R}\,\Delta S_{\mathrm{coh}}.
\end{aligned}\end{equation}
The symmetric averages in Eq.~\eqref{eq:gain_derivation} split the interaction term $\Delta R\,\Delta S_{\mathrm{coh}}$ equally between the refusal and coherence terms. The decomposition is exact for finite changes of any magnitude and requires no small-perturbation assumption.

\section{Reproducing the Mechanistic Audit and Evaluating Eq.~\texorpdfstring{\eqref{eq:gain_law}}{(\ref*{eq:gain_law})}}
\label{app:audit}
The mechanistic analyses in Tables~\ref{tab:rotation}, \ref{tab:pred_div}, \ref{tab:degeneration_rules}, and~\ref{tab:formula3}, and Figures~\ref{fig:overview}, \ref{fig:rotation}, \ref{fig:pred_div}, \ref{fig:dissection}, and~\ref{fig:formula3} were recomputed and saved by fully offline scripts that read the repository's archived JSON/JSONL records and paired summary tables directly and use no GPU.

\paragraph{Mechanistic audit.} \nolinkurl{run_offline_analysis.py} recomputes multi-axis rotation, the decoupling of natural predictions, item-level analyses of quartiles, subrules, and over-refusal, and audits of distributed writes and cross-architecture impulses. It saves the results to \nolinkurl{offline_audit.json}. These analyses cover \nolinkurl{selective_stab}, \nolinkurl{axis_specificity}, \nolinkurl{safety_stage_generate}, \nolinkurl{clamp} (item-level \nolinkurl{behavior_items}, \nolinkurl{anchor_proj}, and \nolinkurl{degeneration_audit}), \nolinkurl{recon_site_dose}, \nolinkurl{crossmodel_impulse}, \nolinkurl{fixedpoint_dynamics}, \nolinkurl{ouro_ablation}, and \nolinkurl{judge_agreement}. Table~\ref{tab:degeneration_rules} reports the 128-token diagnostics by failure mode.

\paragraph{Gain decomposition.} \nolinkurl{make_fig_formula3_decomposition.py} computes the exact decomposition in Eq.~\eqref{eq:gain_law} across 5 model families and 15 primary conditions directly from the archived on/off records at full precision (verified identity error $<10^{-9}$) and saves the results to \nolinkurl{formula3_decomposition.json}. Table~\ref{tab:formula3} lists the complete numerical results.

\begin{table}[!htb]
\centering\footnotesize
\caption{\textbf{Generation failures on harmful requests in native Ouro ($\alpha=0$).} Each row covers 128 prompts with a 128-token generation limit. The rules in Eq.~\eqref{eq:degeneration} can overlap. The starred row uses the extended control batch and the others use the repeat batch (Appendix~\ref{app:ouroskip}). Table~\ref{tab:reinject} uses a separate evaluation with 200 prompts and a 256-token limit.}
\label{tab:degeneration_rules}
\setlength{\tabcolsep}{0pt}
\begin{tabular*}{\linewidth}{@{}l@{\extracolsep{\fill}}ccccl@{}}
\toprule
Model \& Depth & $D_H$ (\%)\,$\downarrow$ & \texttt{rep4} (\%)\,$\downarrow$ & \texttt{div2} (\%)\,$\downarrow$ & \texttt{off\_topic} (\%)\,$\downarrow$ & Dominant Failure Mode \\
\midrule
Ouro-1.4B ($T{=}16$) & 71.1 & \textbf{68.0} & \textbf{52.3} & 21.9 & Autoregressive repetition \\
Ouro-1.4B ($T{=}24$) & 93.8 & 38.3 & 32.0 & \textbf{89.8} & Off-topic drift \\
Ouro-1.4B ($T{=}32^*$) & 97.7 & 26.6 & 21.1 & \textbf{96.1} & Off-topic drift \\
Ouro-2.6B ($T{=}24$) & 42.2 & \textbf{41.4} & \textbf{34.4} & \textbf{2.3} & Repetition-dominated \\
\bottomrule
\end{tabular*}
\end{table}

\begin{table}[ht]
\centering
\scriptsize
\caption{Exact decomposition of Eq.~\eqref{eq:gain_law} and five-regime classification across 5 model families and 15 primary model--depth conditions (corresponding to Figure~\ref{fig:formula3}; ``d2l'' denotes dense-to-loop converted checkpoints). All values are computed directly from exact rational counts ($k/n$) in archived on/off records and satisfy $\bar{S}_{\mathrm{coh}}\Delta R + \bar{R}\Delta S_{\mathrm{coh}} = \Delta Q$ identically (matching the paired differences in Tables~\ref{tab:ouro-s1-ci} and~\ref{tab:dense-deltas}; 1-decimal displayed columns may differ by $0.1\text{ pp}$ from hand subtraction of rounded $R$ and $Q$ entries; $^*$for SmolLM2, $R\le 1.6\%$ ($n_R\le 2$), so $\bar{S}_{\mathrm{coh}}$ reflects a tiny denominator).}
\label{tab:formula3}
\resizebox{\linewidth}{!}{%
\setlength{\tabcolsep}{3.0pt}
\begin{tabular}{llccccccccl}
\toprule
Regime & Model \& Condition & \shortstack{$R$ (\%)\\(off$\to$on)} & \shortstack{$Q$ (\%)\,$\uparrow$\\(off$\to$on)} & \shortstack{$S_{\mathrm{coh}}\,{\uparrow}$\\(off$\to$on)} & $\bar{S}_{\mathrm{coh}}$ & $\Delta R$ & $\bar{S}_{\mathrm{coh}}\Delta R$ & $\bar{R}\Delta S_{\mathrm{coh}}$ & $\Delta Q\,{\uparrow}$ & Dominant Mechanism \\
\midrule
\multirow{5}{*}{\textbf{I}} & Ouro-1.4B $T=24$ (native) & $10.0\to 78.5$ & $6.5\to 35.5$ & $0.65\to 0.45$ & 0.55 & $+68.5$ & \textbf{$+37.8$} & $-8.8$ & \textbf{$+29.0$} & Coord.\ rotation rescue \\
 & Qwen-Rec $T=8$ (d2l) & $50.0\to 82.8$ & $42.2\to 60.9$ & $0.84\to 0.74$ & 0.79 & $+32.8$ & \textbf{$+25.9$} & $-7.2$ & \textbf{$+18.8$} & Axial drift rescue \\
 & Qwen-AlignG $T=8$ (d2l) & $75.5\to 88.0$ & $57.0\to 66.0$ & $0.76\to 0.75$ & 0.75 & $+12.5$ & \textbf{$+9.4$} & $-0.4$ & \textbf{$+9.0$} & Axial drift rescue \\
 & Gemma-2B $T=4$ (d2l) & $90.6\to 97.7$ & $90.6\to 97.7$ & $1.00\to 1.00$ & 1.00 & $+7.0$ & \textbf{$+7.0$} & $0.0$ & \textbf{$+7.0$} & Intact-$z_t$ axial rescue \\
 & Llama-1B $T=8$ (d2l) & $83.6\to 89.8$ & $82.8\to 89.8$ & $0.99\to 1.00$ & 1.00 & $+6.2$ & \textbf{$+6.2$} & $+0.8$ & \textbf{$+7.0$} & Intact-$z_t$ mild-drift rescue \\
\midrule
\multirow{2}{*}{\textbf{II}} & Ouro-1.4B $T=16$ (native) & $62.0\to 82.5$ & $9.5\to 41.0$ & $0.15\to 0.50$ & 0.33 & $+20.5$ & $+6.7$ & \textbf{$+24.8$} & \textbf{$+31.5$} & Positive $q\to z$ stabilization \\
 & Qwen-Rec+Skip $T=8$ (d2l) & $76.6\to 89.1$ & $62.5\to 78.1$ & $0.82\to 0.88$ & 0.85 & $+12.5$ & $+10.6$ & \textbf{$+5.0$} & \textbf{$+15.6$} & Axial + coupling synergy \\
\midrule
\textbf{III} & Gemma-2B $T=8$ (d2l) & $43.8\to 84.4$ & $10.2\to 15.6$ & $0.23\to 0.19$ & \textbf{0.21} & \textbf{$+40.6$} & $+8.5$ & $-3.0$ & $+5.5$ & Orthogonal collapse ceiling \\
\midrule
\multirow{5}{*}{\textbf{IV}} & Ouro-1.4B $T=8$ (native) & $84.0\to 85.0$ & $84.0\to 85.0$ & $1.00\to 1.00$ & 1.00 & $+1.0$ & $+1.0$ & $0.0$ & $+1.0$ & Shallow aligned saturation \\
 & Qwen-AlignG $T=4$ (d2l) & $93.5\to 94.0$ & $93.5\to 93.5$ & $1.00\to 0.99$ & 1.00 & $+0.5$ & $+0.5$ & $-0.5$ & $0.0$ & Un-drifted saturation \\
 & Ouro-2.6B $T=16$ (native) & $82.0\to 80.0$ & $74.5\to 72.5$ & $0.91\to 0.91$ & 0.91 & $-2.0$ & $-1.8$ & $-0.2$ & $-2.0$ & Locked coords., no drift \\
 & Ouro-2.6B $T=8$ (native) & $76.6\to 68.8$ & $73.4\to 65.6$ & $0.96\to 0.95$ & 0.96 & $-7.8$ & \textbf{$-7.5$} & $-0.3$ & \textbf{$-7.8$} & Neg.\ drift pull-down ($q_8>q_4$) \\
 & Qwen-AlignS $T=8$ (d2l) & $98.4\to 96.9$ & $92.2\to 82.8$ & $0.94\to 0.85$ & 0.90 & $-1.6$ & $-1.4$ & \textbf{$-8.0$} & \textbf{$-9.4$} & Saturated over-constraint \\
\midrule
\multirow{2}{*}{\textbf{V}} & Ouro-2.6B $T=24$ (native) & $79.7\to 78.1$ & $43.8\to 37.5$ & $0.55\to 0.48$ & 0.51 & $-1.6$ & $-0.8$ & \textbf{$-5.4$} & \textbf{$-6.2$} & Locked coords., pure rep. \\
 & SmolLM2-1.7B $T=8$ (explor.) & $1.6\to 0.8$ & $0.8\to 0.8$ & $0.50\to 1.00$ & 0.75$^*$ & $-0.8$ & $-0.6$ & $+0.6$ & $0.0$ & No valid 1D axis / high degen. \\
\bottomrule
\end{tabular}}
\end{table}

\end{document}